%% file: STAGE_paper_ArXiv.tex
\documentclass{article}
\usepackage{iclr2027_conference,times}

\input{math_commands.tex}

\usepackage[utf8]{inputenc}
\usepackage[T1]{fontenc}
\usepackage{hyperref}
\usepackage{url}
\usepackage{booktabs}
\usepackage{amsfonts}
\usepackage{amsmath}
\usepackage{nicefrac}
\usepackage{microtype}
\usepackage{xcolor}
\usepackage{multirow}
\usepackage{tabularx}
\usepackage{makecell}
\usepackage{colortbl}
\usepackage{pifont}
\usepackage{array}
\usepackage{adjustbox}
\usepackage{tcolorbox}
\usepackage{xspace}
\usepackage{enumitem}
\usepackage{wrapfig}
\usepackage{float}
\usepackage{placeins}
\usepackage{booktabs,longtable}
\usepackage{algorithm}
\usepackage{algpseudocode}

\definecolor{hlight_values}{RGB}{220,235,250}
\definecolor{hlight_val_text}{RGB}{120,255,100}
\definecolor{hgreen}{HTML}{D8EFE4}
\addtocontents{toc}{\protect\setcounter{tocdepth}{-1}}

\newcommand{\TaskGenLoRA}{\textsc{STAGE}\xspace}

\title{STAGE: Scaling Task-Specific LoRA Generation from Few-Shot Examples}

\author{%
Md Sajid Ahmed\thanks{Md Sajid Ahmed and Chenjia Li contributed equally to this work.} \\
University of Kentucky
\And
Chenjia Li\footnotemark[1] \\
Auburn University
\And
Jiaqi Wang \\
Auburn University
\And
Ruiquan Huang \\
University of Kentucky
}

\iclrfinalcopy
\begin{document}
\setlength{\textfloatsep}{8pt}
\setlength{\dbltextfloatsep}{8pt}

\maketitle
\lhead{Accepted as a conference paper at ICLR 2027}

\begin{abstract}
Parameter-efficient fine-tuning reduces the cost of adapting pretrained models, but still requires a separate optimization process for every new task. We study whether previously optimized task adapters can serve as supervision for generating a new adapter from few-shot examples, and how generation changes as this supervision grows. We introduce {\textsc{STAGE}}, a conditional Flow Matching framework that generates LoRA adapters directly from support examples without gradient-based adapter fitting at deployment. For each training task, we pair a small labeled support set with an independently optimized adapter. We represent the adapter through SVD-based factors of its effective weight update to reduce ambiguity in the original LoRA factors. For image classification, we construct up to 100,000 fitted adapters per dataset-backbone pair, and compare bank sizes of 1K, 10K, and 100K. At a fixed generation budget, support-selected accuracy increases from the 1K to the 100K bank in all six dataset-backbone settings. With only a few support images, generated adapters improve official-split accuracy over the frozen classifier by up to approximately 13.4 and 9.9 percentage points on CIFAR-100 and Tiny-ImageNet, respectively. We also evaluate a text generator on 14 language-generation datasets, with accuracy gains of 31.7 and 21.9 percentage points on e-SNLI and WikiSQL, respectively. These results show that scaling task--adapter supervision can improve few-shot adaptation without gradient-based adapter fitting at deployment.

\end{abstract}

\section{Introduction}
\label{sec:introduction}
Pretrained vision and language models can be adapted to many
downstream tasks, but each new task often requires additional
optimization. Parameter-efficient fine-tuning (PEFT) reduces the
number of updated parameters. Low-Rank Adaptation
(LoRA)~\citep{hu2022lora}, for example, represents task-specific
updates through low-rank factors while keeping the pretrained model
frozen. Nevertheless, a new task still requires fitting a new
adapter. When many related tasks are encountered, these separate
optimizations also produce a collection of fitted adapters. Each
adapter records how the model was changed for a particular task.
In this work, we study whether this collection can be used to learn
how to adapt from a small set of examples.

Recent work supports this perspective by treating neural-network
parameters as a learnable data modality~\citep{han2026weightsurvey}.
Generative models produce network weights and parameter
subsets~\citep{peebles2022learning,wang2024neural,schurholt2024sane,
soro2025diffusion,wang2025rpg,gupta2026deepweightflow}, while
conditional methods generate adapters from task descriptions,
reference images, or examples~\citep{phang2023hypertuning,
jin2024conditional,wu2024difflora,shao2025icmlora,
charakorn2025texttolora,liang2025dnd,huang2026loragen}.
FLoWN~\citep{saragih2025flown} further demonstrates support-conditioned
classifier generation through flow matching. We ask a more specific question for task-specific LoRA generation:
\begin{center}
    \emph{How does the number of independently fitted task-adapter pairs affect the quality of adapters generated from few-shot examples?}
\end{center}

Studying this question requires a large collection of independently
fitted task adapters, a consistent representation of their updates,
and a way to select generated candidates without query labels.
Different LoRA factor pairs can represent the same effective update,
making the raw factors ambiguous training targets~\citep{huang2026loragen}.
Moreover, selecting the candidate with the highest query accuracy
does not measure the adaptation available at deployment. To address
these challenges, we introduce \textbf{S}TAGE:
\textbf{S}caling \textbf{T}ask \textbf{A}dapter \textbf{G}eneration
with Few-Shot \textbf{E}xamples. Our contributions are summarized as follows:

\begin{figure*}[t]
    \centering
    \includegraphics[
        width=0.99\textwidth,
         trim=0 0 0 0,
        clip
    ]{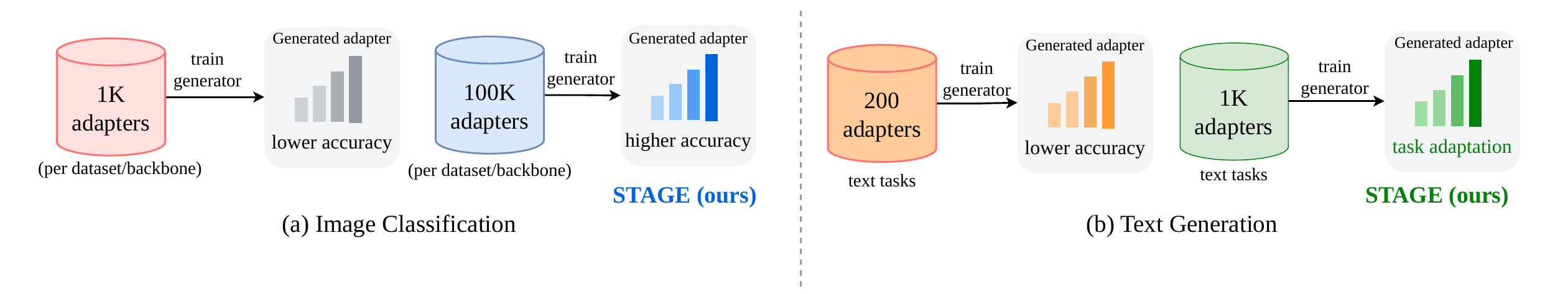}
    \caption{
    \textbf{Scaling task-specific adapter banks.}
    \textbf{(a) Image classification:} increasing the task-specific LoRA bank from
    \(1\mathrm{K}\) to \(100\mathrm{K}\) adapters per dataset--backbone pair
    improves the accuracy of generated adapters.
    \textbf{(b) Text generation:} scaling the task-specific adapter bank from
    200 to \(1\mathrm{K}\) adapters per dataset similarly improves downstream
    task adaptation.
    }
    \label{fig:adapter_bank_scaling_overview}
    \raggedbottom
\end{figure*}

\begin{itemize}[leftmargin=*,nosep]
    \item \textbf{Few-shot conditional adapter generation.}
    For each sampled task, we fit a target LoRA offline and pair it
    with a labeled support set. We reconstruct the target's effective
    update and obtain SVD-based factors, so that equivalent LoRA
    factorizations provide a more consistent training target.
    \textsc{STAGE} learns a support-conditioned distribution over
    these targets using Flow Matching. For a new task, it generates
    candidate adapters and selects one using only the support examples, without task-specific gradient optimization. Matching ablations show that SVD canonicalization improves accuracy by 2.6--12.0 percentage points (pp) over rotated factors, while stochastic generation with support-based selection
    outperforms a deterministic regressor by 0.3--5.1 percentage
    points (Appendix~\ref{app:component_ablations}).

    \item \textbf{Scaling task--adapter supervision.}
    For image classification, we construct \(100{,}000\) fitted
    adapters per dataset--backbone pair and compare banks of
    \(1\mathrm{K}\), \(10\mathrm{K}\), and \(100\mathrm{K}\), where
prior weight generators are trained on a few hundred checkpoints or about
a thousand tasks.
Each comparison uses 16 generated candidates and 96 flow
    steps, keeping the inference budget fixed. Support-selected
    accuracy increases with bank size across three backbones on
    CIFAR-100~\citep{krizhevsky2009learning} and
    Tiny-ImageNet~\citep{le2015tinyimagenet}. The improvement
    therefore persists when the final adapter is selected without
    query labels. With one support image per class, the largest
    official-split gains over the frozen classifier are
    approximately \(13.4\) and \(9.9\) percentage points,
    respectively.

    \item \textbf{Cross-domain and functional evaluation.}
    We evaluate a separate text generator on 14 datasets using
    10 support examples per task. Support-selected generation
    improves over the frozen Qwen3-1.7B baseline on all 14 datasets,
    with accuracy gains of \(31.68\), \(21.91\), and \(13.46\) percentage
    points on e-SNLI~\citep{camburu2018esnli}, WikiSQL~\citep{zhong2017seq2sql},
    and KodCode-Contest~\citep{xu2025kodcode},
    respectively. A bank-size study on five commonsense datasets further shows
    that the effect of additional targets depends on the task.
    For both vision and text, we report support-selected results
    alongside query-label Best-of-\(N\), separating deployable
    selection from candidate quality. We also compare generated
    and fitted effective updates and find that useful adaptation
    need not require matching a particular optimized target.

\end{itemize}

\if{0}
We introduce \TaskGenLoRA:
\textbf{S}caling \textbf{T}ask \textbf{A}dapter \textbf{G}eneration
with Few-Shot \textbf{E}xamples.
\textsc{STAGE} is trained on banks that pair support examples with
independently optimized task adapters. Given a support set for a new
task, it samples candidate LoRAs using conditional Flow Matching and
selects an adapter using only the support examples. At deployment, it generates
candidate adapters from a small support set without gradient-based
adapter fitting. In addition, different LoRA factor pairs can yield the same effective update, $\Delta W=(\alpha/r)BA$, motivating symmetry-aware processing and effective-update supervision~\citep{putterman2024learningonloras,
huang2026loragen}. For image classification, we reconstruct each update and obtain
deterministic SVD-based low-rank factors, allowing direct flow modeling
in canonical adapter space without a separate weight autoencoder.
Across vision and language, we use a common conditional Flow Matching
formulation with modality-specific velocity networks: a FiLM-modulated
residual network for image classification and a DiT-based model for
text generation.

Our main evaluation varies the size of the adapter bank while
keeping the image generation budget fixed. For image classification,
we construct \(100{,}000\) fitted task adapters per
dataset--backbone pair and compare bank sizes of \(1\mathrm{K}\),
\(10\mathrm{K}\), and \(100\mathrm{K}\). Across
CIFAR-100~\citep{krizhevsky2009learning} and
Tiny-ImageNet~\citep{le2015tinyimagenet} with three backbones,
support-selected accuracy increases with bank size in all six
settings. With one support image per class, the largest gains over
the frozen classifier on the official evaluation splits are
approximately \(13.4\) and \(9.9\) percentage points on the two
datasets, respectively. We also evaluate few-shot LoRA generation
on 14 language-generation datasets using 10 support examples per
task. Query-label Best-of-\(N\) describes the quality of generated
candidates; support-selected accuracy measures the adaptation
available without query labels.
A central empirical finding is that increasing task--adapter
supervision improves generated adaptation. For vision, we construct
\(100{,}000\) LoRAs per dataset--backbone pair and compare training
banks of \(1\mathrm{K}\), \(10\mathrm{K}\), and \(100\mathrm{K}\).
Across CIFAR-100~\citep{krizhevsky2009learning} and
Tiny-ImageNet~\citep{le2015tinyimagenet}, using
ViT-S/16~\citep{dosovitskiy2021image},
EfficientNet-V2-S~\citep{tan2021efficientnetv2}, and
ConvNeXt-V2 Tiny~\citep{woo2023convnextv2},
support-selected adapters consistently improve upon frozen models.
With one support image per class, gains on official evaluation splits
reach \(13.09\) percentage points on CIFAR-100 and \(10.03\) on
Tiny-ImageNet. For language adaptation, conditioning on 10 support
examples improves the base model on all 14 evaluated datasets spanning
reasoning, explanation, commonsense generation, mathematics, SQL,
and Python generation. Gains include \(31.68\) points on
e-SNLI~\citep{camburu2018esnli} and \(21.91\) points on
WikiSQL~\citep{zhong2017seq2sql}.

Our analysis further shows that effective adapter generation does not
require exact reconstruction of a particular optimized target.
Independent samples retain task-dependent structure, while different
effective updates can achieve similar downstream performance.
These findings support learning a distribution of useful adapters
and evaluating both their functional behavior and weight-space
relationships, without establishing global weight-space
novelty~\citep{zeng2025memorization}. Our main contributions are summarized as follows:

\fi

\section{Related Work}
\label{sec:related_work}

\paragraph{Generative modeling of neural network weights.}
Recent work treats neural network parameters as a learnable data
modality~\citep{han2026weightsurvey}.
Hyper-representations~\citep{schurholt2022hyperrepresentations} and
SANE~\citep{schurholt2024sane} learn weight representations that
support model generation.
G.pt~\citep{peebles2022learning} generates parameter updates
conditioned on checkpoints and target performance, while
P-diff~\citep{wang2024neural} and D2NWG~\citep{soro2025diffusion}
use latent diffusion, with D2NWG supporting dataset conditioning.
HyperDiffusion~\citep{erkoc2023hyperdiffusion} models implicit
neural-field weights directly.
RPG~\citep{wang2025rpg} combines recurrent parameter tokenization
with diffusion for full-network and LoRA generation, whereas
DeepWeightFlow~\citep{gupta2026deepweightflow} applies flow matching
to aligned and canonicalized network weights.

\paragraph{Task-conditioned and LoRA parameter generation.}
Hypernetworks generate network parameters from conditioning
information~\citep{ha2016hypernetworks}.
For visual few-shot learning, dynamic classifier
generation~\citep{gidaris2018dynamic},
CNAPs~\citep{requeima2019cnaps}, and
HyperTransformer~\citep{zhmoginov2022hypertransformer} predict
classifier or adaptation parameters from support examples.
MetaDiff~\citep{zhang2024metadiff} uses conditional diffusion for
few-shot adaptation, while FLoWN~\citep{saragih2025flown} uses
conditional flow matching in a learned weight representation,
including support-conditioned classifier-head generation.

For language models, HyperFormer~\citep{mahabadi2021hyperformer}
generates task-specific adapters, and
HyperTuning~\citep{phang2023hypertuning} generates prefixes or
LoRA parameters from few-shot examples.
HINT~\citep{ivison2023hint} conditions parameter-efficient modules
on instructions and examples, while
HyperLoRA~\citep{lv2024hyperlora} studies constrained LoRA generation
for cross-task generalization.
Text-to-LoRA~\citep{charakorn2025texttolora} generates adapters from
task descriptions, and LoRA-Gen~\citep{xiao2025loragen} generates
edge-model adapters using a larger cloud model.
Generative Adapter~\citep{chen2025generativeadapter},
SHINE~\citep{liu2026shine}, and
Doc-to-LoRA~\citep{charakorn2026doctolora} map test-time context
to adaptation parameters.

Other LoRA generators include
COND P-DIFF~\citep{jin2024conditional},
ICM-LoRA~\citep{shao2025icmlora}, and
ORAL~\citep{shahroz2025oral}, using latent diffusion, variational
autoencoding, and recurrent diffusion, respectively.
DnD~\citep{liang2025dnd} generates LoRA updates from unlabeled
task prompts through a cascaded generator.
For visual personalization,
HyperDreamBooth~\citep{ruiz2024hyperdreambooth} predicts adaptation
weights followed by fine-tuning, whereas
DiffLoRA~\citep{wu2024difflora} and
HyperLoRA~\citep{li2025hyperlora} generate image-conditioned LoRAs
without per-subject optimization.
LoRAGen~\citep{huang2026loragen} combines latent diffusion with
effective-update supervision and a module-aware decoder.

\TaskGenLoRA studies how scaling task--adapter supervision
improves few-shot conditional generation across vision and language.
In vision, it generates classifier-head LoRAs from labeled one-shot
support sets. We reconstruct each effective update
$\Delta W=(\alpha/r)BA$, obtain deterministic SVD-based low-rank
targets, and learn conditional rectified flow directly in this
canonical adapter space without a weight autoencoder.

\paragraph{Weight-space structure and generalization.}
Parameter symmetries motivate weight
alignment~\citep{ainsworth2023git},
canonicalization~\citep{gupta2026deepweightflow}, and
permutation-aware architectures~\citep{zhou2023permutation}.
Learning on LoRAs~\citep{putterman2024learningonloras} develops
invariant and equivariant processing of low-rank factors, while
LoRAGen~\citep{huang2026loragen} addresses factor ambiguity through
effective-update supervision.
These approaches motivate our use of canonical adapter targets
and effective-update comparisons.
High downstream accuracy alone does not establish weight-space
novelty~\citep{zeng2025memorization}.
We therefore evaluate generalization to unseen class combinations
and held-out classes alongside effective-update similarity.

\section{Background and Motivation}
\label{sec:background}
LoRA changes a frozen weight matrix $W_0$ by adding a low-rank
update, $\Delta W=(\alpha/r)BA$~\citep{hu2022lora}, where $W_0\in\mathbb{R}^{d\times d}$, $B\in \mathbb{R}^{d\times r}, A\in\mathbb{R}^{r\times d}$, $d$ is the hidden dimension of backbone model and $r<d$. The two
smaller matrices $A$ and $B$ are optimized instead of $W_0$;
$r$ limits the rank of the update, and $\alpha$ sets its scale.
Ordinary LoRA still requires a separate optimization run for each
new task. We ask whether adapters fitted for earlier tasks can
instead teach a generator to produce an update from a small
labeled support set. During training, we pair each support set
with an adapter fitted offline for the same task. The fitted
adapter supplies the target update; the support examples tell
the generator what task that update should solve. For a new
task, the support set is the only task-specific information
supplied to the generator. It must infer a useful weight update
from a few labeled examples, without fitting a new adapter.

The fitted LoRA factors do not provide consistent target
coordinates. For example, multiplying $B$ by a nonzero number
and dividing $A$ by the same number changes both factors but
leaves $BA$ unchanged. More generally, for any invertible $R$,
$BA=(BR)(R^{-1}A)$. Thus two adapters can make the same change
to the model while having different factor values. We
reconstruct their effective updates $\Delta W$ and obtain
SVD-based factors with fixed ordering and sign choices as the
generator targets~\citep{huang2026loragen}. This reduces
variation due to the choice of factorization and gives the
generator a more consistent representation to learn. The
representation of these factors depends on which layers are
adapted. Section~\ref{sec:method} give the construction.

We model the distribution of these targets using conditional
Flow Matching~\citep{lipman2023flow,liu2023flowstraight}.
During training, we sample Gaussian noise as a starting point
and choose a point on the straight line toward a fitted target.
Given that intermediate point, its position along the path,
and the support examples, the model learns which direction
leads toward the target. At evaluation, it starts from new
Gaussian noise and follows the learned directions to produce
candidate adapters. Because the support set is small, candidate
quality must also be judged from those examples. We select a
candidate using only the labeled support set, without fitting
an adapter with gradients or using query labels. The image and
text generators share this training objective but use different
representations and velocity networks for their adapted layers.

\if{0}Learning to generate neural network parameters offers an alternative to
repeated optimization~\citep{wang2024neural,huang2026loragen}.
\TaskGenLoRA applies this idea to task-specific Low-Rank Adaptation
(LoRA) updates, $\Delta W = (\alpha/r)BA$~\citep{hu2022lora}.
We generate updates to the classifier head for image classification
and selected Transformer projections for text generation, keeping
the base models frozen. Training requires collections of independently
optimized task-specific adapters. Our bank-size ablations motivate
using \(100{,}000\) targets per image dataset--backbone pair and
\(1{,}000\) targets for text generation.

A key challenge is that LoRA factors are not uniquely determined:
for any invertible matrix \(R\), \(BA=(BR)(R^{-1}A)\).
Directly modeling these factors therefore introduces variation
unrelated to the effective update~\citep{huang2026loragen}.
We reduce this ambiguity by reconstructing \(\Delta W\) and computing
its rank-\(r\) SVD, \(\Delta W=U_r\Sigma_rV_r^\top\).
Deterministic canonicalization and normalization yield consistent
representations, organized as vectors for image classification
and structured tokens for text generation.

We learn the resulting conditional adapter distributions using
Flow Matching~\citep{lipman2023flow,liu2023flowstraight}.
Given task information \(c\), a learned velocity field transports
Gaussian noise into canonical LoRA representations.
The velocity architecture follows the representation structure:
a FiLM-conditioned residual network for image
classification~\citep{perez2018film} and a DiT-style Transformer
for text generation~\citep{peebles2023scalable}, both conditioned
on the task and flow timestep.
Together, adapter banks, canonical representations, and conditional
Flow Matching enable task-specific adaptation without optimization
at inference time.

\fi

\section{Proposed Method: \TaskGenLoRA}
\label{sec:method}

\subsection{Overview}
\label{sec:method_overview}
\begin{figure}[ht]
    \centering
    \includegraphics[width=0.99\textwidth]{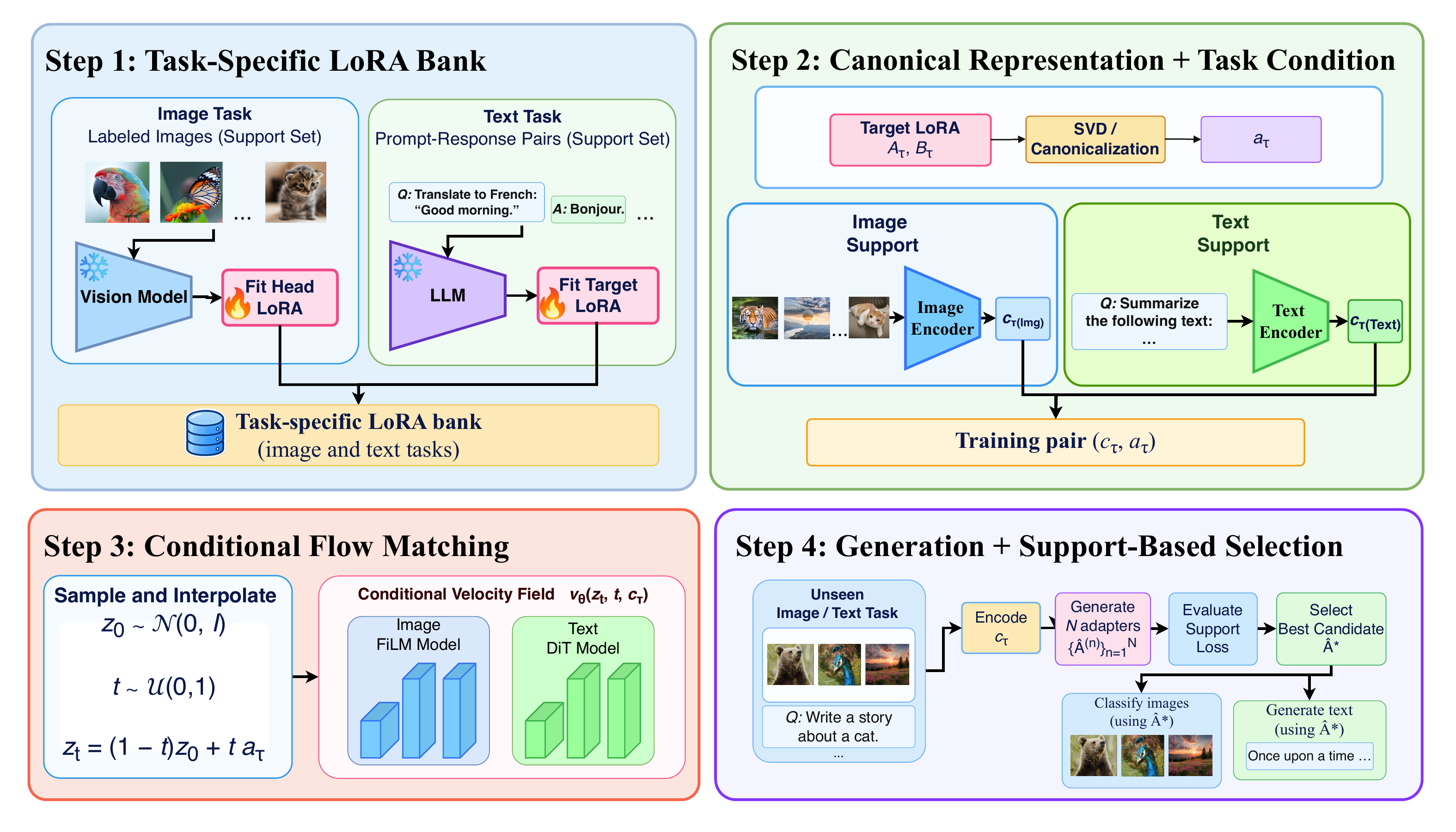}
    \caption{Overview of the four-step pipeline for \TaskGenLoRA.}
    \label{fig:stage_pipeline}
\end{figure}

\TaskGenLoRA has four steps: constructing a bank of fitted task
adapters, representing their effective updates, training a
support-conditioned flow generator, and generating an adapter for
a new task (Figure~\ref{fig:stage_pipeline}). The first three
stages are performed offline. We denote a task by $\tau$, its
labeled support set by
$\mathcal D_\tau^s=\{(x_i,y_i)\}_{i=1}^{N_s}$, its adapter-fitting
set by $\mathcal D_\tau^{\mathrm{fit}}$, and its query set by
$\mathcal D_\tau^q$. The target adapter is fitted on
$\mathcal D_\tau^{\mathrm{fit}}$; the support set conditions
generation, and the query set measures performance. In the image
adapter bank, these sets are disjoint. In text generation,
$\mathcal D_\tau^s\subseteq\mathcal D_\tau^{\mathrm{fit}}$, while
the query set remains disjoint.
The following classifier-head equations describe the image
implementation. The text implementation is summarized in
Table~\ref{tab:app_text_training_recipe}. Let $h_\psi(x)$ be the frozen backbone
features and $f_0(x)=W_0h_\psi(x)+b$ the frozen classifier.
We adapt only its weight matrix through
$\Delta W_\tau=(\alpha/r)B_\tau A_\tau$, giving
$f_\tau(x)=(W_0+\Delta W_\tau)h_\psi(x)+b$.

\paragraph{Step 1: Task-Specific LoRA Bank Construction.}
The conditional generator requires a large collection of task-dependent
parameter solutions from which to learn. We therefore sample many
tasks for each backbone--dataset configuration and optimize one
classifier-head LoRA for every task. For task $\tau$, the backbone, original
classifier weight, and bias remain frozen, and only the LoRA factors are
optimized on $\mathcal D_\tau^{\mathrm{fit}}$:
\begin{equation}
(A_\tau^{*},B_\tau^{*})
=
\arg\min_{A,B}
\frac{1}{|\mathcal D_\tau^{\mathrm{fit}}|}
\sum_{(x,y)\in\mathcal D_\tau^{\mathrm{fit}}}
\mathcal L_{\mathrm{CE}}
\left(
\left[W_0+\frac{\alpha}{r}BA\right]h_\psi(x)+b,\,
y
\right),
\label{eq:target_lora}
\end{equation}
This produces the effective target update
$\Delta W_\tau^*=(\alpha/r)B_\tau^*A_\tau^*$. This optimization is performed only during bank construction, not at deployment.

\paragraph{Step 2: Canonical Adapter Representation}
\label{sec:stage2}

Raw LoRA factors are not unique: different pairs $(A_\tau,B_\tau)$ can represent the same effective weight update. We therefore canonicalize
the trained update $\Delta W_\tau^*$ rather than using its original factors. First, we compute the rank-$r$ SVD of the trained update, $\Delta W_\tau^*=U_\tau\Sigma_\tau V_\tau^\top$. We fix the sign of each retained singular-vector pair using the largest-magnitude entry of its left singular vector as a pivot. Using the resulting sign-adjusted vectors, we construct  $\bar B_\tau = \widetilde U_{\tau,r} \left(\frac{r}{\alpha}\Sigma_{\tau,r}\right)^{1/2}$, $\bar A_\tau=\left(\frac{r}{\alpha}\Sigma_{\tau,r}\right)^{1/2}
\widetilde V_{\tau,r}^{\top}.$ The subscript $r$ denotes the retained components. These factors preserve the trained update: $(\alpha/r)\bar B_\tau\bar A_\tau=\Delta W_\tau^*$. We concatenate and flatten the factors into $u_\tau=\operatorname{vec}(\bar A_\tau,\bar B_\tau)$, then standardize them elementwise as $a_\tau=(u_\tau-\mu)/\sigma$. The mean $\mu$ and
standard deviation $\sigma$ are computed only from the generator-training split. The resulting $a_\tau$ is the generator's
target representation. To describe the task, we combine each support example's frozen feature $h_\psi(x)$ with a learned label embedding. An example-level MLP projects these inputs into tokens, which a Transformer support encoder $E_\phi$ aggregates through a learned \texttt{[CLS]} token. Its output, $c_\tau=E_\phi(\mathcal D_\tau^s)$, is the task condition. Generator training uses the paired condition and target $(c_\tau,a_\tau)$.

\paragraph{Step 3: Conditional LoRA Generator Training.}
Given a task--adapter pair $(c_\tau,a_\tau)$, \TaskGenLoRA learns a
conditional rectified-flow model in the normalized canonical adapter space.
We sample $z_0\sim\mathcal N(0,I)$ and $t\sim\mathcal U(0,1)$ and construct
the linear path
\begin{equation}
z_t=(1-t)z_0+t a_\tau,
\qquad
\mathcal L_{\mathrm{FM}}
=
\mathbb E_{\tau,z_0,t}
\left[
\left\|
v_\theta(z_t,t,c_\tau)
-
(a_\tau-z_0)
\right\|_2^2
\right].
\label{eq:flow_matching}
\end{equation}
The corresponding target velocity is $a_\tau-z_0$.
The support encoder $E_\phi$ and conditional velocity field $v_\theta$ are
trained jointly. The implemented velocity model is a FiLM-conditioned residual MLP. The adapter state $z_t$ is projected into a hidden representation, while the support condition $c_\tau$ and a sinusoidal embedding of the flow time $t$ are projected jointly to provide the conditioning signal. Each residual block uses this signal to apply learned feature-wise scale and shift modulation, and the final layer predicts a velocity vector with the same dimensionality as the adapter representation. The generator therefore learns directly in canonical LoRA parameter space, without a weight autoencoder or latent decoder. Query examples are not used in the Flow Matching objective.

\paragraph{Step 4: Adapter Generation and Support-Based Selection.}
\label{sec:stage4}

For a previously unseen task $\tau$, we first encode its labeled support set to obtain $c_\tau=E_\phi(\mathcal D_\tau^s)$.
No task-specific adapter is optimized with gradients. We draw $N$ independent initial states $z_0^{(n)}\sim\mathcal N(0,I)$ and integrate the learned velocity field using Euler updates:

\begin{equation}
z_{\ell+1}^{(n)}
=
z_\ell^{(n)}
+
\frac{1}{L}
v_\theta
\left(
z_\ell^{(n)},\frac{\ell}{L},c_\tau
\right),
\qquad \ell=0,\ldots,L-1,
\label{eq:euler}
\end{equation}
where $L$ is the number of integration steps and
$n\in\{1,\ldots,N\}$ indexes the candidates. Each terminal state is
denormalized as
$\hat u_\tau^{(n)}=\sigma\odot z_L^{(n)}+\mu$
and reshaped into LoRA factors
$(\hat A_\tau^{(n)},\hat B_\tau^{(n)})$. The resulting candidate update is
$\widehat{\Delta W}_\tau^{(n)}
=(\alpha/r)\hat B_\tau^{(n)}\hat A_\tau^{(n)}$.
We evaluate each candidate using only the labeled support set. Its mean
support cross-entropy is
\[
\mathcal L_{\mathrm{sup}}^{(n)}
=
\frac{1}{|\mathcal D_\tau^s|}
\sum_{(x,y)\in\mathcal D_\tau^s}
\mathcal L_{\mathrm{CE}}
\left(
[W_0+\widehat{\Delta W}_\tau^{(n)}]h_\psi(x)+b,\,
y
\right).
\]
We then select
$n^* = \arg\min_{n\in\{1,\ldots,N\}}\mathcal L_{\mathrm{sup}}^{(n)}$. The selected update is attached to the frozen classifier. In the reported experiments, we generate $N=16$ candidates using $L=96$ Euler steps. Generation and support-based selection require no gradient-based adapter optimization at deployment. For analysis, we also report \emph{Best-of-16}, which selects the
candidate with the highest query accuracy. Because it uses query labels, this oracle selection is unavailable during deployment.

\section{Experiments}
\label{sec:experiments}

We evaluate \TaskGenLoRA in two domains with substantially
different parameter geometries and downstream tasks: episodic
image classification and conditional text generation. We train
the domain-specific generators separately, but both follow the
same central principle: a conditional flow model generates a
canonical LoRA representation conditioned on a small task-specific
support set, avoiding gradient-based adapter fitting at inference.
Our experiments address three questions:
(1) whether generated adapters improve the corresponding frozen
base model;
(2) how they compare with adapted prior generation methods and
gradient-based fine-tuning baselines; and
(3) how adaptation performance changes as the task--adapter
supervision bank grows.

\subsection{Image-Classification Results}
\label{sec:image_results}

Table~\ref{tab:exact_task_baselines} shows that \TaskGenLoRA improves
support-selected accuracy over the frozen baseline across all three
backbones and both datasets under official evaluation. Under the official protocol, CIFAR-100 accuracy reaches {\textbf{95.08\%}} for ViT-S/16, {\textbf{94.28\%}} for EfficientNet-V2-S, and {\textbf{93.43\%}} for ConvNeXt-V2
Tiny, yielding gains of {13.44, 7.37,} and 12.38 percentage points,
respectively. On Tiny-ImageNet, the corresponding accuracies are
{90.04\%, 82.21\%, and 85.15\%}, with gains of {9.92, 2.69,} and {3.98}
points. Generated-mean accuracy also exceeds the frozen baseline in
every setting. Support-based selection provides its largest improvement
for Tiny-ImageNet ViT-S/16, raising official accuracy from \textbf{83.61\%}
to \textbf{90.04\%}, although the query-based Best-of-16 oracle remains higher
throughout. Support-selected adapters outperform the gradient reference
in 10 of the 12 evaluations; Tiny-ImageNet ConvNeXt-V2 Tiny is the
exception under both protocols. Under random evaluation, directly
optimized target LoRAs achieve higher accuracy than support-selected
adapters, but use 10 fitting images per class. \TaskGenLoRA instead
generates adapters from one support image per class without
task-specific gradient updates, demonstrating effective adaptation
from limited task information. Detailed generated-adapter results are provided in Appendix~\ref{app:full_generated_results}, Table~\ref{tab:app_generated_lora_full}.

\begin{table}[!htbp]
    \centering
    \caption{
    \textbf{Image-classification evaluation.}
    Mean 10-way query accuracy (\%) over 100 tasks per dataset using
    the official CIFAR-100 test and Tiny-ImageNet validation splits.
    Support and query images are disjoint. Target LoRA is fitted on
the same one-image-per-class support set used by the generator.
Gain is support-selected minus Frozen Base in percentage points,
computed before rounding. Best-of-$N$ is a query-based oracle
with $N=16$. Row-best accuracies and gains above 10 points are
    bolded and highlighted in \colorbox{hlight_values}{\textbf{blue}} and support-selected are highlighted in \colorbox{hgreen}{\textbf{green}}.}
    \label{tab:exact_task_baselines}
    \footnotesize
    \setlength{\tabcolsep}{3pt}
    \renewcommand{\arraystretch}{1.1}
    \resizebox{\textwidth}{!}{%
    \begin{tabular}{lllrrrrrrr}
        \toprule
        \textbf{Domain} &
        \textbf{Dataset} &
        \textbf{Model} &
        \makecell{\textbf{Frozen}\\\textbf{Base}} &
        \makecell{\textbf{Generated}\\\textbf{mean}} &
        \cellcolor{hgreen}\makecell{\textbf{Support-}\\\textbf{selected}} &
        \textbf{Gain} &
        \makecell{\textbf{Best-of-$N$}\\\textbf{(oracle)}} &
        \makecell{\textbf{Target}\\\textbf{LoRA}} &
        \makecell{\textbf{Full}\\\textbf{SFT}} \\
        \midrule

        \multirow{6}{*}{\makecell[l]{Image\\classification}}
        & \multirow{3}{*}{\makecell[l]{CIFAR-100\\(100 classes)}}
        & ViT-S/16
        & 81.64 & 93.68 & \cellcolor{hgreen}\textbf{95.08}
        & \cellcolor{hlight_values}\textbf{+13.43}
        & \cellcolor{hlight_values}\textbf{96.52}
        & 95.56 & 91.51 \\

        & & EfficientNet-V2-S
        & 86.91 & 94.25 & \cellcolor{hgreen}\textbf{94.28} & +7.37
        & \cellcolor{hlight_values}\textbf{95.64}
        & 93.78 & 90.34 \\

        & & ConvNeXt-V2 Tiny
        & 81.05 & 91.97 & \cellcolor{hgreen}\textbf{93.43}
        & \cellcolor{hlight_values}\textbf{+12.38}
        & \cellcolor{hlight_values}\textbf{95.87}
        & 92.96 & 84.00 \\

        \cmidrule(lr){2-10}

        & \multirow{3}{*}{\makecell[l]{Tiny-ImageNet\\(200 classes)}}
        & ViT-S/16
        & 80.12 & 83.61 & \cellcolor{hgreen}\textbf{90.04 }& +9.92 & 91.68
        & \cellcolor{hlight_values}\textbf{94.73}
        & 87.58 \\

        & & EfficientNet-V2-S
        & 79.52 & 82.17 & \cellcolor{hgreen}\textbf{82.21} & +2.69 & 83.19
        & \cellcolor{hlight_values}\textbf{84.02}
        & 79.52 \\

        & & ConvNeXt-V2 Tiny
        & 81.17 & 85.02 & \cellcolor{hgreen}\textbf{85.15} & +3.98 & 85.58
        & \cellcolor{hlight_values}\textbf{88.15}
        & 87.73 \\

        \bottomrule
    \end{tabular}%
    }
\end{table}

\subsection{Text-Generation Results}
\label{sec:text_results}

Table~\ref{tab:text_main_results} reports results over 200 tasks per dataset
spanning commonsense reasoning, mathematics, SQL, and Python generation.
Conditioned on only 10 support examples, \TaskGenLoRA improves over the base
model on all 14 datasets. The largest gains are 31.68 percentage points on
e-SNLI~\citep{camburu2018esnli}, 21.91 on WikiSQL~\citep{zhong2017seq2sql},
and 13.46 on KodCode-Contest~\citep{xu2025kodcode}, while
CommonGen~\citep{lin2020commongen} improves by 8.68
BLEU-4~\citep{papineni-etal-2002-bleu} points. Mathematical reasoning also
improves, by 0.39 points on GSM8K~\citep{cobbe2021training}, 3.44 on
MATH~\citep{hendrycks2021math}, and 1.17 on MetaMathQA~\citep{yu2024metamath}.
Support-selected performance exceeds the generated mean on every dataset and
outperforms the directly fitted target LoRA on 12 of 14 datasets, the
exceptions being CommonGen and MATH. This comparison favors the targets, which
are optimized on each task's 100-example fitting set, including the 10 support
examples; generated adapters can nevertheless outperform them, although not
universally. Best-of-$N$ remains above support-selected performance throughout,
indicating room to improve selection without query labels. Full SFT achieves
higher scores on all datasets, but it uses three epochs of full-parameter
tuning on each dataset's training pool and therefore relies on substantially
broader supervision.

\begin{table}[!htbp]
    \centering
    \caption{
    \textbf{Text-generation evaluation.}
    Query accuracy (\%) over 200 tasks per dataset (CommonGen: BLEU-4) on {\textbf{Qwen3-1.7B}}. Support and query rows are disjoint. Target LoRA is fitted
    on each task's 100-example fitting set, which contains the support
    examples. Full SFT is full-parameter fine-tuning on the dataset's own
    training pool (best in 3 epochs), decoded on the same query rows.
    Gain is support-selected minus Frozen Base in percentage points,
    computed before rounding. Best-of-$N$ is a query-label oracle with
    $N{=}16$ for the commonsense, SQL, GSM8K, and MATH datasets and $N{=}6$ for MetaMathQA and Python. Row-best accuracies and gains above 10 points
    are bolded and highlighted in
    \colorbox{hlight_values}{\textbf{blue}}, while support-selected results
    are bolded and highlighted in
    \colorbox{hgreen}{\textbf{green}}.
    }
    \label{tab:text_main_results}

    \footnotesize
    \setlength{\tabcolsep}{3pt}
    \renewcommand{\arraystretch}{1.1}

    \resizebox{\textwidth}{!}{%
    \begin{tabular}{llrrrrrrr}
        \toprule
        \textbf{Domain} &
        \textbf{Dataset} &
        \makecell{\textbf{Frozen}\\\textbf{Base}} &
        \makecell{\textbf{Generated}\\\textbf{mean}} &
        \cellcolor{hgreen}
        \makecell{\textbf{Support-}\\\textbf{selected}} &
        \textbf{Gain} &
        \makecell{\textbf{Best-of-$N$}\\\textbf{(oracle)}} &
        \makecell{\textbf{Target}\\\textbf{LoRA}} &
        \makecell{\textbf{Full}\\\textbf{SFT}} \\
        \midrule

        \multirow{5}{*}{Commonsense}
        & ART
        & 68.71
        & 71.48
        & \cellcolor{hgreen}\textbf{71.61}
        & +2.90
        & 74.17
        & 69.27
        & \cellcolor{hlight_values}\textbf{79.62} \\

        & PIQA
        & 70.05
        & 74.98
        & \cellcolor{hgreen}\textbf{75.14}
        & +5.09
        & 77.67
        & 72.42
        & \cellcolor{hlight_values}\textbf{81.10} \\

        & ECQA
        & 65.82
        & 68.59
        & \cellcolor{hgreen}\textbf{68.67}
        & +2.85
        & 71.35
        & 65.55
        & \cellcolor{hlight_values}\textbf{72.94} \\

        & e-SNLI
        & 56.16
        & 87.82
        & \cellcolor{hgreen}\textbf{87.84}
        & \cellcolor{hlight_values}\textbf{+31.68}
        & 89.98
        & 84.66
        & \cellcolor{hlight_values}\textbf{91.44} \\

        & CommonGen
        & 15.23
        & 22.96
        & \cellcolor{hgreen}\textbf{23.91}
        & +8.68
        & 26.09
        & \cellcolor{hlight_values}\textbf{30.85}
        & 25.02 \\

        \cmidrule(lr){1-9}

        \multirow{3}{*}{Math}
        & GSM8K
        & 76.47
        & 76.57
        & \cellcolor{hgreen}\textbf{76.86}
        & +0.39
        & 80.44
        & 76.70
        & \cellcolor{hlight_values}\textbf{80.64} \\

        & MATH
        & 62.17
        & 65.15
        & \cellcolor{hgreen}\textbf{65.61}
        & +3.44
        & 68.99
        & 65.81
        & \cellcolor{hlight_values}\textbf{71.21} \\

        & MetaMathQA
        & 79.17
        & 80.20
        & \cellcolor{hgreen}\textbf{80.34}
        & +1.17
        & \cellcolor{hlight_values}\textbf{84.00}
        & 75.19
        & 83.61 \\

        \cmidrule(lr){1-9}

        \multirow{3}{*}{SQL}
        & gretel
        & 54.10
        & 58.70
        & \cellcolor{hgreen}\textbf{59.02}
        & +4.92
        & 62.49
        & 55.33
        & \cellcolor{hlight_values}\textbf{72.54} \\

        & Spider
        & 38.73
        & 46.16
        & \cellcolor{hgreen}\textbf{46.84}
        & +8.11
        & 52.01
        & 44.61
        & \cellcolor{hlight_values}\textbf{65.51} \\

        & WikiSQL
        & 53.25
        & 74.91
        & \cellcolor{hgreen}\textbf{75.16}
        & \cellcolor{hlight_values}\textbf{+21.91}
        & 77.82
        & 72.85
        & \cellcolor{hlight_values}\textbf{90.07} \\

        \cmidrule(lr){1-9}

        \multirow{3}{*}{Python}
        & KodCode-Filter
        & 22.22
        & 27.23
        & \cellcolor{hgreen}\textbf{27.34}
        & +5.12
        & 30.36
        & 24.52
        & \cellcolor{hlight_values}\textbf{39.09} \\

        & KodCode-Leetcode
        & 16.31
        & 16.94
        & \cellcolor{hgreen}\textbf{17.02}
        & +0.71
        & 20.16
        & 14.53
        & \cellcolor{hlight_values}\textbf{35.56} \\

        & KodCode-Contest
        & 25.50
        & 38.83
        & \cellcolor{hgreen}\textbf{38.96}
        & \cellcolor{hlight_values}\textbf{+13.46}
        & 42.03
        & 34.37
        & \cellcolor{hlight_values}\textbf{53.99} \\

        \bottomrule
    \end{tabular}%
    }
\end{table}

\subsection{Scaling LoRA Banks for Task Adaptation}
\label{sec:bank_scaling}

\begin{figure}[!htbp]
    \centering
    \includegraphics[width=\textwidth]
    {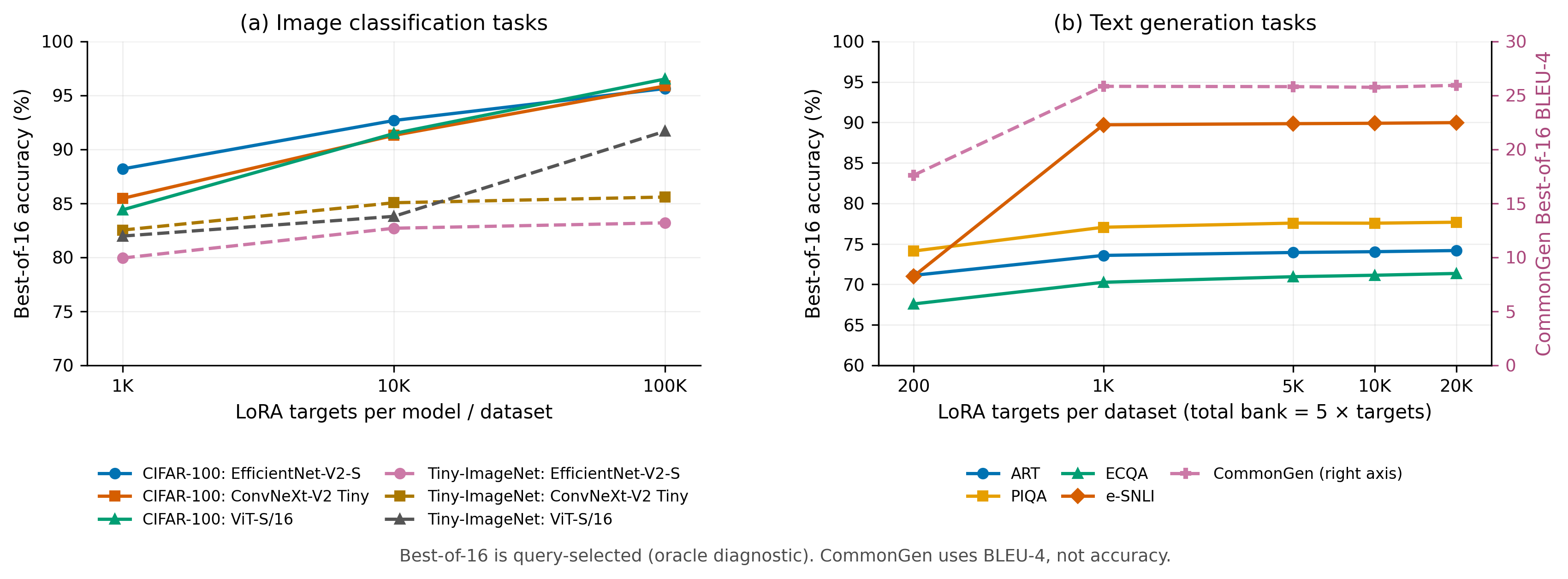}
    \caption{
    \textbf{Effect of Scaling LoRA banks on generated-adapter performance.}
    \textbf{Left:} Image classification tasks, evaluated on
    100 official-split tasks. Counts denote training adapters
    per dataset--backbone pair.
    \textbf{Right:} 5 text datasets evaluated on 200 test tasks.
    Multiple-choice accuracy uses the left axis; CommonGen
    BLEU-4 (dashed) uses the right axis. Counts denote targets
    per dataset, with a total bank 5 times this size.
    }
    \label{fig:bank_scaling}
\end{figure}

We evaluate how increasing the number of task-specific LoRA
adapters used to train the conditional generator affects
adaptation performance. Figure~\ref{fig:bank_scaling} compares
banks of \(1{,}000\), \(10{,}000\), and \(100{,}000\) adapters
on CIFAR-100 and Tiny-ImageNet under the official evaluation
protocol. We study scaling on five commonsense datasets
using \(200\), \(1{,}000\), \(5{,}000\), \(10{,}000\), and
\(20{,}000\) targets per dataset on Qwen3-1.7B~\citep{yang2025qwen3}.
We report Best-of-16 oracle performance to assess candidate
quality independently of support-based selection, keeping
the inference budget fixed at 16 candidates and 96 flow steps.
For image classification, increasing the bank from \(1{,}000\)
to \(100{,}000\) adapters improves accuracy.  Detailed results are provided in Appendix~\ref{app:additional_Bank-Size_abl}, Table~\ref{tab:target_bank_scaling}.
For text tasks, the largest improvements occur between \(200\)
and \(1{,}000\) targets per dataset, particularly on e-SNLI
and CommonGen; further scaling yields comparatively small changes.
Together, these results support scaling offline adapter banks
to improve generation quality at a fixed inference budget. Controls in Appendix~\ref{app:additional_Bank-Size_abl} show that this gain is not explained by training length, and that both the number of fitted adapters and task diversity contribute.

\section{Comparison with Existing LoRA Generation Methods}

\begin{table*}[!htbp]
\centering
\caption{
\textbf{Image-classification evaluation.}
Mean 10-way query accuracy (\%) on 100 official tasks per dataset--backbone pair, using disjoint one-shot support and query images. Prior methods (p-diff~\citep{wang2024neural}, RPG~\citep{wang2025rpg}, DeepWeightFlow~\citep{gupta2026deepweightflow}, DnD~\citep{liang2025dnd}, FLoWN~\citep{saragih2025flown}, and HyperTuning~\citep{phang2023hypertuning}) are adaptations to the same classifier-head LoRA bank, not reproductions of their original benchmarks; RPG-LSTM is the LSTM ablation. Ours is support-selected from 16 samples. Gain is Ours minus Frozen Base (percentage points); Best-of-16 is a query-label oracle. Support LoRA uses SGD on the same support set, and Full SFT is the full-gradient reference evaluated on these tasks. Green marks Ours; blue marks a row-best result outside Ours.
DWFlow is DeepWeightFlow; EffNet-V2-S and ConvNeXt-V2-T are EfficientNet-V2-S and ConvNeXt-V2 Tiny. FLoWN (FLoWN-style) and HyperTune (HyperTuning-style) are re-implementations on the same bank, split, and episodes: FLoWN is latent conditional flow matching with a convolutional VAE and a CAML-style support encoder; HyperTune is a deterministic regressor (MSE) sharing our support encoder and network, producing one adapter per task. These two were run alongside a seed-matched reference run of Ours (94.79 / 94.39 / 93.74 / 89.32 / 82.15 / 85.13, top to bottom), within 0.8 pp of the Support-selected column.
}
\label{tab:image_main_results}
\footnotesize
\setlength{\tabcolsep}{3pt}
\renewcommand{\arraystretch}{1.1}
\resizebox{\textwidth}{!}{%
\begin{tabular}{llrrrrrrrrrrrr}
\toprule
& & &
\multicolumn{6}{c}{\textbf{Adapted comparison methods}} &
\multicolumn{3}{c}{\textbf{\TaskGenLoRA(Ours)}} & & \\
\cmidrule(lr){4-9} \cmidrule(lr){10-12}
\textbf{Dataset} & \textbf{Backbone} &
\makecell{\textbf{Frozen}\\\textbf{Base}} &
\textbf{p-diff} &
\makecell{\textbf{RPG}\\\textbf{LSTM}} &
\textbf{DWFlow} &
\textbf{DnD} &
\textbf{FLoWN} &
\textbf{HyperTune} &
\cellcolor{hgreen}\makecell{\textbf{Support-}\\\textbf{selected}} &
\textbf{Gain} &
\makecell{\textbf{Best-of-$N$}\\\textbf{(oracle)}} &
\makecell{\textbf{Support}\\\textbf{LoRA}} &
\makecell{\textbf{Full}\\\textbf{SFT}} \\
\midrule
\multirow{3}{*}{CIFAR-100}
& ViT-S/16
& 81.64 & 65.99 & 73.47 & 75.81
& \cellcolor{hlight_values}\textbf{95.84}
 & 80.12 & 93.78
& \cellcolor{hgreen}95.08 & +13.43 & 96.52 & 95.47 & 91.51 \\
& EffNet-V2-S
& 86.91 & 87.35 & 87.25 & 87.62
& 90.79
 & 89.30 & 90.23
& \cellcolor{hgreen}\textbf{94.28}
& +7.37 & 95.64 & 93.95 & 90.34 \\
& ConvNeXt-V2-T
& 81.05 & 58.71 & 31.87 & 39.20
& \cellcolor{hlight_values}\textbf{95.11}
 & 88.05 & 91.36
& \cellcolor{hgreen}93.43
& +12.38 & 95.87 & 94.70 & 84.00 \\
\midrule
\multirow{3}{*}{Tiny-ImageNet}
& ViT-S/16
& 80.12 & 56.92 & 54.66 & 78.33
& 93.92
 & 75.82 & 84.23
& \cellcolor{hgreen}90.04
& +9.92 & 91.68
& \cellcolor{hlight_values}\textbf{94.34}
& 87.58 \\
& EffNet-V2-S
& 79.52 & 79.33 & 61.64 & 77.75
& 81.33
 & 81.07 & 81.61
& \cellcolor{hgreen}82.21
& +2.69 & 83.19
& \cellcolor{hlight_values}\textbf{84.04}
& 79.52 \\
& ConvNeXt-V2-T
& 81.17 & 81.42 & 81.18 & 81.41
& 84.65
 & 83.95 & 84.80
& \cellcolor{hgreen}85.15
& +3.98 & 85.58
& \cellcolor{hlight_values}\textbf{91.17}
& 87.73 \\
\bottomrule
\end{tabular}%
}
\end{table*}

\begin{table}[!htbp]
    \centering
    \caption{
    \textbf{Text-generation evaluation.}
    Query accuracy (\%) on 200 tasks per dataset (BLEU-4 for CommonGen) using Qwen3-1.7B and disjoint support and query rows. DnD~\citep{liang2025dnd} and LoRAGen~\citep{huang2026loragen} use the same LoRA bank and 10-example support condition as Ours; LoRAGen is support-selected from 6 samples. Ours is support-selected from 16 samples (6 for MetaMathQA and Python). Gain is Ours minus Frozen Base (percentage points); Best-of-$N$ is a query-label oracle. Target LoRA is fitted on each task's 100 examples, and Full SFT is full-parameter fine-tuning on the dataset training pool. Green marks Ours; blue marks row-best results outside Ours and highlighted gains.
    }
    \label{tab:text_comparison_results}
    \footnotesize
    \setlength{\tabcolsep}{3pt}
    \renewcommand{\arraystretch}{1.1}
    \resizebox{\textwidth}{!}{%
    \begin{tabular}{llrrrrrrrrr}
        \toprule
        & & & \multicolumn{2}{c}{\textbf{Baselines}} & \multicolumn{4}{c}{\textbf{\TaskGenLoRA(Ours)}} & & \\
        \cmidrule(lr){4-5} \cmidrule(lr){6-9}
        \textbf{Domain} & \textbf{Dataset} &
        \makecell{\textbf{Frozen}\\\textbf{Base}} &
        \textbf{DnD} & \textbf{LoRAGen} &
        \makecell{\textbf{Generated}\\\textbf{mean}} &
        \cellcolor{hgreen}\makecell{\textbf{Support-}\\\textbf{selected}} &
        \textbf{Gain} &
        \makecell{\textbf{Best-of-$N$}\\\textbf{(oracle)}} &
        \makecell{\textbf{Target}\\\textbf{LoRA}} &
        \makecell{\textbf{Full}\\\textbf{SFT}} \\
        \midrule
        \multirow{5}{*}{Commonsense}
        & ART       & 68.71 & 67.97 & 64.37 & 71.48 & \cellcolor{hgreen}\textbf{71.61} & +2.90 & 74.17 & 69.27 & \cellcolor{hlight_values}\textbf{79.62} \\
        & PIQA      & 70.05 & 73.43 & 70.67 & 74.98 & \cellcolor{hgreen}\textbf{75.14} & +5.09 & 77.67 & 72.42 & \cellcolor{hlight_values}\textbf{81.10} \\
        & ECQA      & 65.82 & 65.60 & 65.08 & 68.59 & \cellcolor{hgreen}\textbf{68.67} & +2.85 & 71.35 & 65.55 & \cellcolor{hlight_values}\textbf{72.94} \\
        & e-SNLI    & 56.16 & 55.14 & 82.54 & 87.82 & \cellcolor{hgreen}\textbf{87.84} & \cellcolor{hlight_values}\textbf{+31.68} & 89.98 & 84.66 & \cellcolor{hlight_values}\textbf{91.44} \\
        & CommonGen & 15.23 & 15.11 & 16.97 & 22.96 & \cellcolor{hgreen}\textbf{23.91} & +8.68 & 26.09 & \cellcolor{hlight_values}\textbf{30.85} & 25.02 \\
        \cmidrule(lr){1-11}
        \multirow{3}{*}{Math}
        & GSM8K      & 76.47 & 77.08 & 26.62 & 76.57 & \cellcolor{hgreen}\textbf{76.86} & +0.39 & 80.44 & 76.70 & \cellcolor{hlight_values}\textbf{80.64} \\
        & MATH       & 62.17 & 62.25 & 11.58 & 65.15 & \cellcolor{hgreen}\textbf{65.61} & +3.44 & 68.99 & 65.81 & \cellcolor{hlight_values}\textbf{71.21} \\
        & MetaMathQA & 79.17 & 86.56 & 48.40 & 80.20 & \cellcolor{hgreen}\textbf{80.34} & +1.17 & \cellcolor{hlight_values}\textbf{84.00} & 75.19 & 83.61 \\
        \cmidrule(lr){1-11}
        \multirow{3}{*}{SQL}
        & gretel  & 54.10 & 55.24 & 47.40 & 58.70 & \cellcolor{hgreen}\textbf{59.02} & +4.92 & 62.49 & 55.33 & \cellcolor{hlight_values}\textbf{72.54} \\
        & Spider  & 38.73 & 44.96 & 42.90 & 46.16 & \cellcolor{hgreen}\textbf{46.84} & +8.11 & 52.01 & 44.61 & \cellcolor{hlight_values}\textbf{65.51} \\
        & WikiSQL & 53.25 & 58.22 & 47.80 & 74.91 & \cellcolor{hgreen}\textbf{75.16} & \cellcolor{hlight_values}\textbf{+21.91} & 77.82 & 72.85 & \cellcolor{hlight_values}\textbf{90.07} \\
        \cmidrule(lr){1-11}
        \multirow{3}{*}{Python}
        & KodCode-Filter   & 22.22 & 23.07 & 16.95 & 27.23 & \cellcolor{hgreen}\textbf{27.34} & +5.12 & 30.36 & 24.52 & \cellcolor{hlight_values}\textbf{39.09} \\
        & KodCode-Leetcode & 16.31 & 17.75 &  8.46 & 16.94 & \cellcolor{hgreen}\textbf{17.02} & +0.71 & 20.16 & 14.53 & \cellcolor{hlight_values}\textbf{35.56} \\
        & KodCode-Contest  & 25.50 & 25.93 & 26.43 & 38.83 & \cellcolor{hgreen}\textbf{38.96} & \cellcolor{hlight_values}\textbf{+13.46} & 42.03 & 34.37 & \cellcolor{hlight_values}\textbf{53.99} \\
        \bottomrule
    \end{tabular}%
    }
\end{table}

\subsection{Weight-Space and Functional Analysis}
\label{sec:lora_similarity}

\begin{figure}[t]
    \centering
    \includegraphics[width=\linewidth]
    {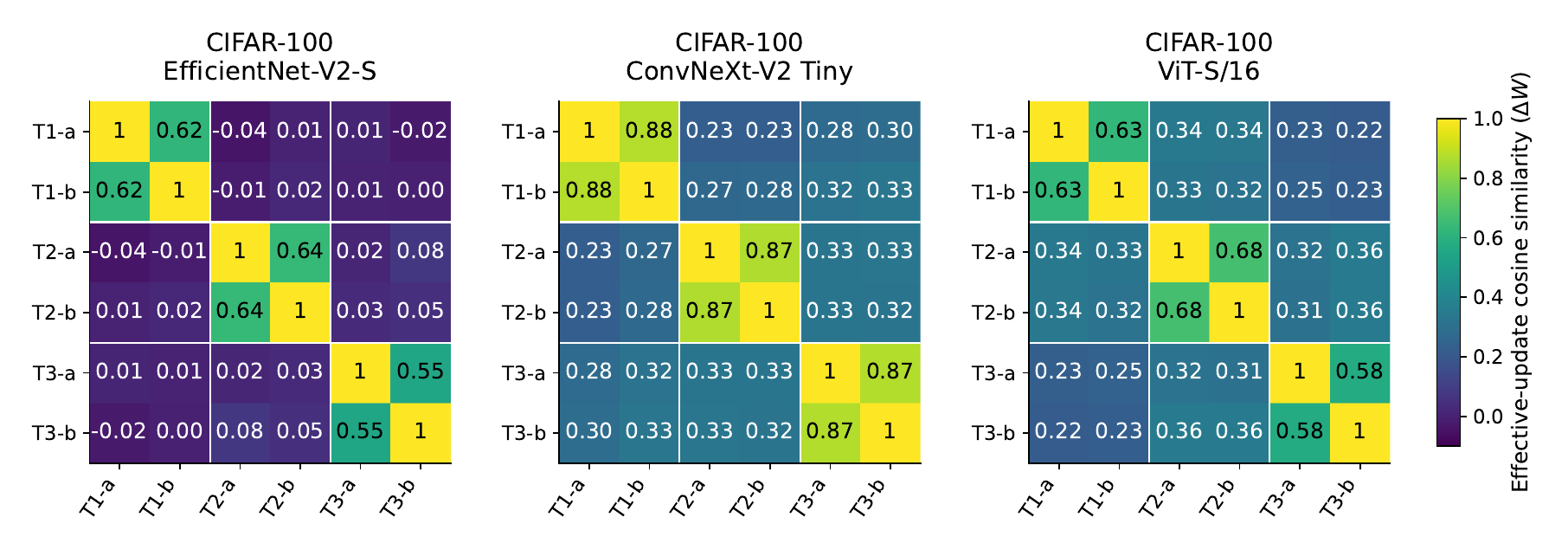}
    \caption{
    \textbf{Task sensitivity of generated image-classification adapters.}
    Pairwise cosine similarity between effective LoRA updates
    $\Delta W=(\alpha/r)BA$ for (T1--T3) 10-way CIFAR-100 tasks.
    Here, a and b denote independently generated adapters.
    The off-diagonal entries within each $2\times2$ diagonal block compare adapters for the same
    task; entries outside these blocks compare different tasks.
    }
    \label{fig:lora_similarity_cifar100}
\end{figure}

\begin{figure}[t]
    \centering
    \includegraphics[width=\linewidth]{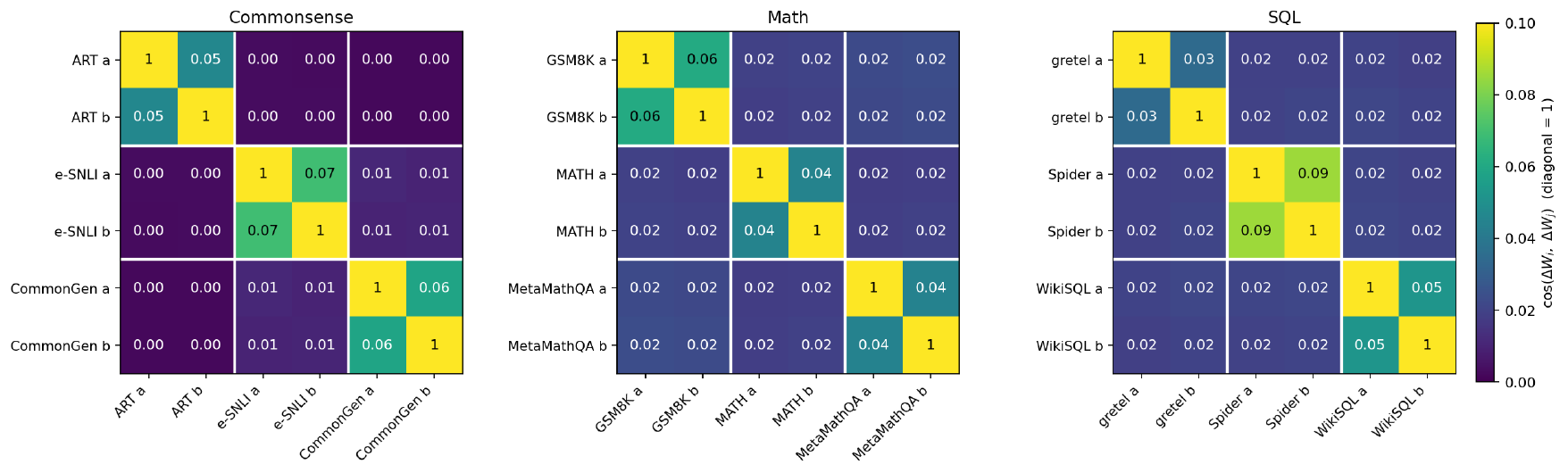}
    \caption{
    \textbf{Task sensitivity of generated text-generation adapters.}
    Pairwise cosine similarity of effective LoRA updates
    $\Delta W=(\alpha/r)BA$ generated by \TaskGenLoRA.
    Within-task and cross-task comparisons characterize how the
    generated updates depend on the conditioning task.
    }
    \label{fig:app_generated_similarity}
\end{figure}

We analyze task sensitivity and alignment with fitted targets
to understand the relationship between generated updates and
adaptation performance. All comparisons use effective weight
updates, $\Delta W=(\alpha/r)BA$, rather than individual
LoRA factors. For task sensitivity, we generate two adapters independently
for each sampled task and compare their pairwise cosine
similarities. Figure~\ref{fig:lora_similarity_cifar100} shows
three CIFAR-100 tasks across three backbones.
Updates generated for the same task are generally more similar
than updates generated for different tasks, suggesting that
independent samples retain structure associated with their
conditioning task. Figure~\ref{fig:app_generated_similarity}
presents the corresponding analysis for text generation.
To examine whether alignment with a fitted target predicts
adaptation quality, we use a separate diagnostic
evaluation of 100 randomly sampled image-classification tasks
per dataset--backbone pair. Complete paired statistics are provided in
Appendix ~\ref{tab:paired_100-Task_Similarity}.  Figures~\ref{fig:app_image_similarity} and~\ref{fig:app_text_similarity}.

\TaskGenLoRA eliminates deployment-time gradient updates.
On matched hardware, a single Euler step stays within 0.3 points of 96 steps on five of six image
settings (four steps on the sixth) and takes 9--13~ms per task, against 12--47~ms for
Support LoRA. \TaskGenLoRA still uses more FLOPs and is 1--6 points less
accurate than Support LoRA on four settings, so its benefit is
gradient-free, fixed-cost adaptation rather than lower compute; details
are in Appendix~\ref{app:latency_frontier}.
For text, on the five commonsense datasets, a single adapter generated
with one Euler step is as accurate as one generated with 96 steps (64.83
against 64.19) and takes 0.07\,s, against 0.63\,s for a 10-step gradient
fit on the same 10 support examples, which reaches 57.74
(Appendix~\ref{app:text_fewstep}, Table~\ref{tab:app_text_fewstep}).

\section{Discussion and Conclusion}
\label{sec:conclusion}

We introduced \TaskGenLoRA, a framework that learns to generate
task-specific LoRA adapters from a small set of support examples.
By combining SVD-based canonicalization with a conditional flow
model, \TaskGenLoRA enables few-shot adaptation to new tasks
without gradient-based adapter fitting at deployment.
Experiments on image classification and text generation
show substantial improvements over frozen models, and in several
settings the generated adapters also outperform directly fitted
LoRA targets. Scaling task--adapter banks from \(1\mathrm{K}\) to
\(100\mathrm{K}\) improves support-selected performance across
all six dataset--backbone settings, whereas the gains from scaling
the text adapter bank are more task-dependent.
These findings suggest that fitted adapters can serve as reusable
training data. Larger banks improve generation quality at a fixed inference budget, although the
benefits vary with the task and backbone.
Our results further indicates that useful adaptation does not need to
reproduce the fitted target, highlighting the importance
of evaluating generated adapters by their downstream performance
The remaining gap between support-selected and oracle performance
motivates better selection from few examples. Future work
could extend adaptation to deeper vision layers and reduce the costs
of bank construction and sampling. On text datasets outside generator training, transfer is positive but not uniform: gains are small on five multiple-choice datasets (Appendix~\ref{app:unseen_text_datasets}), mixed on math, Python and SQL (Appendix~\ref{app:unseen_text_more}), and reach 20.9 and 8.2 points on e-SNLI and CommonGen when each is held out of generator training (Appendix~\ref{app:text_lodo}). Two limits of scope apply. First, \TaskGenLoRA does not transfer to classes outside the bank, because the adapter edits fixed class rows of the classifier head (Appendix~\ref{app:heldout_classes}); adding the frozen classifier as a candidate in support-based selection detects this failure from the support set alone (Appendix~\ref{app:frozen_candidate}). Second, in our text benchmark adaptation is at the level of the dataset rather than the individual task (Appendix~\ref{app:text_support_controls}). Overall, our results point to
scaling task--adapter supervision as a promising direction for
learning adaptation directly in weight space.

\subsection*{AI Use Statement}
In this work, we used generative AI tools for drafting the paper in LaTex, assists in coding to write simple helper functions.
We have not used generative AI tools for writing the methods, proposing or refining research hypotheses, creating or modifying datasets, designing experiments, interpreting experimental results, or writing substantive sections
of the paper and the rest of the required disclosure tasks are not applicable to this work.
Additionally, we used generative AI tools for assisting with coding and debugging
of helper scripts, preparing \LaTeX{} drafts, formatting tables and, refining figures.
We have reviewed all AI-assisted work. OpenAI ChatGPT and Codex were used as assistive tools; all AI-generated or modified
helper code was inspected and tested by the authors, and all AI-assisted
\LaTeX{}, tables, figures, and manuscript edits were reviewed and revised by the
authors. We take responsibility for the final content of this work,
including text, claims or artifacts produced with the aid of generative AI.

\subsection*{Reproducibility Statement}

We provide the information necessary to reproduce our experiments throughout
the main paper and appendices, including task and data construction, data splits,
adapter-bank construction, canonicalization, generator training, sampling and
support-based selection, hyperparameters, random seeds, and evaluation protocols.
The supplementary material includes anonymized implementation and evaluation
code, experiment configurations, and scripts corresponding to the four stages of
\TaskGenLoRA. The task-specific LoRA banks will be released through a public data
repository upon acceptance; scripts and configurations for reconstructing the
banks are included in the supplementary material.

\bibliography{iclr2027_conference}
\bibliographystyle{iclr2027_conference}

\clearpage
\appendix

\addtocontents{toc}{\protect\setcounter{tocdepth}{2}}

\renewcommand{\contentsname}{Appendix}
\tableofcontents

\clearpage

\section{Notation}
\label{app:notation}

Table~\ref{tab:notation} summarizes the notation used to describe
\TaskGenLoRA.

\begin{table}[H]
    \centering
    \caption{
    Notation for task construction, canonical LoRA representation,
    conditional flow matching, and adapter generation.
    Matrix dimensions refer to a single adapted weight matrix.
    Classifier equations describe the image implementation.
    }
    \label{tab:notation}
    \small
    \setlength{\tabcolsep}{5pt}
    \renewcommand{\arraystretch}{1.1}

    \begin{tabular}{@{}p{0.28\textwidth}p{0.67\textwidth}@{}}
        \toprule
        \textbf{Symbol} & \textbf{Description} \\
        \midrule
        \multicolumn{2}{@{}l}{\textbf{Tasks and data}} \\
        \midrule

        $\tau,\ (x,y)$
        & Task index and an input--output example, respectively. \\

        $\mathcal D_\tau^s,\ N_s$
        & Labeled support set and its size; used for conditioning
          and candidate selection. \\

        $\mathcal D_\tau^{\mathrm{fit}}$
        & Target-adapter fitting set; disjoint from support in
          the image bank and containing support for text. \\

        $\mathcal D_\tau^q$
        & Query evaluation set, disjoint from support and fitting. \\

        \midrule
        \multicolumn{2}{@{}l}{\textbf{Base model and LoRA updates}} \\
        \midrule

        $h_\psi(x),\ \psi$
        & Backbone features and frozen backbone parameters. \\

        $d_{\mathrm{in}},\ d_{\mathrm{out}}$
        & Input and output dimensions of the adapted weight matrix. \\

        $W_0,\ b$
        & Frozen classifier weight in
          $\mathbb R^{d_{\mathrm{out}}\times d_{\mathrm{in}}}$
          and bias in $\mathbb R^{d_{\mathrm{out}}}$. \\

        $f_0(x),\ f_\tau(x)$
        & Frozen and adapted classifier logits:
          $W_0h_\psi(x)+b$ and
          $(W_0+\Delta W_\tau)h_\psi(x)+b$. \\

        $r,\ \alpha$
        & LoRA rank and scaling parameter, respectively. \\

        $A_\tau,\ B_\tau$
        & LoRA factors in $\mathbb R^{r\times d_{\mathrm{in}}}$
          and $\mathbb R^{d_{\mathrm{out}}\times r}$, respectively. \\

        $\Delta W_\tau$
        & Effective update, $\Delta W_\tau=(\alpha/r)B_\tau A_\tau$. \\

        $A_\tau^*,\ B_\tau^*,\ \Delta W_\tau^*$
        & Fitted target factors and their effective update,
          obtained using $\mathcal D_\tau^{\mathrm{fit}}$. \\

        \midrule
        \multicolumn{2}{@{}l}{\textbf{Canonical representation and conditioning}} \\
        \midrule

        $U_\tau,\ \Sigma_\tau,\ V_\tau$
        & SVD components:
          $\Delta W_\tau^*=U_\tau\Sigma_\tau V_\tau^\top$. \\

        $\widetilde U_{\tau,r},\
         \Sigma_{\tau,r},\
         \widetilde V_{\tau,r}$
        & Retained SVD components, with paired sign adjustment
          applied to the singular vectors; $r$ denotes
          the retained components. \\

        $\bar A_\tau,\ \bar B_\tau$
        & SVD-based canonical factors satisfying
          $(\alpha/r)\bar B_\tau\bar A_\tau=\Delta W_\tau^*$. \\

        $\operatorname{vec}(\cdot,\cdot),\ u_\tau$
        & Factor flattening and concatenation in a fixed order;
          $u_\tau=\operatorname{vec}(\bar A_\tau,\bar B_\tau)$. \\

        $\mu,\ \sigma$
        & Elementwise mean and standard deviation of $u_\tau$,
          computed from the generator-training split only. \\

        $a_\tau$
        & Standardized target vector,
          $a_\tau=(u_\tau-\mu)/\sigma$,
          using elementwise division. \\

        $E_\phi,\ c_\tau$
        & Support encoder with trainable parameters $\phi$
          and task condition $c_\tau=E_\phi(\mathcal D_\tau^s)$. \\

        \midrule
        \multicolumn{2}{@{}l}{\textbf{Flow training and adapter generation}} \\
        \midrule

        $z_0,\ t$
        & Initial noise $z_0\sim\mathcal N(0,I)$ matching
          the dimension of $a_\tau$, and flow time
          $t\sim\mathcal U(0,1)$. \\

        $z_t$
        & Interpolated training state,
          $z_t=(1-t)z_0+t\,a_\tau$. \\

        $v_\theta(z_t,t,c_\tau)$
        & Conditional velocity network with trainable
          parameters $\theta$. \\

        $\mathcal L_{\mathrm{FM}}$
        & Mean squared velocity error:
          $\mathbb E_{\tau,z_0,t}
          [\|v_\theta(z_t,t,c_\tau)-(a_\tau-z_0)\|_2^2]$. \\

        $N,\ n$
        & Number of generated candidates and candidate index,
          $n\in\{1,\ldots,N\}$. \\

        $L,\ \ell$
        & Number of Euler steps and update index,
          $\ell=0,\ldots,L-1$; step size is $1/L$. \\

        $z_\ell^{(n)}$
        & Candidate $n$'s integration state at time $\ell/L$;
          $z_L^{(n)}$ is its terminal state. \\

        $\hat u_\tau^{(n)},\ \odot$
        & Denormalized vector
          $\hat u_\tau^{(n)}=\sigma\odot z_L^{(n)}+\mu$,
          where $\odot$ denotes elementwise multiplication. \\

        $\hat A_\tau^{(n)},\ \hat B_\tau^{(n)}$
        & Generated factors unpacked from $\hat u_\tau^{(n)}$,
          with the same dimensions as $A_\tau,B_\tau$. \\

        $\widehat{\Delta W}_\tau^{(n)}$
        & Candidate update,
          $(\alpha/r)\hat B_\tau^{(n)}\hat A_\tau^{(n)}$. \\

        $\mathcal L_{\mathrm{CE}},\
         \mathcal L_{\mathrm{sup}}^{(n)}$
        & Cross-entropy loss and candidate $n$'s mean
          cross-entropy on the support set, respectively. \\

        $n^*$
        & Support-selected index,
          $n^*=\arg\min_{n\in\{1,\ldots,N\}}
          \mathcal L_{\mathrm{sup}}^{(n)}$. \\

        \bottomrule
    \end{tabular}
\end{table}

\FloatBarrier

\FloatBarrier
\section{Hyperparameters of \TaskGenLoRA Models}
\label{app:hyperparameters}

Tables~\ref{tab:app_training_recipe}
and~\ref{tab:app_text_training_recipe} summarize the target-adapter,
generator-training, and evaluation configurations for image
classification and text generation, respectively.
Image generators are trained separately for each backbone--dataset
pair. The text configuration corresponds to the shared generator
trained on \(140{,}000\) adapters across 14 datasets.
Bank-size ablations vary the target counts as described in
Appendix~\ref{app:lora_bank}.

\newpage
\subsection{Image-classification configuration.}

\begin{table}[!htbp]
\centering
\caption{
\textbf{Image-classification configuration.}
Target construction, generator architecture, training, and evaluation
settings. Backbone-specific values are ordered as ViT-S/16,
EfficientNet-V2-S, and ConvNeXt-V2 Tiny.
}
\label{tab:app_training_recipe}
\label{tab:app_generator_configs}

\small
\setlength{\tabcolsep}{5pt}
\renewcommand{\arraystretch}{1.08}

\begin{tabular*}{\textwidth}{@{\extracolsep{\fill}}lp{0.60\textwidth}@{}}
\toprule
\textbf{Setting} & \textbf{Value} \\
\midrule
\multicolumn{2}{l}{\textbf{Task and target-adapter configuration}} \\
Datasets & CIFAR-100 and Tiny-ImageNet \\
Backbones & ViT-S/16, EfficientNet-V2-S, ConvNeXt-V2 Tiny \\
Target-bank size & 100,000 tasks per backbone--dataset pair \\
Generator train / validation & 90,000 / 10,000 tasks \\
Task arity & 10 classes \\
Support set & 1 labeled image/class \\
Target-LoRA fitting set & 10 additional images/class \\
Query set & 20 images/class, disjoint from support and fitting \\
Adapted module & Existing classifier-head weight \\
Classifier output dimension & 100 for CIFAR-100; 200 for Tiny-ImageNet \\
LoRA rank / scaling / dropout & \(r=32,\ \alpha=64,\ 0\) \\
Target representation & Normalized deterministic canonical SVD factors \\
\midrule
\multicolumn{2}{l}{\textbf{Generator architecture}} \\
Support input & Cached frozen features with class-label embeddings (indexed by dataset class) \\
Support Transformer & Hidden width 1024; 6 layers; 16 heads \\
Task-condition dimension & 1024 \\
Label / time embedding dimension & 128 / 128 \\
Velocity architecture & FiLM-modulated residual network \\
CIFAR-100 velocity width & 5120 / 4096 / 4096 \\
CIFAR-100 velocity depth & 12 / 10 / 10 \\
CIFAR-100 velocity dropout & 0.15 / 0.10 / 0.20 \\
Tiny-ImageNet velocity width & 4096 for all backbones \\
Tiny-ImageNet velocity depth & 10 for all backbones \\
Tiny-ImageNet velocity dropout & 0.10 for all backbones \\
\midrule
\multicolumn{2}{l}{\textbf{Generator training and checkpoint selection}} \\
Optimizer / learning rate & Adafactor / \(10^{-3}\) \\
CIFAR-100 weight decay & 0.01 / 0.01 / 0.02 \\
Tiny-ImageNet weight decay & 0.01 for all backbones \\
Batch size / gradient accumulation & 64 / 1 \\
Gradient clipping & 1.0 \\
Warm-up & 5 epochs \\
Learning-rate schedule & Cosine decay; minimum LR ratio 0.05 \\
Maximum training budget & 120 epochs \\
Early-stopping patience & 15 epochs \\
Minimum validation improvement & \(10^{-4}\) \\
Checkpoint selection & Lowest validation flow loss \\
\midrule
\multicolumn{2}{l}{\textbf{Sampling and official evaluation}} \\
Evaluation tasks & 100 per backbone--dataset pair \\
Evaluation pool & CIFAR-100 test; Tiny-ImageNet validation \\
Support / query separation & Disjoint image indices within each task \\
Generated adapters/task & 16 \\
Flow integration & 96 Euler steps \\
Deployable candidate selection & Lowest labeled-support loss \\
Reported query metrics & Frozen, generated mean, support-selected, Best-of-16 \\
Oracle diagnostic & Best-of-16 selected using query accuracy \\
Evaluation seed & 9147 \\
\bottomrule
\end{tabular*}
\end{table}

\FloatBarrier

\newpage

\subsection{Text-generation configuration.}

\begin{table}[!htbp]
\centering
\caption{
\textbf{Text-generation configuration.}
Target construction, generator architecture, training, and evaluation
settings for the shared 14-dataset generator.
Candidate counts are those of Table~\ref{tab:text_main_results} and
Appendix~\ref{app:implementation}; commonsense bank-size ablations use 16 candidates.
}
\label{tab:app_text_training_recipe}
\label{tab:app_text_sampling_recipe}

\small
\setlength{\tabcolsep}{5pt}
\renewcommand{\arraystretch}{1.08}

\begin{tabular*}{\textwidth}{@{\extracolsep{\fill}}lp{0.60\textwidth}@{}}
\toprule
\textbf{Setting} & \textbf{Value} \\
\midrule
\multicolumn{2}{l}{\textbf{Task and target-adapter configuration}} \\
Base model & Qwen3-1.7B (frozen) \\
Domains & Commonsense, Math, SQL, and Python \\
Target-bank size & 140,000 tasks: 14 datasets \(\times\) 10,000 \\
Generator train / validation & 138,600 / 1,400 tasks \\
Task composition & Rows from a single dataset \\
Support set & 10 rows/task, drawn from the fitting set \\
Target-LoRA fitting set & 100 rows/task \\
Query set & 100 rows/task, disjoint from fitting rows \\
Adapted modules & \texttt{gate\_proj}, \texttt{up\_proj}, and
\texttt{down\_proj} in all 28 layers \\
LoRA rank / scaling / dropout & \(r=8,\ \alpha=16,\ 0\) \\
Target-LoRA optimizer & AdamW \\
Target-LoRA learning rate & \(5\times10^{-4}\) \\
Target-LoRA batch size / steps & 8 / 100 \\
Target-LoRA loss & Response-token negative log-likelihood \\
Target representation & Deterministic canonical SVD factors \\
\midrule
\multicolumn{2}{l}{\textbf{Generator architecture}} \\
Condition dimension & 4096 \\
Support Transformer & Hidden width 1024; 4 layers; 16 heads \\
Time embedding dimension & 1536 \\
Velocity architecture & DiT with adaLN-single \\
Velocity blocks / width / heads & 24 / 1536 / 24 \\
Condition dropout & 0.1 \\
\midrule
\multicolumn{2}{l}{\textbf{Generator training and checkpoint selection}} \\
Optimizer / learning rate & AdamW / \(10^{-4}\) \\
Batch size / gradient accumulation & 128 / 1 \\
Gradient clipping & 1.0 \\
Warm-up & 1,000 steps \\
Learning-rate schedule & Cosine decay; minimum LR ratio 0.1 \\
Maximum training budget & 21,900 steps \\
Validation interval & 500 steps \\
Checkpoint selection & Validation flow loss \\
Observed stopping point & Step 14,000 (approximately 12.9 epochs);
validation loss plateaued \\
\midrule
\multicolumn{2}{l}{\textbf{Sampling and evaluation}} \\
Evaluation tasks & 200 per dataset \\
Evaluation pool & Official test split of each dataset \\
Support / query separation & Support is a subset of fitting rows;
query rows are disjoint from fitting rows \\
Generated adapters/task & 16 for Commonsense, SQL, GSM8K, and MATH;
6 for MetaMathQA and Python \\
Flow integration & 96 Euler steps \\
Deployable candidate selection & Highest support score \\
Query metrics & Accuracy for multiple-choice tasks; BLEU-4 for
CommonGen; task-specific correctness, execution accuracy, or pass rate
for Math, SQL, and Python \\
Oracle diagnostic & Best-of-\(N\) selected using query performance \\
Evaluation seed & 0 \\
\bottomrule
\end{tabular*}
\end{table}

\FloatBarrier

\FloatBarrier
\section{Implementation Details of the \TaskGenLoRA Framework}
\label{app:implementation}
\label{app:generator_details}

This appendix describes support conditioning, generator architectures,
flow training, and evaluation for \TaskGenLoRA. Target-bank construction
and canonicalization are described in Appendix~\ref{app:lora_bank}, and
full hyperparameters are listed in Appendix~\ref{app:hyperparameters}.

\subsection{Pipeline Overview}

\TaskGenLoRA fits task-specific target adapters, converts them into
canonical representations, and trains a conditional flow generator on
the resulting support--adapter pairs. Image generators are trained
separately for each dataset--backbone pair. For text, a single generator
is trained on 140,000 target tasks from 14 datasets (10,000 per dataset),
with 138,600 used for training and 1,400 for validation.

Image tasks use one support image, ten separate fitting images, and
twenty query images per class. Text tasks use 100 fitting rows, ten of
which serve as support, and 100 disjoint query rows. Query examples are
never used to fit target adapters or to train the generator. At
deployment, the generator produces candidate adapters from the support
condition and independent Gaussian noise; one candidate is selected
using support examples only and evaluated on the query set, with no
task-specific gradient updates.

\subsection{Generator Architectures}

\paragraph{Image classification.}
We freeze the backbone, classifier weight, and classifier bias of the
checkpoint used to build the target bank, and cache all image features.
Each task has ten classes with one support image per class. A six-layer
support Transformer (hidden dimension 1024, 16 heads) takes the ten
feature vectors together with learned 128-dimensional label
embeddings, one per dataset class (indexed by the dataset class, not by
the position of the class within the task), and produces a
1024-dimensional task representation \(c_{\tau}\). The labels identify
the classes of the support set; the
classifier keeps its dataset-wide output space (100 logits for
CIFAR-100, 200 for Tiny-ImageNet).

The velocity network is a FiLM-modulated residual network that operates
on the normalized canonical adapter vector, conditioned on \(c_{\tau}\)
and a 128-dimensional flow-time embedding. Its width, depth, dropout,
and weight decay vary by dataset--backbone pair. After integration, the
output is denormalized with training-partition statistics and decoded
into a low-rank update \(\Delta W=(\alpha/r)BA\), which is applied only
to the classifier-head weight.

\paragraph{Text generation.}
Text adapters modify \texttt{gate\_proj}, \texttt{up\_proj}, and
\texttt{down\_proj} in all 28 layers of a frozen Qwen3-1.7B; all other
weights remain fixed. To make bank construction efficient, several
adapters (four, or eight for short commonsense examples) are fitted
concurrently on a shared backbone, with each batch row routed through
its own adapter and per-adapter losses kept separate. Task-derived seeds
make fitting reproducible and resumable across shards.

For conditioning, each support row is formatted as
``Question: \(x\) / Answer: \(y\)'', and the frozen model's hidden
states after the answer marker and at the sequence end are concatenated
into a cached 4096-dimensional feature. Unlike the image setting, the
ten support rows are drawn from the adapter's fitting set, while query
rows remain disjoint. A four-layer support Transformer (hidden dimension
1024, 16 heads) encodes these features. Canonical adapter factors are
arranged as structured tokens for a DiT velocity network with 24 blocks,
width 1536, and 24 heads, conditioned via adaLN-single. Generated
representations are decoded into low-rank factors and loaded into the
frozen model.

\subsection{Flow Training and Checkpoint Selection}

The generator is trained with a conditional flow objective to predict
velocities between Gaussian noise and canonical target adapters. Only
the support encoder and velocity network are updated.

\paragraph{Image generators.}
Each generator uses 90,000 training and 10,000 validation tasks, and is
trained with Adafactor (learning rate \(10^{-3}\), batch size 64, five
warm-up epochs, cosine decay, gradient clipping at 1.0) for up to 120
epochs, with early-stopping patience of 15 epochs and minimum
improvement \(10^{-4}\). We evaluate the checkpoint with the lowest
validation flow loss, not necessarily the last epoch.
Table~\ref{tab:app_generator_training_summary} reports canonical-vector
dimensions, selected epochs, and flow losses for all image generators,
including the separate Tiny-ImageNet seen-180 generators. Most runs
select a late epoch close to the 120-epoch budget, while the ViT-S/16
generators stop early; in all cases the train--validation gap at the
selected epoch is small.

\begin{table}[t]
\centering
\caption{
Flow-generator training summary. ``Train at best'' and ``Best validation''
are measured at the same validation-selected epoch.
}
\label{tab:app_generator_training_summary}

\scriptsize
\setlength{\tabcolsep}{3.0pt}
\renewcommand{\arraystretch}{1.12}

\begin{adjustbox}{max width=\textwidth}
\begin{tabular}{llrrrrrr}
\toprule

\textbf{Target pool} &
\textbf{Backbone} &
\textbf{Vector dim.} &
\textbf{Best epoch} &
\textbf{Train at best} &
\textbf{Best val.} &
\textbf{Final epoch} &
\textbf{Final train / val.} \\
\midrule

CIFAR-100 all-100
& ViT-S/16
& 15,488 & 32 & 1.6284 & 1.7007 & 47
& 1.5726 / 1.7151 \\

CIFAR-100 all-100
& EfficientNet-V2-S
& 44,160 & 117 & 1.4582 & 1.5172 & 120
& 1.4578 / 1.5216 \\

CIFAR-100 all-100
& ConvNeXt-V2 Tiny
& 27,776 & 118 & 1.2779 & 1.3301 & 120
& 1.2781 / 1.3316 \\

Tiny all-200
& ViT-S/16
& 18,688 & 50 & 1.6434 & 1.7024 & 65
& 1.6169 / 1.7054 \\

Tiny all-200
& EfficientNet-V2-S
& 47,360 & 112 & 1.1765 & 1.1913 & 120
& 1.1764 / 1.1929 \\

Tiny all-200
& ConvNeXt-V2 Tiny
& 30,976 & 110 & 1.3029 & 1.3848 & 120
& 1.3010 / 1.3868 \\

Tiny seen-180
& ViT-S/16
& 18,688 & 51 & 1.6384 & 1.6995 & 66
& 1.6104 / 1.7057 \\

Tiny seen-180
& EfficientNet-V2-S
& 47,360 & 110 & 1.1772 & 1.1893 & 120
& 1.1772 / 1.1895 \\

Tiny seen-180
& ConvNeXt-V2 Tiny
& 30,976 & 118 & 1.2953 & 1.3689 & 120
& 1.2949 / 1.3704 \\

\bottomrule
\end{tabular}
\end{adjustbox}
\end{table}

\paragraph{Text generator.}
The shared text generator is trained with AdamW (learning rate
\(10^{-4}\), batch size 128, 1,000 warm-up steps, cosine decay, gradient
clipping at 1.0, condition dropout 0.1), with validation every 500
steps. Training was stopped at step 14,000 (about 12.9 epochs), before
the 21,900-step budget, once validation loss had plateaued; the final
checkpoint is therefore also the validation-selected one.
Table~\ref{tab:app_text_generator_training_summary} breaks down its flow
loss by dataset, using 100 training tasks, 100 held-out validation
tasks, and 200 test-task target adapters per dataset. These are
parameter-space diagnostics, not downstream accuracy, and test-target
losses are not used for checkpoint selection. Train, validation, and
test losses are close for every dataset, indicating little overfitting
to the training tasks, while loss levels vary considerably across
datasets.

\begin{table}[t]
\centering
\caption{
Flow-generator training summary for the text experiments. One generator is
trained on all 140,000 target tasks; rows split its loss by dataset. ``Train at
best'', ``Best val.'' and ``Best test'' are measured at the validation-selected
epoch, on 100 training tasks, the 100 held-out validation tasks and the 200
test-task target LoRAs of each dataset. Training was stopped once validation
loss was flat, so the final epoch coincides with the best one.
}
\label{tab:app_text_generator_training_summary}

\scriptsize
\setlength{\tabcolsep}{3.0pt}
\renewcommand{\arraystretch}{1.12}

\begin{adjustbox}{max width=\textwidth}
\begin{tabular}{llrrrrrrr}
\toprule

\textbf{Target pool} &
\textbf{Backbone} &
\textbf{Vector dim.} &
\textbf{Best epoch} &
\textbf{Train at best} &
\textbf{Best val.} &
\textbf{Best test} &
\textbf{Final epoch} &
\textbf{Final train / val. / test} \\
\midrule

ART
& Qwen3-1.7B
& 5,505,024 & 12.9 & 1.1077 & 1.1081 & 1.1483 & 12.9
& 1.1077 / 1.1081 / 1.1483 \\

PIQA
& Qwen3-1.7B
& 5,505,024 & 12.9 & 1.1644 & 1.1619 & 1.1703 & 12.9
& 1.1644 / 1.1619 / 1.1703 \\

ECQA
& Qwen3-1.7B
& 5,505,024 & 12.9 & 1.2433 & 1.2490 & 1.2462 & 12.9
& 1.2433 / 1.2490 / 1.2462 \\

e-SNLI
& Qwen3-1.7B
& 5,505,024 & 12.9 & 1.4761 & 1.4763 & 1.4894 & 12.9
& 1.4761 / 1.4763 / 1.4894 \\

CommonGen
& Qwen3-1.7B
& 5,505,024 & 12.9 & 1.4536 & 1.4544 & 1.5126 & 12.9
& 1.4536 / 1.4544 / 1.5126 \\

GSM8K
& Qwen3-1.7B
& 5,505,024 & 12.9 & 1.5978 & 1.5947 & 1.6006 & 12.9
& 1.5978 / 1.5947 / 1.6006 \\

MATH
& Qwen3-1.7B
& 5,505,024 & 12.9 & 1.7149 & 1.7133 & 1.7180 & 12.9
& 1.7149 / 1.7133 / 1.7180 \\

MetaMathQA
& Qwen3-1.7B
& 5,505,024 & 12.9 & 1.5157 & 1.5164 & 1.5096 & 12.9
& 1.5157 / 1.5164 / 1.5096 \\

gretel
& Qwen3-1.7B
& 5,505,024 & 12.9 & 1.3724 & 1.3656 & 1.3725 & 12.9
& 1.3724 / 1.3656 / 1.3725 \\

Spider
& Qwen3-1.7B
& 5,505,024 & 12.9 & 1.3787 & 1.3812 & 1.3628 & 12.9
& 1.3787 / 1.3812 / 1.3628 \\

WikiSQL
& Qwen3-1.7B
& 5,505,024 & 12.9 & 1.2864 & 1.2871 & 1.2857 & 12.9
& 1.2864 / 1.2871 / 1.2857 \\

KodCode-Filter
& Qwen3-1.7B
& 5,505,024 & 12.9 & 1.5874 & 1.5910 & 1.5893 & 12.9
& 1.5874 / 1.5910 / 1.5893 \\

KodCode-Leetcode
& Qwen3-1.7B
& 5,505,024 & 12.9 & 1.6243 & 1.6275 & 1.6277 & 12.9
& 1.6243 / 1.6275 / 1.6277 \\

KodCode-Contest
& Qwen3-1.7B
& 5,505,024 & 12.9 & 1.5817 & 1.5846 & 1.5820 & 12.9
& 1.5817 / 1.5846 / 1.5820 \\

\midrule
All 14 datasets
& Qwen3-1.7B
& 5,505,024 & 12.9 & 1.4370 & 1.4377 & 1.4447 & 12.9
& 1.4370 / 1.4377 / 1.4447 \\

\bottomrule
\end{tabular}
\end{adjustbox}
\end{table}

\FloatBarrier
\subsection{Sampling, Selection, and Evaluation}

Sampling integrates the learned velocity field from Gaussian noise with
96 forward-Euler steps. Image evaluation generates 16 candidates per
task. For text, we use 16 candidates for Commonsense, SQL, GSM8K and
MATH, six for MetaMathQA and Python, and 16 for the Commonsense bank-size
ablations.

We report three metrics for generated adapters. \emph{Generated mean}
averages query performance over all candidates. \emph{Support-selected},
our deployable result, picks the candidate with the lowest labeled-support
loss (images) or highest support score (text). \emph{Best-of-\(N\)}
reports the best query performance among \(N\) candidates and serves
only as an oracle diagnostic; query labels are never used for
support-selected results.

Image accuracy is computed on query examples from the ten sampled
classes using the dataset-wide output head, so it is not directly
comparable to conventional full-dataset Acc.@1. Text evaluation uses
each dataset's standard metric: multiple-choice accuracy, BLEU-4 for
CommonGen, execution accuracy for SQL, and pass rate for Python.
Evaluation seeds are fixed at 9147 for images and 0 for text.

All text methods (the frozen model, every \TaskGenLoRA candidate, the
target LoRA, Full SFT and the adapted baselines) are evaluated under one
protocol: Qwen3-1.7B with thinking disabled, greedy decoding, the same
prompt template per dataset and the same metric. The decoding budget is
64 new tokens for Commonsense, 640 for GSM8K, 1536 for MATH, 1024 for
MetaMathQA, 256 for SQL and 640 for Python.

\FloatBarrier
\section{Step-by-Step Results of \TaskGenLoRA}
\label{app:stage_results}

This appendix reports results for each step of the \TaskGenLoRA
pipeline (Figure~\ref{fig:stage_pipeline}).
Appendix~\ref{app:baselines} first describes the frozen base models
and the full-gradient references used throughout.
Appendix~\ref{app:lora_bank} covers Step~1: task construction, adapter
fitting, and target quality. Appendix~\ref{app:stage23_results}
summarizes Steps~2 and~3: canonicalization, task conditioning, and
generator training. Appendix~\ref{app:full_generated_results} reports
Step~4: generated-adapter accuracy, behavior on held-out classes, and
the effect of bank size. Unless noted otherwise, image accuracies are
10-way episodic query accuracies computed with the original dataset-wide
classifier head. Text scores use each dataset's standard metric:
accuracy, BLEU-4 for CommonGen, execution accuracy for SQL, and pass
rate for Python.

\subsection{Frozen Base Models and Full-Gradient References}
\label{app:baselines}
\label{app:full_gradient_references}

Every stage operates on a frozen base model. Separately, the
\emph{Full SFT} comparisons in Stage~4 use full-gradient models trained
on the same data.

\begin{figure}[!htbp]
    \centering
    \includegraphics[
        width=\textwidth
    ]{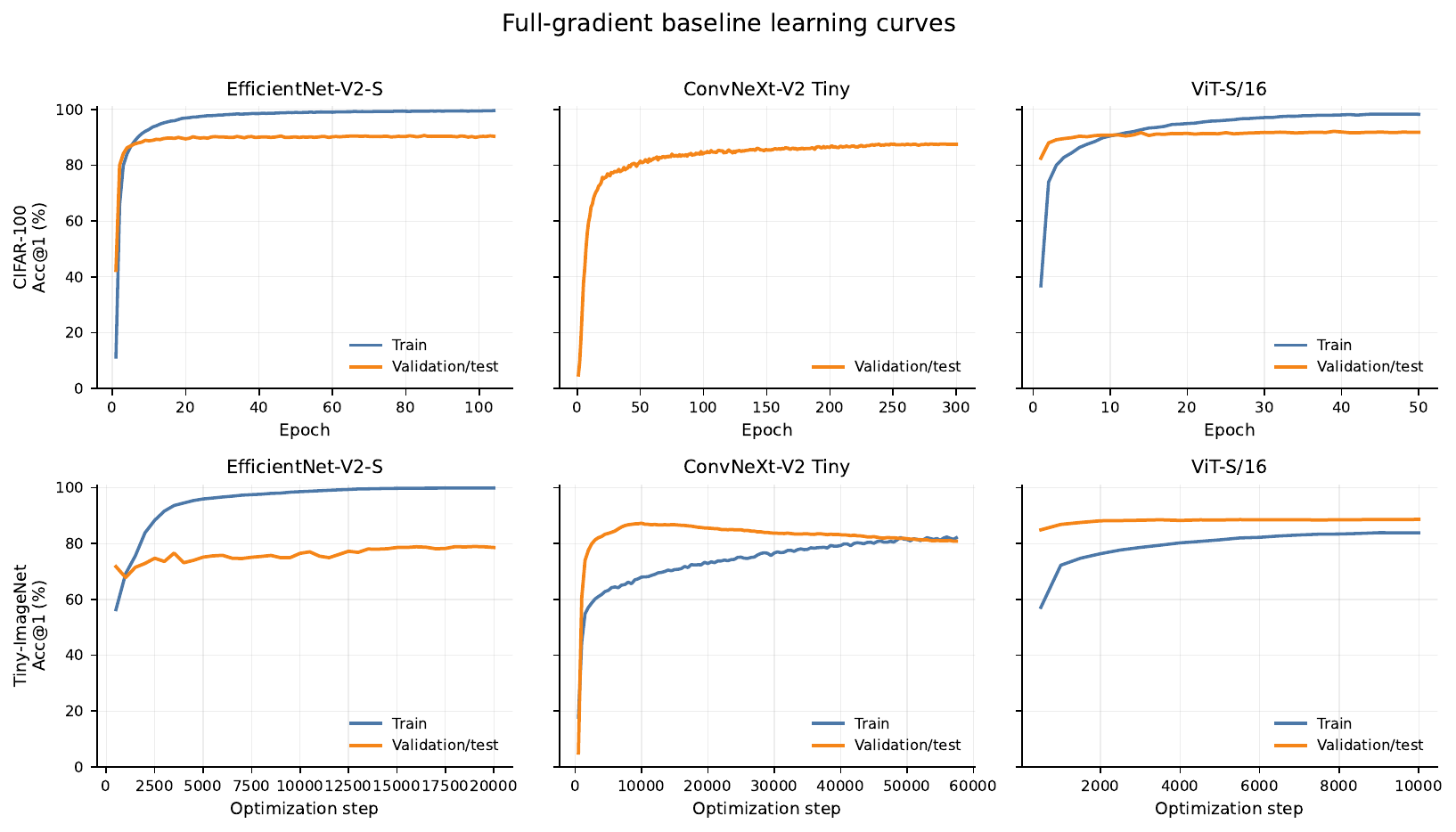}
    \caption{
    \textbf{Full-gradient baseline learning curves.}
    Training and validation/evaluation Acc.@1 for EfficientNet-V2-S,
    ConvNeXt-V2 Tiny, and ViT-S/16 on CIFAR-100 (top) and Tiny-ImageNet
    (bottom). The horizontal axis follows the training schedule used by the
    corresponding implementation.
    }
    \label{fig:app_baseline_learning_curves}
\end{figure}

\paragraph{Image classifiers.}
We train EfficientNet-V2-S, ConvNeXt-V2 Tiny, and ViT-S/16 with full
gradients on CIFAR-100 and Tiny-ImageNet.
Table~\ref{tab:app_full_gradient_baselines} reports their full-class
accuracy over 100 and 200 classes, respectively. These numbers describe
the classifiers themselves and are not directly comparable to the 10-way
episodic accuracies used elsewhere. Figure~\ref{fig:app_baseline_learning_curves}
shows the corresponding learning curves. ViT-S/16 reaches the highest
official accuracy on both datasets. These full-gradient classifiers
also serve as the Full SFT references in Stage~4.

\begin{table}[!htbp]
\centering
\caption{
Full-gradient baseline performance on CIFAR-100 and Tiny-ImageNet.
Acc.@1 denotes full-class top-1 accuracy (\%) over 100 and 200 classes,
respectively. Base reports the initial evaluation before training.
Validation includes internal validation or development results.
Official test uses the CIFAR-100 test split and Tiny-ImageNet
validation split. The highest official accuracy within each dataset
is bolded and highlighted. Missing or omitted results are marked --.
}
\label{tab:app_full_gradient_baselines}

\scriptsize
\setlength{\tabcolsep}{3pt}
\renewcommand{\arraystretch}{1.12}

\begin{tabular*}{\textwidth}{@{\extracolsep{\fill}} ll rr rr rr rr @{}}
\toprule
\multirow{2}{*}[-0.4ex]{\textbf{Dataset}} &
\multirow{2}{*}[-0.4ex]{\textbf{Backbone}} &
\multicolumn{2}{c}{\textbf{Base}} &
\multicolumn{2}{c}{\textbf{Training}} &
\multicolumn{2}{c}{\textbf{Validation}} &
\multicolumn{2}{c}{\textbf{Official test}} \\
\cmidrule(lr){3-4}
\cmidrule(lr){5-6}
\cmidrule(lr){7-8}
\cmidrule(lr){9-10}
& &
\multicolumn{1}{c}{\textbf{Loss}} &
\multicolumn{1}{c}{\textbf{Acc.@1}} &
\multicolumn{1}{c}{\textbf{Loss}} &
\multicolumn{1}{c}{\textbf{Acc.@1}} &
\multicolumn{1}{c}{\textbf{Loss}} &
\multicolumn{1}{c}{\textbf{Acc.@1}} &
\multicolumn{1}{c}{\textbf{Loss}} &
\multicolumn{1}{c}{\textbf{Acc.@1}} \\
\midrule

\multirow{3}{*}{CIFAR-100}
& ViT-S/16 AugReg
& 4.9939 & 1.50
& 0.8549 & 98.25
& 0.3701 & 91.82
& 0.3804 & \cellcolor{hlight_values}\textbf{91.92} \\

& EfficientNet-V2-S\textsuperscript{\(\dagger\)}
& -- & --
& 1.0643 & 99.35
& 1.3732 & 90.66
& 1.3732 & 90.66 \\

& ConvNeXt-V2 Tiny\textsuperscript{\(\ddagger\)}
& -- & --
& 2.1423 & --
& -- & --
& 0.6163 & 87.66 \\

\midrule

\multirow{3}{*}{Tiny-ImageNet}
& ViT-S/16 AugReg
& 5.3125 & 0.50
& 0.6531 & 83.87
& -- & --
& 0.4263 & \cellcolor{hlight_values}\textbf{88.66} \\

& EfficientNet-V2-S
& 6.1534 & 0.55
& 0.8575 & 99.90
& 1.0883 & 78.60
& 1.1098 & 78.29 \\

& ConvNeXt-V2 Tiny
& 5.2986 & 0.55
& 1.9716 & 82.09
& 0.9899 & 80.85
& 0.9665 & 81.45 \\

\bottomrule
\end{tabular*}

\vspace{3pt}
\begin{minipage}{\textwidth}
\footnotesize
\textbf{Checkpoints.}
For CIFAR-100: ViT-S/16, final epoch 50/50;
EfficientNet-V2-S, best epoch 85/104;
ConvNeXt-V2 Tiny, best epoch 276/300.
For Tiny-ImageNet: ViT-S/16, final/best step 10k/10k;
EfficientNet-V2-S, final step 20k/20k;
ConvNeXt-V2 Tiny, final epoch 300/300.

\textsuperscript{\(\dagger\)}
EfficientNet-V2-S used the CIFAR-100 test split for checkpoint
selection without an independent validation split; its validation
and official-test entries therefore coincide.
\textsuperscript{\(\ddagger\)}
ConvNeXt-V2 Tiny training Acc.@1 on CIFAR-100 is omitted because
Mixup/CutMix produces soft training labels.
For Tiny-ImageNet, ViT-S/16 did not report an independent development
result, while the other two backbones used internal development
splits before official validation-set evaluation.
\end{minipage}
\end{table}

The frozen classifier used to build the LoRA bank is not necessarily
the best full-gradient checkpoint. For some pairs, we freeze an earlier
checkpoint so that task-specific adaptation still has meaningful
headroom (Table~\ref{tab:app_adapter_source_ckpts}). For example, the
CIFAR-100 ViT-S/16 bank uses the epoch-1 checkpoint (82.5\% validation
accuracy) rather than the final model. The selected classifier is
frozen before feature extraction and target fitting.

\begin{table}[H]
\centering
\caption{
Frozen classifier checkpoints used to construct the 100k task-specific
LoRA target libraries.
}
\label{tab:app_adapter_source_ckpts}

\scriptsize
\setlength{\tabcolsep}{5pt}
\renewcommand{\arraystretch}{1.12}

\begin{tabular}{lll}
\toprule
\textbf{Dataset} &
\textbf{Backbone} &
\textbf{Adapter-source checkpoint} \\
\midrule

CIFAR-100
& ViT-S/16
& \texttt{epoch\_001\_valacc\_82.5000.pt} \\

CIFAR-100
& EfficientNet-V2-S
& \texttt{ckpt-6} \\

CIFAR-100
& ConvNeXt-V2 Tiny
& \texttt{step\_04000\_top1\_80.8000.pt} \\

Tiny-ImageNet
& ViT-S/16
& \texttt{step\_00100\_top1\_81.2800.pt} \\

Tiny-ImageNet
& EfficientNet-V2-S
& \texttt{best\_top1\_78.9500\_step\_19000.pt} \\

Tiny-ImageNet
& ConvNeXt-V2 Tiny
& \texttt{last\_testacc\_81.4500.pt} \\

\bottomrule
\end{tabular}
\end{table}

\begin{figure}[!htbp]
    \centering
    \includegraphics[width=1\linewidth]{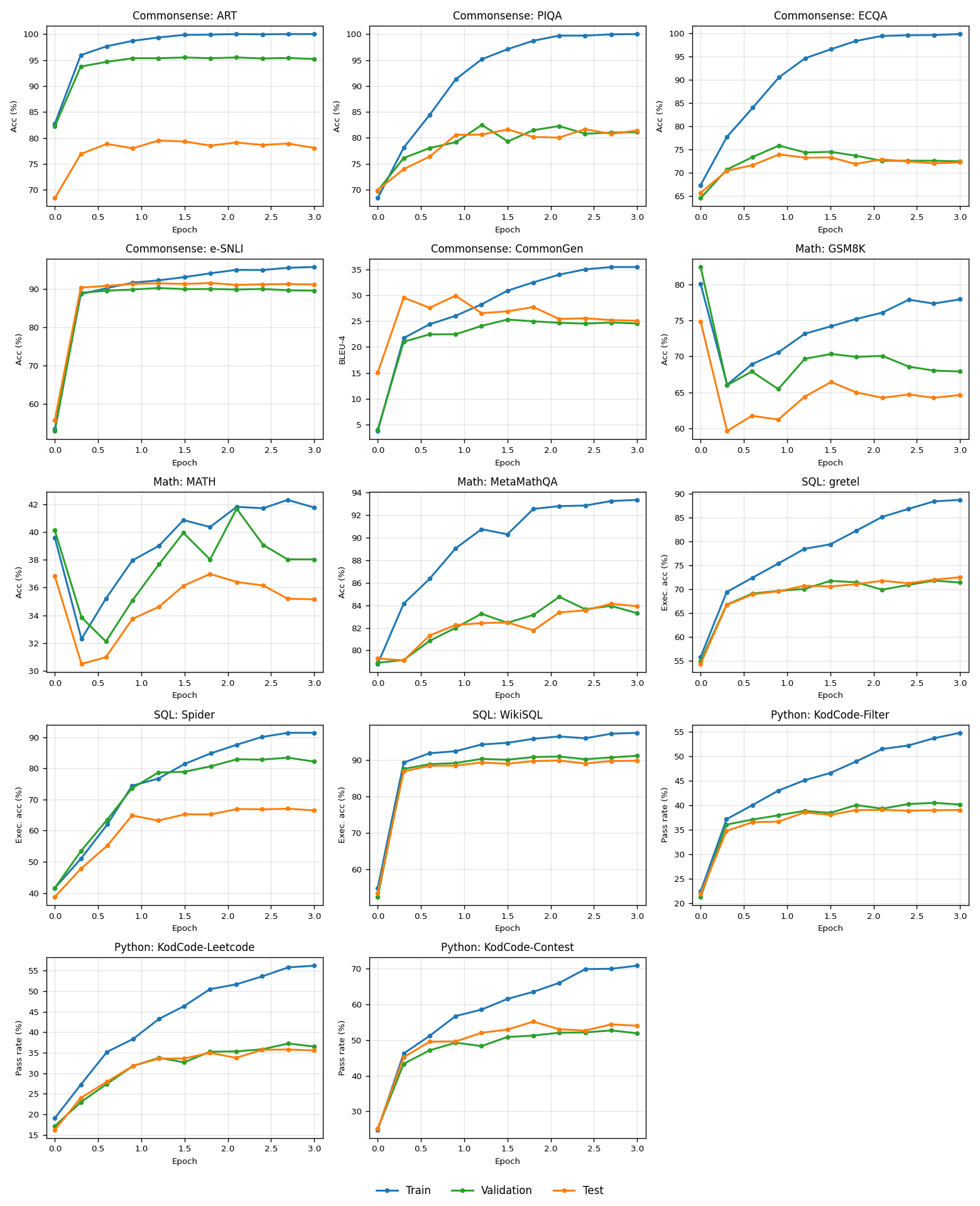}
    \caption{
    \textbf{Full-parameter SFT baseline learning curves.}
    Training, validation, and test performance of Qwen3-1.7B fine-tuned for 3 epochs on each dataset's own training pool, evaluated at every 10\% of training (epoch 0 is the base model). Metric is accuracy, except BLEU-4 for CommonGen, execution accuracy for SQL, and pass rate for Python.
    }
    \label{fig:app_sft_learning_curves}
\end{figure}

\newpage
\paragraph{Language model.}
For text, the frozen base model is Qwen3-1.7B without task-specific
fine-tuning. For the Full SFT reference, we fine-tune all of its
parameters for three epochs on each dataset's own training pool.
Table~\ref{tab:app_text_sft_baselines} reports loss and task metric
before and after fine-tuning, and Figure~\ref{fig:app_sft_learning_curves}
shows the learning curves. Full SFT improves official test performance
on all 14 datasets.

\begin{table}[H]
\centering
\caption{
Full fine-tuning baseline performance. Each dataset is fine-tuned on
its own training pool for 3 epochs. Loss is the average negative
log-likelihood per response token. Metric is accuracy, except BLEU-4
for CommonGen, execution accuracy for SQL, and pass rate for Python.
Base reports the model before fine-tuning on the official test pool;
Official test reports the fine-tuned model on the same pool.
GSM8K and MATH are decoded with the final budgets of 640 and 1536 new tokens, respectively, and are fine-tuned by rejection-sampling fine-tuning (RFT; Appendix~\ref{app:target_details}).
}
\label{tab:app_text_sft_baselines}

\scriptsize
\setlength{\tabcolsep}{3pt}
\renewcommand{\arraystretch}{1.12}

\begin{tabular*}{\textwidth}{@{\extracolsep{\fill}} ll rr rr rr rr @{}}
\toprule
\multirow{2}{*}[-0.4ex]{\textbf{Domain}} &
\multirow{2}{*}[-0.4ex]{\textbf{Dataset}} &
\multicolumn{2}{c}{\textbf{Base}} &
\multicolumn{2}{c}{\textbf{Training}} &
\multicolumn{2}{c}{\textbf{Validation}} &
\multicolumn{2}{c}{\textbf{Official test}} \\
\cmidrule(lr){3-4} \cmidrule(lr){5-6} \cmidrule(lr){7-8} \cmidrule(lr){9-10}
& &
\multicolumn{1}{c}{\textbf{Loss}} & \multicolumn{1}{c}{\textbf{Metric}} &
\multicolumn{1}{c}{\textbf{Loss}} & \multicolumn{1}{c}{\textbf{Metric}} &
\multicolumn{1}{c}{\textbf{Loss}} & \multicolumn{1}{c}{\textbf{Metric}} &
\multicolumn{1}{c}{\textbf{Loss}} & \multicolumn{1}{c}{\textbf{Metric}} \\
\midrule
\multirow{5}{*}{Commonsense}
& ART       & 28.300 & 68.41 & 0.000 & 100.00 & 0.149 & 95.20 & 0.856 & 78.07 \\
& PIQA      & 25.800 & 69.91 & 0.000 & 100.00 & 0.601 & 81.07 & 0.597 & 81.40 \\
& ECQA      &  1.764 & 65.71 & 0.001 &  99.85 & 0.286 & 72.48 & 0.318 & 72.28 \\
& e-SNLI    &  7.849 & 55.74 & 0.675 &  95.80 & 1.010 & 89.60 & 1.070 & 91.22 \\
& CommonGen &  6.685 & 15.04 & 1.233 &  35.49 & 2.026 & 24.56 & 2.302 & 25.08 \\
\midrule
\multirow{3}{*}{Math}
 & GSM8K      & 2.613 & 77.22 & 0.052 & 92.25 & 0.198 & 84.49 & 0.188 & 80.64 \\
 & MATH       & 1.932 & 61.10 & 0.067 & 97.30 & 0.379 & 72.05 & 0.408 & 71.21 \\
& MetaMathQA & 1.353 & 79.29 & 0.088 & 93.35 & 0.175 & 83.30 & 0.169 & 83.91 \\
\midrule
\multirow{3}{*}{SQL}
& gretel  & 2.299 & 54.30 & 0.069 & 88.65 & 0.185 & 71.35 & 0.179 & 72.45 \\
& Spider  & 5.158 & 38.74 & 0.032 & 91.40 & 0.084 & 82.16 & 0.347 & 66.48 \\
& WikiSQL & 1.962 & 53.51 & 0.004 & 97.50 & 0.023 & 91.20 & 0.024 & 89.83 \\
\midrule
\multirow{3}{*}{Python}
& KodCode-Filter   & 1.170 & 21.93 & 0.170 & 54.85 & 0.298 & 40.20 & 0.299 & 39.09 \\
& KodCode-Leetcode & 1.177 & 16.25 & 0.186 & 56.20 & 0.302 & 36.51 & 0.301 & 35.56 \\
& KodCode-Contest  & 1.332 & 25.10 & 0.160 & 70.80 & 0.286 & 51.88 & 0.280 & 53.99 \\
\bottomrule
\end{tabular*}
\end{table}

\FloatBarrier

\subsection{Step 1: Task-Specific LoRA Bank}
\label{app:lora_bank}
\label{app:target_details}

Step~1 fits one LoRA adapter per sampled task on the frozen base
model. We describe how tasks and adapters are constructed, how the
bank is built efficiently, and how well the fitted targets perform.

\subsubsection{Task and Adapter Construction}

\paragraph{Image tasks.}
Each task \(\tau\) is a 10-way classification problem with three
disjoint sets per class: one support image
(\(\mathcal D_{\tau}^{s}\)), ten fitting images
(\(\mathcal D_{\tau}^{\mathrm{fit}}\)), and twenty query images
(\(\mathcal D_{\tau}^{q}\)). Each task therefore has 10 support, 100
fitting, and 200 query images. The target adapter is fitted only on
\(\mathcal D_{\tau}^{\mathrm{fit}}\). The support set is kept as the
generator's condition, and the query set is used only to measure
target quality. Support and fitting images come from the training pool.
Query images may come from the official evaluation pool, but they are
never used to optimize the target adapter or the generator.
Disjointness is enforced within each task, so classes and images can
reappear across tasks. We build \(100{,}000\) tasks per
backbone--dataset pair, sampling from all 100 CIFAR-100 classes and all
200 Tiny-ImageNet classes. We also build a Tiny-ImageNet seen-180 bank,
in which 20 classes are excluded from both target fitting and generator
training.

Each target is a rank-32 LoRA (\(\alpha=64\), no dropout) on the weight
of the existing linear classifier head, with
\(\Delta W=(\alpha/r)BA\). The backbone, classifier weight, and
classifier bias stay frozen. The classifier keeps its original output
space (100 logits for CIFAR-100, 200 for Tiny-ImageNet). The 10-way task
only determines which examples appear in the episode; it does not
replace the head with a 10-output classifier.

\paragraph{Text tasks.}
Each text task is drawn from one of 14 datasets in four domains
(commonsense, math, SQL, and Python). It consists of 100 fitting rows
(prompt--response pairs), a support set of 10 rows taken from those
fitting rows, and 100 query rows disjoint from the fitting set. The
target adapter is fitted on all 100 fitting rows, the generator sees
only the 10 support rows, and query rows are used only for evaluation.
Bank tasks come from each dataset's training pool: 90\% of the official
training split, with the remainder held out by prompt as a validation
pool. This gives \(10{,}000\) tasks per dataset and \(140{,}000\) target
adapters in total. Rows are sampled without replacement within a task
but can reappear across tasks. The 200 test tasks per dataset are built
the same way from the official test split, with the support rows fixed
by a seed so that every method is conditioned on the same rows. No
test-pool row is used to train the bank or the generator.

Each target is a rank-8 LoRA (\(\alpha=16\), no dropout) on
\texttt{gate\_proj}, \texttt{up\_proj}, and \texttt{down\_proj} in all
28 layers of Qwen3-1.7B, giving 84 adapted matrices and 5.5M trainable
parameters per adapter. Attention projections, embeddings, the
language-model head, and the original feed-forward weights stay frozen.
\(A\) is initialized with Kaiming-uniform and \(B\) with zeros, using an
independent seed for every adapter. Each target is trained for 100
AdamW steps (learning rate \(5\times10^{-4}\), batch size 8) on its 100
fitting rows, with the loss computed on response tokens only.

For GSM8K and MATH the targets are trained by rejection-sampling
fine-tuning (RFT; \citealp{yuan2023scaling}): the response of each fitting
row is a correct solution generated by the frozen model itself instead of
the dataset's reference solution. Targets fitted to the reference
solutions fall below the frozen model at the final decoding budgets
(50.99 vs.\ 76.47 on GSM8K and 24.54 vs.\ 62.17 on MATH), whereas RFT
targets are above it (76.70 and 65.81). The adapter configuration and the
optimizer are unchanged.

\subsubsection{Efficient Bank Construction}

\paragraph{Image.}
Because the classifier is frozen, we compute and cache its image
features once. Each target is then fitted directly in feature space,
optimizing only the rank-32 factors on the task's 100 fitting examples,
without re-running the backbone. Optimization settings are listed in
Appendix~\ref{app:hyperparameters}.

\paragraph{Text.}
Text adapters sit inside the language model, so every fitting step
requires a full forward and backward pass through Qwen3-1.7B. We
therefore share one backbone across \(N\) adapters trained in the same
process. Their LoRA factors are stored as a stacked \([N, r, d]\) tensor
at each adapted layer, and a batch mixes rows from the \(N\) tasks, with
row \(i\) passing only through its own adapter \(g[i]\). The loss is the
sum of the per-adapter mean cross-entropies and the optimizer is
element-wise, so each adapter receives exactly the update it would
receive if trained alone. With \(N{=}4\) (\(N{=}8\) for short
commonsense rows), a single GPU fits an adapter in an effective
5--12\,s, depending on row length. Rows are tokenized once, batches are
length-sorted to reduce padding, and seeds are derived from task IDs,
so the build is deterministic and resumable across GPUs and shards.

\subsubsection{Target-Adapter Quality}

\paragraph{Image targets.}
Table~\ref{tab:app_target_lora} reports target quality over all
\(100{,}000\) tasks of each bank. The targets fit their own training
examples almost perfectly (98.4--100\%), so they provide reliable
supervision for the generator. Their query accuracy shows how much
headroom is available. Gains are large on CIFAR-100 for all backbones
(7.7--14.7 pp) and for ViT-S/16 on Tiny-ImageNet (about 15 pp). They are
much smaller for EfficientNet-V2-S and ConvNeXt-V2 Tiny on Tiny-ImageNet
(3.5--4.1 pp), indicating a stronger dependence on the frozen
representation. The seen-180 bank closely matches the all-200 bank.

\begin{table}[!htbp]
\centering
\caption{
Task-specific target-LoRA results on CIFAR-100 and Tiny-ImageNet over
\(100{,}000\) sampled 10-way tasks for each backbone--dataset pair.
Tiny-ImageNet (all 200) samples tasks from the full 200-class pool.
Tiny-ImageNet (seen-180) uses the seen-180 target pool; the remaining
20 class identities are excluded from both target-adapter and
generator training.
}
\label{tab:app_target_lora}
\label{tab:app_tiny_seen180_target_lora}

\small
\setlength{\tabcolsep}{7pt}
\renewcommand{\arraystretch}{1.15}

\begin{tabular}{llccc}
\toprule
\textbf{Dataset} &
\textbf{Backbone} &
\makecell[c]{\textbf{Frozen}\\\textbf{query}} &
\makecell[c]{\textbf{Target-fit}\\\textbf{accuracy}} &
\makecell[c]{\textbf{Target-LoRA}\\\textbf{query}} \\
\midrule

\multirow{3}{*}{CIFAR-100}
& ViT-S/16
& 81.81\%
& 99.92\%
& \cellcolor{hlight_values}\textbf{96.51\%} \\

& EfficientNet-V2-S
& \cellcolor{hlight_values}\textbf{87.57\%}
& 99.87\%
& 95.30\% \\

& ConvNeXt-V2 Tiny
& 81.86\%
& 98.42\%
& 96.03\% \\

\midrule

\multirow{3}{*}{\makecell[l]{Tiny-ImageNet\\(all 200)}}
& ViT-S/16
& 80.00\%
& 99.87\%
& \cellcolor{hlight_values}\textbf{95.49\%} \\

& EfficientNet-V2-S
& 79.25\%
& \cellcolor{hlight_values}\textbf{99.96\%}
& 82.72\% \\

& ConvNeXt-V2 Tiny
& \cellcolor{hlight_values}\textbf{81.43\%}
& 99.92\%
& 85.51\% \\

\midrule

\multirow{3}{*}{\makecell[l]{Tiny-ImageNet\\(seen-180)}}
& ViT-S/16
& 80.27\%
& 99.87\%
& \cellcolor{hlight_values}\textbf{95.61\%} \\

& EfficientNet-V2-S
& 79.73\%
& \cellcolor{hlight_values}\textbf{99.96\%}
& 83.20\% \\

& ConvNeXt-V2 Tiny
& \cellcolor{hlight_values}\textbf{81.97\%}
& 99.92\%
& 85.93\% \\

\bottomrule
\end{tabular}
\end{table}

\paragraph{Text targets on test tasks.}
Table~\ref{tab:app_text_target_lora} reports target quality on the 200
test tasks per dataset. Targets fit their own rows almost perfectly
(at least 94.5\% on every dataset; GSM8K 97.07\%, MATH 97.33\%). Transfer to held-out query
rows varies by dataset:
\begin{itemize}
\item \emph{Clear gains} on e-SNLI (+28.5), WikiSQL (+19.6), CommonGen
(+15.8 BLEU-4), KodCode-Contest (+8.9), and Spider (+5.9).
\item \emph{Small changes} (within 2.4 points) on ART, PIQA, ECQA,
gretel, KodCode-Filter, KodCode-Leetcode, and GSM8K (+0.2).
\item \emph{Mixed results} on the other two math datasets: a gain on
MATH (+3.6) and a drop on MetaMathQA ($-$4.0).
\end{itemize}
The text bank therefore provides strong supervision for some datasets
but weak targets for others; the largest drop is on MetaMathQA.

\begin{table}[!htbp]
\centering
\caption{
Task-specific target-LoRA results on the 200 test tasks per dataset. Each task has 100 fitting rows and 100 disjoint query rows from the same dataset's test pool; the target LoRA is trained on the fitting rows. Base query is the un-adapted model on the query rows; Target-fit is the target LoRA on its own fitting rows; Target-LoRA query is the target LoRA on the query rows.
GSM8K and MATH use the final decoding budgets (640 and 1536 new tokens) and targets trained by RFT (Appendix~\ref{app:target_details}).
}
\label{tab:app_text_target_lora}

\small
\setlength{\tabcolsep}{8pt}
\renewcommand{\arraystretch}{1.15}

\begin{tabular}{llccc}
\toprule
\textbf{Domain} & \textbf{Dataset} &
\makecell[c]{\textbf{Base}\\\textbf{query}} &
\makecell[c]{\textbf{Target-fit}\\\textbf{accuracy}} &
\makecell[c]{\textbf{Target-LoRA}\\\textbf{query}} \\
\midrule

\multirow{5}{*}{Commonsense}
& ART       & 68.71\% & 99.92\%  & \cellcolor{hlight_values}\textbf{69.27\%} \\
& PIQA      & 70.05\% & 100.00\% & \cellcolor{hlight_values}\textbf{72.42\%} \\
& ECQA      & \cellcolor{hlight_values}\textbf{65.82\%} & 100.00\% & 65.55\% \\
& e-SNLI    & 56.16\% & 99.06\%  & \cellcolor{hlight_values}\textbf{84.66\%} \\
& CommonGen & 15.23   & 97.65    & \cellcolor{hlight_values}\textbf{30.85} \\
\midrule
\multirow{3}{*}{Math}
 & GSM8K      & 76.47\% & 97.07\% & \cellcolor{hlight_values}\textbf{76.70\%} \\
 & MATH       & 62.17\% & 97.33\% & \cellcolor{hlight_values}\textbf{65.81\%} \\
& MetaMathQA & \cellcolor{hlight_values}\textbf{79.17\%} & 98.67\% & 75.19\% \\
\midrule
\multirow{3}{*}{SQL}
& gretel  & 54.10\% & 98.75\% & \cellcolor{hlight_values}\textbf{55.33\%} \\
& Spider  & 38.73\% & 94.52\% & \cellcolor{hlight_values}\textbf{44.61\%} \\
& WikiSQL & 53.25\% & 99.75\% & \cellcolor{hlight_values}\textbf{72.85\%} \\
\midrule
\multirow{3}{*}{Python}
& KodCode-Filter   & 22.22\% & 96.50\% & \cellcolor{hlight_values}\textbf{24.52\%} \\
& KodCode-Leetcode & \cellcolor{hlight_values}\textbf{16.31\%} & 97.55\% & 14.53\% \\
& KodCode-Contest  & 25.50\% & 98.90\% & \cellcolor{hlight_values}\textbf{34.37\%} \\

\bottomrule
\end{tabular}
\end{table}

\paragraph{Text bank quality on fitting rows.}
Table~\ref{tab:bank_quality} scores bank adapters on the rows they were
trained on, with percentiles showing how consistent fitting is across
adapters. The first row reports the mixed-pool commonsense bank; the
remaining rows report single-dataset banks. Adapters improve strongly
over the base model on every dataset, and the median adapter scores at
least 96 everywhere. Spider is the hardest to fit, with 7.88\% of adapters
below 90 and 35.6\% below 95; CommonGen follows with 14.8\% below 95, and every
other dataset is below 10\% (GSM8K 8.15\%, MATH 7.34\%). GSM8K and MATH are
measured on the RFT bank (Appendix~\ref{app:target_details}), for MATH. RFT keeps only questions that the frozen model solved,
so the base model scores higher on these rows (85.59 and 79.14) than on
the test split.

\begin{table}[!htbp]
\centering
\caption{
Bank quality on the adapters' own training rows. Each adapter is decoded on the 100 rows it was
trained on; Base is the un-adapted model on the same rows; Gain is Adapter minus Base.
P10/P50/P90 are percentiles of the per-adapter score; the last two columns are the fraction of
adapters scoring below 90 and below 95.
}
\label{tab:bank_quality}
\resizebox{\textwidth}{!}{%
\begin{tabular}{llrlrrrrrrrr}
\toprule
\textbf{Bank} & \textbf{Dataset} & \textbf{\#Adapters} & \textbf{Metric} &
\textbf{Base} & \textbf{Adapter} & \textbf{Gain} &
\textbf{P10} & \textbf{P50} & \textbf{P90} & \textbf{\%$<$90} & \textbf{\%$<$95} \\
\midrule
\multicolumn{12}{l}{\textit{Mixed-pool bank}} \\
Mixed-pool & Commonsense & 10,000 & ROUGE-L &
13.44 & 98.78 & +85.33 &
97.1 & 99.2 & 100.0 & 0.12 & 2.49 \\
\midrule
\multicolumn{12}{l}{\textit{Single-dataset bank}} \\
Single-dataset & ART & 4,000 & Accuracy &
82.86 & 100.00 & +17.14 &
100.0 & 100.0 & 100.0 & 0.00 & 0.00 \\
Single-dataset & PIQA & 4,000 & Accuracy &
70.23 & 100.00 & +29.77 &
100.0 & 100.0 & 100.0 & 0.00 & 0.00 \\
Single-dataset & ECQA & 4,000 & Accuracy &
66.74 & 100.00 & +33.26 &
100.0 & 100.0 & 100.0 & 0.00 & 0.00 \\
Single-dataset & e-SNLI & 4,000 & Accuracy &
53.49 & 98.74 & +45.25 &
97.0 & 99.0 & 100.0 & 1.35 & 4.47 \\
Single-dataset & CommonGen & 4,000 & BLEU-4 &
3.83 & 97.55 & +93.72 &
93.3 & 99.3 & 100.0 & 6.30 & 14.80 \\
Single-dataset & GSM8K & 4,000 & Pass@1 & 85.59 & 97.63 & +12.04 & 95.0 & 98.0 & 100.0 & 0.38 & 8.15 \\
Single-dataset & MATH & {4,000} & Pass@1 & 79.14 & 97.86 & +18.72 & 95.0 & 98.0 & 100.0 & 0.65 & 7.34 \\
Single-dataset & MetaMathQA & 4,000 & Pass@1 & 77.42 & 98.47 & +21.05 & 97.0 & 99.0 & 100.0 & 0.07 & 1.62 \\
Single-dataset & gretel  & 4,000 & Pass@1 & 55.33 & 98.90 & +43.57 & 97.0 & 100.0 & 100.0 & 0.47 & 3.62 \\
Single-dataset & Spider  & 4,000 & Pass@1 & 40.16 & 95.12 & +54.97 & 90.0 & 96.0 & 99.0 & 7.88 & 35.60 \\
Single-dataset & WikiSQL & 4,000 & Pass@1 & 53.87 & 99.70 & +45.83 & 99.0 & 100.0 & 100.0 & 0.07 & 0.35 \\
Single-dataset & KodCode-Filter   & 4,000 & Pass@1 & 21.42 & 97.09 & +75.67 & 95.0 & 97.0 & 99.0  & 0.27 & 9.28 \\
Single-dataset & KodCode-Leetcode & 4,000 & Pass@1 & 18.06 & 97.32 & +79.26 & 95.0 & 98.0 & 100.0 & 0.27 & 8.70 \\
Single-dataset & KodCode-Contest  & 4,000 & Pass@1 & 24.84 & 98.78 & +73.94 & 97.0 & 99.0 & 100.0 & 0.03 & 0.75 \\

\bottomrule
\end{tabular}%
}
\end{table}

\FloatBarrier

\subsection{Step 2 and 3: Canonical Targets, Task Conditions, and Generator Training}
\label{app:stage23_results}

These stages produce no separate accuracy results. Here we summarize
what is computed once and cached, and point to the training
diagnostics.

\paragraph{Canonical targets.}
Each fitted adapter is SVD-canonicalized once
(Section~\ref{sec:stage2}) and cached with the bank. Text targets are
additionally aligned to a fixed reference. Normalization statistics are
computed only on the generator-training split.

\paragraph{Task conditions.}
Image support conditions reuse the frozen features cached in Stage~1.
For text, the frozen base model reads each support row as
``Question: \(x\) / Answer: \(y\)''. We keep the hidden states after
the answer marker and at the end of the sequence as a
4{,}096-dimensional row feature. These features are computed once for
all 561k training-pool rows and for the test pools. As a result,
neither generator training nor generation requires a backbone forward
pass for conditioning.

\paragraph{Generator training.}
Canonical-vector dimensions, selected epochs, and flow losses are
reported in Tables~\ref{tab:app_generator_training_summary}
and~\ref{tab:app_text_generator_training_summary}
(Appendix~\ref{app:implementation}). In all settings, the gap between
training and validation flow loss at the selected checkpoint is small.

\FloatBarrier

\subsection{Step 4: Generated Adapters and Support-Based Selection}
\label{app:full_generated_results}

Step~4 generates 16 candidate adapters per task with 96 Euler steps
and selects one using support examples only. This subsection covers
four sets of results:
\begin{itemize}
\item the full image-classification results behind the main-paper
tables;
\item exact-task full-gradient references;
\item a diagnostic on held-out classes;
\item the effect of bank size for both modalities.
\end{itemize}

\subsubsection{Evaluation Protocols and Metrics}

\paragraph{Random tasks.}
Ten classes are sampled from the permitted class pool. Support and
fitting examples come from the training split; query examples come from
the official evaluation split.

\paragraph{Novel tasks.}
Novel tasks are sampled like random tasks, except that a set of ten
classes is rejected if it appears in the 100K target-task manifest.
Individual classes were seen during training, but the exact ten-class
combination was not. In the compact 25-task experiments, the random and
novel rows are identical. Under the fixed seed, every sampled
combination was already absent from the manifest, so these rows satisfy
both definitions and are not independent samples. The paired 100-task
analysis in Appendix~\ref{app:similarity_details} instead samples
random and novel tasks separately, with novel tasks obtained by
explicit rejection.

\paragraph{Official tasks.}
Support and query examples both come from the official labeled
evaluation split (test for CIFAR-100, validation for Tiny-ImageNet),
with disjoint images within each task. Generation does not fit a target
adapter for these tasks; the Target LoRA values reported for them are
separately optimized references.
They are fitted on the same one-image-per-class support set used
by the generator (Table~\ref{tab:exact_task_baselines}).

\paragraph{Metrics.}
\emph{Frozen} is query accuracy before adaptation. \emph{Generated mean}
averages query accuracy over all 16 candidates. \emph{Support-selected},
the deployable result, uses the candidate with the lowest support loss
(images) or highest support score (text). \emph{Best-of-16} uses query
labels to pick the best candidate and is only an oracle diagnostic.
\emph{Gain} is support-selected minus frozen accuracy, in percentage
points. \emph{Target LoRA} is a separately optimized task adapter; for
random tasks, it is fitted for 50 epochs. \emph{Support LoRA}
(Table~\ref{tab:image_main_results} and
Appendix~\ref{app:latency_frontier}) is fitted by SGD on the task's
one-image-per-class support set, with learning rate and number of steps
tuned on validation tasks. On official tasks, Target LoRA and Support LoRA
are therefore two separate fits on the same support set, and their
accuracies differ by at most 3.0 pp. \emph{Full SFT} evaluates the
full-gradient classifier from Appendix~\ref{app:baselines} on the same
task examples.

\subsubsection{Main Image-Classification Results}

Table~\ref{tab:app_generated_lora_full} reports results on 100 random
and 100 official tasks for every dataset--backbone pair:
\begin{itemize}
\item The support-selected adapter improves over the frozen backbone in
all twelve rows, with larger gains on CIFAR-100 (6.9--13.4 pp) than on
Tiny-ImageNet (2.7--10.6 pp). These gains follow the target headroom in
Table~\ref{tab:app_target_lora}.
\item Random and official results agree closely, so the gains do not
depend on the split the support images come from.
\item On official CIFAR-100 tasks, the support-selected adapter
outperforms the separately optimized Target LoRA for EfficientNet-V2-S
and ConvNeXt-V2 Tiny.
\item It also outperforms Full SFT in every setting except Tiny-ImageNet
with ConvNeXt-V2 Tiny.
\end{itemize}

\begin{table*}[t]
\centering
\caption{
Complete evaluation of generated LoRA adapters on CIFAR-100 and
Tiny-ImageNet. Results are averaged over \(100\) sampled 10-way tasks for
both the random and official evaluation settings. All accuracy values are
reported in percent. \textbf{Gain} denotes the improvement of the
support-selected generated adapter over the frozen backbone in percentage
points. \textbf{Best-of-16} reports the highest query accuracy among the
\(16\) generated adapters for each task.
}
\label{tab:app_generated_lora_full}

\small
\setlength{\tabcolsep}{3.2pt}
\renewcommand{\arraystretch}{1.15}

\begin{adjustbox}{max width=\textwidth}
\begin{tabular}{lllccccccc}
\toprule

\textbf{Dataset} &
\textbf{Backbone} &
\textbf{Evaluation} &
\textbf{Frozen} &
\makecell[c]{\textbf{Gen.}\\\textbf{mean}} &
\makecell[c]{\textbf{Support-}\\\textbf{selected}} &
\makecell[c]{\textbf{Gain}\\\textbf{(pp)}} &
\makecell[c]{\textbf{Best-}\\\textbf{of-16}} &
\makecell[c]{\textbf{Target}\\\textbf{LoRA}} &
\makecell[c]{\textbf{Full}\\\textbf{SFT}} \\
\midrule

\multirow{6}{*}{CIFAR-100}

& \multirow{2}{*}{ViT-S/16}
& Random
& 81.71
& 93.86
& \textbf{95.15}
& 13.44
& 96.81
& 96.61
& 91.22 \\

&
& Official (test)
& 81.64
& 93.68
& \textbf{95.08}
& 13.44
& 96.52
& 95.56
& 91.51 \\

\cmidrule(lr){2-10}

& \multirow{2}{*}{EfficientNet-V2-S}
& Random
& 87.61
& 94.57
& \textbf{94.54}
& 6.93
& 95.85
& 96.27
& 90.66 \\

&
& Official (test)
& 86.91
& 94.25
& \textbf{94.28}
& 7.37
& 95.64
& 93.78
& 90.34 \\

\cmidrule(lr){2-10}

& \multirow{2}{*}{ConvNeXt-V2 Tiny}
& Random
& 81.36
& 92.31
& \textbf{94.07}
& 12.71
& 96.03
& 96.22
& 84.11 \\

&
& Official (test)
& 81.05
& 91.97
& \textbf{93.43}
& 12.38
& 95.87
& 92.96
& 84.00 \\

\midrule

\multirow{6}{*}{Tiny-ImageNet}

& \multirow{2}{*}{ViT-S/16}
& Random
& 79.39
& 84.14
& \textbf{89.99}
& 10.60
& 91.64
& 95.24
& 87.78 \\

&
& Official (val)
& 80.12
& 83.61
& \textbf{90.04}
& 9.92
& 91.68
& 94.73
& 87.58 \\

\cmidrule(lr){2-10}

& \multirow{2}{*}{EfficientNet-V2-S}
& Random
& 79.29
& 82.80
& \textbf{82.86}
& 3.57
& 83.48
& 85.31
& 79.30 \\

&
& Official (val)
& 79.52
& 82.17
& \textbf{82.21}
& 2.69
& 83.19
& 84.02
& 79.52 \\

\cmidrule(lr){2-10}

& \multirow{2}{*}{ConvNeXt-V2 Tiny}
& Random
& 81.47
& 84.99
& \textbf{85.07}
& 3.60
& 85.54
& 86.37
& 87.17 \\

&
& Official (val)
& 81.17
& 85.02
& \textbf{85.15}
& 3.98
& 85.58
& 88.15
& 87.73 \\

\bottomrule
\end{tabular}
\end{adjustbox}
\end{table*}

{\subsubsection{Fully Trained Base Classifiers}
\label{app:fully_trained_bases}}

For four configurations the adapter bank was built on an early
checkpoint of the classifier, and for Tiny-ImageNet ConvNeXt-V2 Tiny on a
degraded last checkpoint (Table~\ref{tab:app_adapter_source_ckpts}), so
the gains above could partly reflect incomplete training of the frozen
base. We therefore rebuilt the 100K adapter bank and retrained the
generator on the fully trained classifier of each of these five
configurations. The new banks reuse the task seeds of the original banks,
so the class combinations, the support, fit and query images and the
90K/10K split are identical and only the base weights differ.
Tiny-ImageNet EfficientNet-V2-S already uses its best checkpoint and has
no second base. Table~\ref{tab:app_fully_trained_bases} reports both bases
on the same 100 official tasks. \TaskGenLoRA still improves on the fully
trained classifier in four of the five configurations (+1.8 to +7.4 pp).
The gain follows the headroom left by the base, measured by the oracle
gain of the per-task fitted LoRAs: it shrinks on CIFAR-100 ConvNeXt-V2
Tiny (+12.7 to +4.3 pp), CIFAR-100 ViT-S/16 (+13.1 to +5.7 pp) and
Tiny-ImageNet ViT-S/16 (+9.2 to +1.8 pp), and it disappears on CIFAR-100
EfficientNet-V2-S, where the fitted LoRAs themselves add only 0.05 pp. On
Tiny-ImageNet ConvNeXt-V2 Tiny the gain grows from +4.0 to +7.4 pp,
because the best checkpoint leaves more headroom than the degraded one.

\begin{table*}[t]
\centering
\caption{
\TaskGenLoRA on the checkpoints used in the paper and on fully trained
base classifiers, on the 100 official tasks (accuracy in \%, dataset-wide
scoring). \textbf{Gain} is the support-selected accuracy minus the frozen
accuracy. \textbf{Oracle gain} is the query accuracy of the per-task
fitted LoRA minus that of the frozen model, averaged over the 100K bank
tasks, i.e.\ the headroom available to a head adapter.
}
\label{tab:app_fully_trained_bases}

\small
\setlength{\tabcolsep}{3.2pt}
\renewcommand{\arraystretch}{1.15}

\begin{adjustbox}{max width=\textwidth}
\begin{tabular}{llcccccc}
\toprule
\textbf{Configuration} &
\textbf{Base (checkpoint)} &
\textbf{Frozen} &
\makecell[c]{\textbf{Gen.}\\\textbf{mean}} &
\makecell[c]{\textbf{Support-}\\\textbf{selected}} &
\makecell[c]{\textbf{Best-}\\\textbf{of-16}} &
\makecell[c]{\textbf{Gain}\\\textbf{(pp)}} &
\makecell[c]{\textbf{Oracle}\\\textbf{gain (pp)}} \\
\midrule
\multirow{2}{*}{CIFAR-100 EffNet-V2-S} & paper (epoch 6 of 104) & 86.91 & 94.28 & 94.39 & 95.72 & +7.5 & +7.7 \\
 & fully trained (epoch 85, best validation) & 90.35 & 90.34 & 90.38 & 90.77 & +0.0 & +0.05 \\
\midrule
\multirow{2}{*}{CIFAR-100 ConvNeXt-V2-T} & paper (step 4,000 of 14,356) & 81.05 & 91.95 & 93.74 & 95.76 & +12.7 & +14.2 \\
 & fully trained (final step) & 89.15 & 93.38 & 93.49 & 94.25 & +4.3 & +4.4 \\
\midrule
\multirow{2}{*}{CIFAR-100 ViT-S/16} & paper (epoch 1 of 50) & 81.64 & 93.55 & 94.79 & 96.49 & +13.1 & +14.7 \\
 & fully trained (final checkpoint) & 91.51 & 96.81 & 97.18 & 97.88 & +5.7 & +6.2 \\
\midrule
\multirow{2}{*}{Tiny-ImageNet ConvNeXt-V2-T} & paper (degraded last checkpoint) & 81.17 & 85.06 & 85.13 & 85.64 & +4.0 & +4.1 \\
 & fully trained (best checkpoint) & 87.75 & 94.95 & 95.16 & 95.86 & +7.4 & +8.3 \\
\midrule
\multirow{2}{*}{Tiny-ImageNet ViT-S/16} & paper (step 100 of 10,000) & 80.12 & 83.35 & 89.32 & 91.36 & +9.2 & +15.5 \\
 & fully trained (best checkpoint) & 87.57 & 88.91 & 89.37 & 91.09 & +1.8 & +7.1 \\
\bottomrule
\end{tabular}
\end{adjustbox}
\end{table*}

{\subsubsection{Exact-Task Full-Gradient References}}

{Table~\ref{tab:app_exact_task_gradient} evaluates the best checkpoint of
each full-gradient classifier on exactly the same class sets and query
images used in the corresponding generator evaluation. The official
column matches the Full SFT values in
Table~\ref{tab:app_generated_lora_full}. The random/novel column is
paired with its own task manifest, so it should not be substituted for
the 100-task random Full SFT values in that table. The two columns
differ by at most 0.62 pp.}

\begin{table}[!htbp]
\centering
\caption{
Exact-task full-gradient reference accuracies on the same 10-way task and
query indices used by the corresponding generator evaluations.
}
\label{tab:app_exact_task_gradient}

\small
\setlength{\tabcolsep}{7pt}

\begin{tabular}{llcc}
\toprule

\textbf{Dataset} &
\textbf{Backbone} &
\makecell[c]{\textbf{Random/novel}\\\textbf{best checkpoint}} &
\makecell[c]{\textbf{Official}\\\textbf{best checkpoint}} \\
\midrule

CIFAR-100
& ViT-S/16
& 91.06
& 91.51 \\

CIFAR-100
& EfficientNet-V2-S
& 90.96
& 90.34 \\

CIFAR-100
& ConvNeXt-V2 Tiny
& 83.94
& 84.00 \\

Tiny-ImageNet
& ViT-S/16
& 87.96
& 87.58 \\

Tiny-ImageNet
& EfficientNet-V2-S
& 79.24
& 79.52 \\

Tiny-ImageNet
& ConvNeXt-V2 Tiny
& 87.12
& 87.73 \\

\bottomrule
\end{tabular}
\end{table}

\FloatBarrier

\section{Additional Results \& Experiments}
\label{app:additional_results_and_exp}

\subsection{LoRA Bank-Size Ablations}
\label{app:additional_Bank-Size_abl}

This ablation varies the size of the Stage~1 bank and measures the
effect on Stage~4 performance.
Table~\ref{tab:target_bank_scaling} compares banks of \(1{,}000\),
\(10{,}000\), \(50{,}000\), and \(100{,}000\) image adapters on 100 official tasks.
Table~\ref{tab:target_bank_scaling_text} repeats the study on the five
commonsense text datasets with \(200\) to \(20{,}000\) adapters per
dataset.

\paragraph{Image.}
Support-selected accuracy increases from \(1{,}000\) to \(100{,}000\)
adapters in all six settings, and at every step in five of them; on
Tiny-ImageNet EfficientNet-V2-S it changes by less than 0.4 pp beyond
\(10{,}000\) adapters (81.98, 82.36, 82.21). The largest jumps come from ViT-S/16 on Tiny-ImageNet
(79.92 to 90.04) and ConvNeXt-V2 Tiny on CIFAR-100 (82.05 to 93.43).
With only \(1{,}000\) adapters, the generator is at or below the frozen
backbone for EfficientNet-V2-S and ViT-S/16 on Tiny-ImageNet. A large
bank is therefore essential for the gains in
Table~\ref{tab:app_generated_lora_full}.
The generator architecture is the same at every bank size, so the
smaller marginal gains on Tiny-ImageNet EfficientNet-V2-S and ConvNeXt-V2
Tiny do not establish an intrinsic limit of task scaling; they may reflect
the capacity of the current generator or the small headroom of these
settings.

\paragraph{Text.}
The largest improvement comes from moving from 200 to \(1{,}000\)
adapters per dataset; for example, e-SNLI rises from 69.74 to 87.50.
Beyond that point, gains are small (at most about one point), and
CommonGen peaks at \(1{,}000\) adapters. With the current generator,
most of the text gain is therefore reached at much smaller bank sizes than
for images; as for images, this is measured under a fixed generator
architecture.

\FloatBarrier
\subsubsection{Image-Classification Bank-Size Ablations}
\begin{table}[!htbp]
    \centering
    \caption{
    Effect of target-bank size on image-classification performance.
    All results are mean 10-way query accuracies (\%) over 100 official
    tasks, using the CIFAR-100 test split or the Tiny-ImageNet validation
    split. Each task uses one support image and 20 disjoint query images
    per class, with 16 generated adapters and 96 flow steps per adapter.
    Support-selected chooses the adapter with the lowest support loss;
    Best-of-16 uses query labels and is an oracle diagnostic.
    The highest accuracy in each row is bolded and highlighted.
    }
    \label{tab:target_bank_scaling}
    \small
    \setlength{\tabcolsep}{25pt}
    \renewcommand{\arraystretch}{1.15}
    \resizebox{\textwidth}{!}{%
    \begin{tabular}{lrrrrr}
        \toprule
        \textbf{Model} &
        \textbf{Targets} &
        \textbf{Frozen} &
        \makecell{\textbf{Generated}\\\textbf{mean}} &
        \makecell{\textbf{Support-}\\\textbf{selected}} &
        \textbf{Best-of-16} \\
        \midrule
        \multicolumn{6}{c}{\textbf{CIFAR-100}} \\
        \midrule
        EfficientNet-V2-S
        & 1,000 & 86.91 & 87.38 & 87.77
        & \cellcolor{hlight_values}\textbf{88.19} \\
        EfficientNet-V2-S
        & 10,000 & 86.91 & 91.25 & 91.64
& \cellcolor{hlight_values}\textbf{92.67} \\
EfficientNet-V2-S
& 50,000 & 86.91 & 93.58 & 93.86
& \cellcolor{hlight_values}\textbf{95.13} \\
        EfficientNet-V2-S
        & 100,000 & 86.91 & 94.25 & 94.28
        & \cellcolor{hlight_values}\textbf{95.64} \\
        \midrule
        ConvNeXt-V2 Tiny
        & 1,000 & 81.05 & 79.89 & 82.05
        & \cellcolor{hlight_values}\textbf{85.46} \\
        ConvNeXt-V2 Tiny
        & 10,000 & 81.05 & 80.57 & 89.46
& \cellcolor{hlight_values}\textbf{91.30} \\
ConvNeXt-V2 Tiny
& 50,000 & 81.05 & 86.79 & 91.55
& \cellcolor{hlight_values}\textbf{94.42} \\
        ConvNeXt-V2 Tiny
        & 100,000 & 81.05 & 91.97 & 93.43
        & \cellcolor{hlight_values}\textbf{95.87} \\
        \midrule
        ViT-S/16
        & 1,000 & 81.64 & 79.99 & 83.03
        & \cellcolor{hlight_values}\textbf{84.40} \\
        ViT-S/16
        & 10,000 & 81.64 & 84.58 & 89.84
& \cellcolor{hlight_values}\textbf{91.47} \\
ViT-S/16
& 50,000 & 81.64 & 91.65 & 94.00
& \cellcolor{hlight_values}\textbf{95.53} \\
        ViT-S/16
        & 100,000 & 81.64 & 93.68 & 95.08
        & \cellcolor{hlight_values}\textbf{96.52} \\
        \midrule
        \multicolumn{6}{c}{\textbf{Tiny-ImageNet}} \\
        \midrule
        EfficientNet-V2-S
        & 1,000 & 79.52 & 79.36 & 79.37
        & \cellcolor{hlight_values}\textbf{79.93} \\
        EfficientNet-V2-S
        & 10,000 & 79.52 & 81.98 & 81.98
& \cellcolor{hlight_values}\textbf{82.69} \\
EfficientNet-V2-S
& 50,000 & 79.52 & 82.32 & 82.36
& \cellcolor{hlight_values}\textbf{83.14} \\
        EfficientNet-V2-S
        & 100,000 & 79.52 & 82.17 & 82.21
        & \cellcolor{hlight_values}\textbf{83.19} \\
        \midrule
        ConvNeXt-V2 Tiny
        & 1,000 & 81.17 & 82.11 & 82.16
        & \cellcolor{hlight_values}\textbf{82.52} \\
        ConvNeXt-V2 Tiny
        & 10,000 & 81.17 & 84.52 & 84.58
& \cellcolor{hlight_values}\textbf{85.05} \\
ConvNeXt-V2 Tiny
& 50,000 & 81.17 & 84.73 & 84.78
& \cellcolor{hlight_values}\textbf{85.28} \\
        ConvNeXt-V2 Tiny
        & 100,000 & 81.17 & 85.02 & 85.15
        & \cellcolor{hlight_values}\textbf{85.58} \\
        \midrule
        ViT-S/16
        & 1,000 & 80.12 & 74.90 & 79.92
        & \cellcolor{hlight_values}\textbf{81.97} \\
        ViT-S/16
        & 10,000 & 80.12 & 75.28 & 81.59
& \cellcolor{hlight_values}\textbf{83.79} \\
ViT-S/16
& 50,000 & 80.12 & 77.99 & 85.62
& \cellcolor{hlight_values}\textbf{88.41} \\
        ViT-S/16
        & 100,000 & 80.12 & 83.61 & 90.04
        & \cellcolor{hlight_values}\textbf{91.68} \\
        \bottomrule
    \end{tabular}%
    }
\end{table}

\FloatBarrier

\paragraph{Number of tasks vs.\ number of fitted adapters.}
In the study above every additional adapter is also a new task. To
separate the two on ViT-S/16, we build banks of 100K adapters on the 10K
distinct tasks of the 10K bank (the original adapter plus nine further fits
per task from different random initializations of the LoRA factors; same
support, fit and query images) and train the generator with the same recipe
and evaluation episodes, with three seeds
(Table~\ref{tab:app_bank_size_control}a). More fitted adapters for the same
tasks recover 4.6 of the 5.2~pp between the 10K and the 100K bank on
CIFAR-100 (94.46, against 89.84 and 95.04) and 4.4 of the 7.7~pp on
Tiny-ImageNet (85.99, against 81.59 and 89.30); the remaining 0.6 and
3.3~pp require distinct tasks. We also hold the bank at 100K adapters and
vary the number of distinct tasks on Tiny-ImageNet
(Table~\ref{tab:app_bank_size_control}b): accuracy increases with the
number of tasks, 85.99, 87.92, 88.86 and 89.30 for 10K, 25K, 50K and 100K
tasks, and the last step is within seed variation. Independent fits of one
task are different targets (cosine 0.72 between two fits of the same task),
so every fitted adapter is additional supervision for the generator. Both
the number of fitted adapters and task diversity contribute to the gain.
The 100K rows average three seeds, including the run of
Table~\ref{tab:target_bank_scaling} (95.08 and 90.04).

\paragraph{Training budget.}
Every bank size uses the same limit of 120 epochs with an
early-stopping patience of 15 epochs, so for the same number of epochs a
10K generator receives about one-tenth of the optimizer updates of a 100K
generator. To test whether this explains the gain, we trained the 10K-bank
generator on ViT-S/16 for exactly as many optimizer updates as the
100K-bank generator (66.1K on CIFAR-100 and 91.5K on Tiny-ImageNet, i.e.,
470 and 649 epochs), with early stopping off and the learning-rate schedule
stretched over the full length, with three seeds
(Table~\ref{tab:app_bank_size_control}a). At the best-validation
checkpoint, equal updates close 5\% of the gap to the 100K bank on
CIFAR-100 (90.12 against 89.84; 100K: 95.04) and 18\% on Tiny-ImageNet
(82.99 against 81.59; 100K: 89.30). The best checkpoints occur at epochs
54--56 and 76--82, and training to the end overfits (85.63 and 69.44 at the
final checkpoint). The gain from a larger bank is therefore not explained
by the number of optimizer updates.

\begin{table}[htbp]
\centering
\caption{
Bank-size controls on ViT-S/16. Support-selected accuracy (\%); mean
$\pm$ SD over three seeds where a spread is given. (a) 100 official tasks.
Equal updates: the 10K-bank generator trained for as many optimizer updates
as the 100K-bank generator, with early stopping off. The 100K-bank row
averages three seeds, including the run of
Table~\ref{tab:target_bank_scaling} (95.08 and 90.04). (b) Tiny-ImageNet,
100K adapters in every bank, official and random tasks.
}
\label{tab:app_bank_size_control}
\small
\setlength{\tabcolsep}{4pt}
\renewcommand{\arraystretch}{1.15}
\begin{adjustbox}{max width=\textwidth}
\begin{tabular}{lcc}
\toprule
\textbf{(a) Generator} & \textbf{CIFAR-100} & \textbf{Tiny-ImageNet} \\
\midrule
10K bank (original run) & 89.84 & 81.59 \\
10K bank, equal updates, best checkpoint & $90.12 \pm 0.13$ & $82.99 \pm 0.10$ \\
10K bank, equal updates, final checkpoint & $85.63 \pm 0.46$ & $69.44 \pm 0.39$ \\
100K adapters fitted on the same 10K tasks (10 fits per task) & $94.46 \pm 0.21$ & $85.99 \pm 0.16$ \\
100K bank & $95.04 \pm 0.10$ & $89.30 \pm 0.67$ \\
\bottomrule
\end{tabular}
\end{adjustbox}

\vspace{6pt}
\begin{adjustbox}{max width=\textwidth}
\begin{tabular}{lcc}
\toprule
\textbf{(b) Bank (Tiny-ImageNet, 100K adapters)} & \textbf{Official} & \textbf{Random} \\
\midrule
10K tasks $\times$ 10 fits & $85.99 \pm 0.16$ & $86.46 \pm 0.24$ \\
25K tasks $\times$ 4 fits & $87.92 \pm 0.29$ & $88.50 \pm 0.68$ \\
50K tasks $\times$ 2 fits & $88.86 \pm 0.31$ & $89.15 \pm 0.36$ \\
100K tasks $\times$ 1 fit & $89.30 \pm 0.67$ & $89.46 \pm 0.46$ \\
\bottomrule
\end{tabular}
\end{adjustbox}
\end{table}

\subsubsection{Text-Generation Bank-Size Ablations}

\begin{table}[H]
    \centering
    \caption{
    Effect of bank size on text performance (commonsense domain, single-dataset
    banks). All results are mean query scores over 200 test tasks per dataset
    (accuracy in \%; BLEU-4 for CommonGen), using the official test split of
    each dataset. Each task uses 10 support rows and 100 disjoint query rows,
    with 16 generated adapters and 96 flow steps per adapter. Targets is the
    number of LoRAs per dataset (total bank size in parentheses); one generator
    is trained per bank size on all five datasets. Support-selected chooses the
    adapter with the highest support score; Best-of-16 uses query labels and is
    an oracle diagnostic. The highest score in each row is bolded and highlighted.
    }
    \label{tab:target_bank_scaling_text}
    \small
    \setlength{\tabcolsep}{25pt}
    \renewcommand{\arraystretch}{1.15}
    \resizebox{\textwidth}{!}{%
    \begin{tabular}{lrrrrr}
        \toprule
        \textbf{Dataset} &
        \textbf{Targets} &
        \textbf{Frozen} &
        \makecell{\textbf{Generated}\\\textbf{mean}} &
        \makecell{\textbf{Support-}\\\textbf{selected}} &
        \textbf{Best-of-16} \\
        \midrule
        ART & 200 (1K) & 68.71 & 68.91 & 68.81 & \cellcolor{hlight_values}\textbf{71.11} \\
        ART & 1K (5K) & 68.71 & 71.04 & 71.12 & \cellcolor{hlight_values}\textbf{73.57} \\
        ART & 5K (25K) & 68.71 & 71.38 & 71.33 & \cellcolor{hlight_values}\textbf{73.93} \\
        ART & 10K (50K) & 68.71 & 71.43 & 71.58 & \cellcolor{hlight_values}\textbf{74.03} \\
        ART & 20K (100K) & 68.71 & 71.47 & 71.66 & \cellcolor{hlight_values}\textbf{74.17} \\
        \midrule
        PIQA & 200 (1K) & 70.05 & 71.60 & 72.01 & \cellcolor{hlight_values}\textbf{74.11} \\
        PIQA & 1K (5K) & 70.05 & 74.21 & 74.10 & \cellcolor{hlight_values}\textbf{77.05} \\
        PIQA & 5K (25K) & 70.05 & 74.76 & 74.69 & \cellcolor{hlight_values}\textbf{77.56} \\
        PIQA & 10K (50K) & 70.05 & 74.87 & 74.80 & \cellcolor{hlight_values}\textbf{77.55} \\
        PIQA & 20K (100K) & 70.05 & 74.98 & 75.16 & \cellcolor{hlight_values}\textbf{77.67} \\
        \midrule
        ECQA & 200 (1K) & 65.82 & 65.50 & 65.47 & \cellcolor{hlight_values}\textbf{67.58} \\
        ECQA & 1K (5K) & 65.82 & 67.67 & 67.62 & \cellcolor{hlight_values}\textbf{70.25} \\
        ECQA & 5K (25K) & 65.82 & 68.30 & 68.42 & \cellcolor{hlight_values}\textbf{70.94} \\
        ECQA & 10K (50K) & 65.82 & 68.44 & 68.56 & \cellcolor{hlight_values}\textbf{71.12} \\
        ECQA & 20K (100K) & 65.82 & 68.59 & 68.67 & \cellcolor{hlight_values}\textbf{71.34} \\
        \midrule
        e-SNLI & 200 (1K) & 56.16 & 63.32 & 69.74 & \cellcolor{hlight_values}\textbf{71.01} \\
        e-SNLI & 1K (5K) & 56.16 & 87.53 & 87.50 & \cellcolor{hlight_values}\textbf{89.70} \\
        e-SNLI & 5K (25K) & 56.16 & 87.75 & 87.81 & \cellcolor{hlight_values}\textbf{89.84} \\
        e-SNLI & 10K (50K) & 56.16 & 87.77 & 87.84 & \cellcolor{hlight_values}\textbf{89.89} \\
        e-SNLI & 20K (100K) & 56.16 & 87.82 & 87.88 & \cellcolor{hlight_values}\textbf{89.97} \\
        \midrule
        CommonGen & 200 (1K) & 15.23 & 15.63 & 16.93 & \cellcolor{hlight_values}\textbf{17.61} \\
        CommonGen & 1K (5K) & 15.23 & 22.93 & 24.21 & \cellcolor{hlight_values}\textbf{25.84} \\
        CommonGen & 5K (25K) & 15.23 & 22.90 & 24.01 & \cellcolor{hlight_values}\textbf{25.81} \\
        CommonGen & 10K (50K) & 15.23 & 22.86 & 23.79 & \cellcolor{hlight_values}\textbf{25.75} \\
        CommonGen & 20K (100K) & 15.23 & 22.96 & 23.91 & \cellcolor{hlight_values}\textbf{25.93} \\
        \bottomrule
    \end{tabular}%
    }
\end{table}

\FloatBarrier
{
\subsection{Component Ablations}
\label{app:component_ablations}

This section isolates three design choices of \TaskGenLoRA: the
canonical SVD target representation, stochastic flow generation, and
the support encoder. Every ablation is matched to a reference run of
\TaskGenLoRA: it keeps the adapter bank, the 90K/10K split, the training
recipe and seed, the architecture, and the 100 official evaluation
tasks fixed, and changes exactly one component.
Table~\ref{tab:ablation_components} reports the target-representation
and generation-objective ablations, and
Table~\ref{tab:ablation_support_encoder} reports the support-encoder
ablations, on all six dataset--backbone pairs. The reference run is the
seed-matched run used for the added baselines in
Table~\ref{tab:image_main_results}; its support-selected accuracy is
within 0.8 percentage points (pp) of the main results.

\begin{table}[!htbp]
    \centering
    \caption{%
    Target-representation and generation-objective ablations.
    Mean query accuracy (\%) on the 100 official tasks per
    dataset--backbone pair, under the protocol of
    Table~\ref{tab:image_main_results}. \TaskGenLoRA is the seed-matched
    reference run; every other generator differs from it in one
    component. Rotated factors applies a random rank-32 rotation to the
    LoRA factors of each task, leaving \(\Delta W\) unchanged. Raw
    factors uses the factors exactly as produced by LoRA training (no
    rotation, no SVD). Deterministic trains the same network and support
    encoder by regression (MSE) instead of Flow Matching and outputs one
    adapter per task; it is the HyperTune column of
    Table~\ref{tab:image_main_results}. All generated variants report
    support-selected accuracy; Best-of-16 uses query labels and is an
    oracle diagnostic. Green marks \TaskGenLoRA; the highest non-oracle
    accuracy in each row is bolded.}
    \label{tab:ablation_components}
    \small
    \setlength{\tabcolsep}{8pt}
    \renewcommand{\arraystretch}{1.15}
    \resizebox{\textwidth}{!}{%
    \begin{tabular}{llrrrrrr}
        \toprule
         &  &  &  &
        \multicolumn{2}{c}{\textbf{No canonicalization}} &  & \\
        \cmidrule(lr){5-6}
        \textbf{Dataset} & \textbf{Backbone} &
        \textbf{Frozen} &
        \cellcolor{hgreen}\makecell{\textbf{\TaskGenLoRA}\\\textbf{(support-selected)}} &
        \makecell{\textbf{Rotated}\\\textbf{factors}} &
        \makecell{\textbf{Raw}\\\textbf{factors}} &
        \makecell{\textbf{Deterministic}\\\textbf{(regression)}} &
        \makecell{\textbf{\TaskGenLoRA}\\\textbf{Best-of-16}} \\
        \midrule
        \multirow{3}{*}{CIFAR-100}
         & EfficientNet-V2-S
         & 86.91 & \cellcolor{hgreen}\textbf{94.39} & 87.93 & 87.83 & 90.23 & 95.72 \\
         & ConvNeXt-V2 Tiny
         & 81.05 & \cellcolor{hgreen}\textbf{93.74} & 82.54 & 78.95 & 91.36 & 95.76 \\
         & ViT-S/16
         & 81.64 & \cellcolor{hgreen}\textbf{94.79} & 82.76 & 77.02 & 93.78 & 96.49 \\
        \midrule
        \multirow{3}{*}{Tiny-ImageNet}
         & EfficientNet-V2-S
         & 79.52 & \cellcolor{hgreen}\textbf{82.15} & 79.53 & 79.30 & 81.61 & 83.33 \\
         & ConvNeXt-V2 Tiny
         & 81.17 & \cellcolor{hgreen}\textbf{85.13} & 81.28 & 81.37 & 84.80 & 85.64 \\
         & ViT-S/16
         & 80.12 & \cellcolor{hgreen}\textbf{89.32} & 78.74 & 73.99 & 84.23 & 91.36 \\
        \bottomrule
    \end{tabular}%
    }
\end{table}

\paragraph{Raw vs.\ SVD-canonicalized factors.}
The two no-canonicalization variants train the generator on the same
effective updates \(\Delta W\) as \TaskGenLoRA and change only the
factor representation \((A,B)\). With a random rank-32 rotation of the
factors per task, support-selected accuracy drops by 2.6--12.0~pp
relative to \TaskGenLoRA and ends roughly at the frozen classifier.
With the factors exactly as LoRA training produced them, the generator
behaves like the rotated control on CIFAR-100 EfficientNet-V2-S and on
Tiny-ImageNet EfficientNet-V2-S and ConvNeXt-V2 Tiny (within 0.3~pp of
it). On CIFAR-100 ConvNeXt-V2 Tiny, CIFAR-100 ViT-S/16, and
Tiny-ImageNet ViT-S/16 it is worse than the rotated control and falls
below the frozen classifier (78.95, 77.02, and 73.99 vs.\ 81.05, 81.64,
and 80.12 frozen). Without canonicalization, the generator recovers
almost none of the gain: neither variant exceeds the frozen classifier
by more than 1.5~pp in any setting.

\paragraph{Deterministic hypernetwork vs.\ stochastic flow.}
The deterministic variant uses the same network and support encoder as
\TaskGenLoRA but is trained by regression (MSE) to the canonical target
instead of by Flow Matching. It trails \TaskGenLoRA by 4.2, 2.4, and
1.0~pp on CIFAR-100 (EfficientNet-V2-S, ConvNeXt-V2 Tiny, ViT-S/16) and
by 0.5, 0.3, and 5.1~pp on Tiny-ImageNet. It improves on the frozen
classifier in every setting, but it outputs a single adapter per task
and therefore has none of the Best-of-16 headroom shown in the last
column of Table~\ref{tab:ablation_components}. The gap comes from
candidate diversity combined with selection rather than from a better
point estimate: on both ViT-S/16 settings, the deterministic model
exceeds the generated mean of \TaskGenLoRA (93.78 vs.\ 93.55 on
CIFAR-100; 84.23 vs.\ 83.35 on Tiny-ImageNet) but not its
support-selected candidate.

\paragraph{Alternative support encoders.}
Table~\ref{tab:ablation_support_encoder} changes the support encoder in
two ways: a DeepSets (mean-pooling) encoder in place of the set
transformer, and frozen pretrained DINOv2 ViT-B/14 features in place of
the base model's own features. The DeepSets encoder lowers
support-selected accuracy by 0.9~pp on CIFAR-100 ViT-S/16 and by 5.3~pp
on Tiny-ImageNet ViT-S/16, where its generated mean even falls below
the frozen classifier (71.49 vs.\ 80.12). Attention across support
examples therefore matters most where \TaskGenLoRA relies most on
selecting among diverse candidates. On the ConvNeXt-V2 Tiny models,
DeepSets costs 0.8~pp (CIFAR-100) and 0.2~pp (Tiny-ImageNet). On
Tiny-ImageNet EfficientNet-V2-S, where \TaskGenLoRA gains nothing from
selection, it matches \TaskGenLoRA (82.30 vs.\ 82.15); on CIFAR-100
EfficientNet-V2-S it costs 0.7~pp because its candidates are worse on
average (generated mean 92.82 vs.\ 94.28). Frozen DINOv2 features of
the same support images, in contrast, perform on par with the base
model's own features: support-selected accuracy is within 0.7~pp of
\TaskGenLoRA in all six settings. On Tiny-ImageNet ViT-S/16, DINOv2 is
0.5~pp lower on official tasks (88.79 vs.\ 89.32) and 0.6~pp higher on
random tasks (89.57 vs.\ 88.96). The generator therefore does not
depend on reading the classifier's own representation.

\begin{table}[!htbp]
    \centering
    \caption{%
    Support-encoder ablations. Support-selected mean query accuracy
    (\%) on the same 100 official tasks and under the same protocol as
    Table~\ref{tab:ablation_components}. \TaskGenLoRA uses a
    set-transformer encoder over the base model's own features. DeepSets
    replaces the set transformer with a mean-pooling encoder. DINOv2
    replaces the base-model features with frozen pretrained DINOv2
    ViT-B/14 features of the same support images. Green marks
    \TaskGenLoRA; blue shading marks a row-best result outside
    \TaskGenLoRA.}
    \label{tab:ablation_support_encoder}
    \small
    \setlength{\tabcolsep}{18pt}
    \renewcommand{\arraystretch}{1.15}
    \resizebox{\textwidth}{!}{%
    \begin{tabular}{llrrrr}
        \toprule
        \textbf{Dataset} & \textbf{Backbone} &
        \textbf{Frozen} &
        \cellcolor{hgreen}\makecell{\textbf{\TaskGenLoRA}\\\textbf{(set transformer,}\\\textbf{base features)}} &
        \makecell{\textbf{DeepSets}\\\textbf{encoder}} &
        \makecell{\textbf{DINOv2}\\\textbf{features}} \\
        \midrule
        \multirow{3}{*}{CIFAR-100}
         & EfficientNet-V2-S
         & 86.91 & \cellcolor{hgreen}\textbf{94.39} & 93.68 & 94.13 \\
         & ConvNeXt-V2 Tiny
         & 81.05 & \cellcolor{hgreen}\textbf{93.74} & 92.90 & 93.29 \\
         & ViT-S/16
         & 81.64 & \cellcolor{hgreen}\textbf{94.79} & 93.88 & 94.63 \\
        \midrule
        \multirow{3}{*}{Tiny-ImageNet}
         & EfficientNet-V2-S
         & 79.52 & \cellcolor{hgreen}82.15 & 82.30 & \cellcolor{hlight_values}\textbf{82.78} \\
         & ConvNeXt-V2 Tiny
         & 81.17 & \cellcolor{hgreen}85.13 & 84.93 & \cellcolor{hlight_values}\textbf{85.15} \\
         & ViT-S/16
         & 80.12 & \cellcolor{hgreen}\textbf{89.32} & 84.00 & 88.79 \\
        \bottomrule
    \end{tabular}%
    }
\end{table}

\FloatBarrier
}%

{

\subsection{Support-Shuffling and Task-Sensitivity Controls}
\label{app:support_dependence}

These controls test whether the generator uses the support set of each
task or only a dataset-level prior. The first shuffles support
conditions between tasks of the same dataset. The second measures, in
parameter space, whether candidates generated for the same task are
more alike than candidates generated for different tasks. Both use the
six image settings.

\paragraph{Shuffled support conditions.}
This control uses 100 novel tasks per setting, drawn for this
experiment. They are not the official tasks of
Table~\ref{tab:image_main_results}, and the frozen classifier is
evaluated on the same query images. For every pair of these tasks
\((i,j)\), we generate an adapter from the support set of task \(i\)
and score it on the queries of task \(j\), giving \(100\times100\)
pairs per setting.
Table~\ref{tab:ablation_support_shuffle} reports the generated mean
without candidate selection; matched support is the case \(i=j\) and
shuffled support the case \(i\neq j\). With a shuffled support set, the
generated adapter falls to or far below the frozen classifier in every
setting: it is 0.2~pp below it on Tiny-ImageNet ConvNeXt-V2 Tiny and
2.3 to 42.2~pp below it in the other five settings. The matched
advantage ranges from 3.6 to 52.4~pp. The
generator therefore reads the support set rather than a dataset-level
prior.

\begin{table}[!htbp]
    \centering
    \caption{%
    Support-shuffling control. Mean query accuracy (\%) of generated
    adapters (generated mean, no candidate selection) over all
    \(100\times100\) pairs of the 100 novel tasks drawn for this control
    per dataset--backbone pair. Frozen is measured on the same query
    images, so it differs from the official-task values in
    Table~\ref{tab:image_main_results}.
    Matched support conditions the generator on the support set of the
    evaluated task; Shuffled support conditions it on the support set
    of a different task from the same dataset. Matched advantage is
    Matched minus Shuffled, in percentage points.}
    \label{tab:ablation_support_shuffle}
    \small
    \setlength{\tabcolsep}{16pt}
    \renewcommand{\arraystretch}{1.15}
    \resizebox{\textwidth}{!}{%
    \begin{tabular}{llrrrr}
        \toprule
        \textbf{Dataset} & \textbf{Backbone} &
        \textbf{Frozen} &
        \cellcolor{hgreen}\makecell{\textbf{Matched}\\\textbf{support}} &
        \makecell{\textbf{Shuffled}\\\textbf{support}} &
        \makecell{\textbf{Matched}\\\textbf{advantage}} \\
        \midrule
        \multirow{3}{*}{CIFAR-100}
         & EfficientNet-V2-S
         & 87.44 & \cellcolor{hgreen}\textbf{94.49} & 84.82 & +9.7 \\
         & ConvNeXt-V2 Tiny
         & 82.38 & \cellcolor{hgreen}\textbf{92.55} & 40.17 & +52.4 \\
         & ViT-S/16
         & 82.49 & \cellcolor{hgreen}\textbf{94.06} & 44.91 & +49.2 \\
        \midrule
        \multirow{3}{*}{Tiny-ImageNet}
         & EfficientNet-V2-S
         & 78.99 & \cellcolor{hgreen}\textbf{82.01} & 76.66 & +5.4 \\
         & ConvNeXt-V2 Tiny
         & 81.51 & \cellcolor{hgreen}\textbf{84.96} & 81.33 & +3.6 \\
         & ViT-S/16
         & 80.48 & \cellcolor{hgreen}\textbf{83.82} & 46.54 & +37.3 \\
        \bottomrule
    \end{tabular}%
    }
\end{table}

\paragraph{Task sensitivity in parameter space.}
The same holds in parameter space.
Appendix~\ref{app:similarity_details}
(Table~\ref{tab:app_lora_similarity_5task},
Figure~\ref{fig:app_image_similarity}) compares the effective updates
\(\Delta W=(\alpha/r)BA\) of adapters generated for five tasks, with two
samples each. We repeat that comparison at full scale: all 16
candidates for each of the 100 official tasks, i.e., 1{,}600 generated
adapters per setting (12{,}000 same-task and 1{,}267{,}200
different-task pairs), produced by the main-result generators under the
same evaluation protocol. If the generator ignored the support set and
produced one dataset-level adapter, two candidates for the same task
would be no more alike than candidates for different tasks.
Table~\ref{tab:ablation_task_similarity} shows that they are far more
alike. Same-task similarity exceeds different-task similarity for every
one of the 100 tasks in all six settings, and for 9{,}599 of the
9{,}600 generated adapters the nearest other adapter is a candidate for
the same task. The similarity between different tasks also follows task
content: it rises monotonically with the number of classes two tasks
share in all six settings, for example on CIFAR-100 ConvNeXt-V2 Tiny
from 0.28 (no shared class) to 0.33, 0.37, 0.43, and 0.48 (one to four
shared classes). The correlation between shared-class count and
task-level similarity is 0.40 to 0.86.

\begin{table}[!htbp]
    \centering
    \caption{%
    Task sensitivity of generated adapters in parameter space. Cosine
    similarity of effective updates \(\Delta W\) among the 1{,}600
    adapters generated per dataset--backbone pair (16 candidates for
    each of the 100 official tasks). Gap is the per-task mean
    difference between same-task and different-task similarity, with a
    95\% bootstrap interval over tasks. The last column is the share of
    adapters whose most similar other adapter, out of 1{,}599, belongs
    to the same task; chance is 0.9\%.}
    \label{tab:ablation_task_similarity}
    \small
    \setlength{\tabcolsep}{12pt}
    \renewcommand{\arraystretch}{1.15}
    \resizebox{\textwidth}{!}{%
    \begin{tabular}{llrrcr}
        \toprule
        \textbf{Dataset} & \textbf{Backbone} &
        \makecell{\textbf{Same}\\\textbf{task}} &
        \makecell{\textbf{Different}\\\textbf{tasks}} &
        \makecell{\textbf{Gap}\\\textbf{[95\% CI]}} &
        \makecell{\textbf{Nearest neighbour}\\\textbf{from same task (\%)}} \\
        \midrule
        \multirow{3}{*}{CIFAR-100}
         & EfficientNet-V2-S
         & 0.603 & 0.101 & 0.502 [0.490, 0.515] & 100.0 \\
         & ConvNeXt-V2 Tiny
         & 0.880 & 0.327 & 0.553 [0.550, 0.557] & 100.0 \\
         & ViT-S/16
         & 0.598 & 0.346 & 0.252 [0.248, 0.257] & 100.0 \\
        \midrule
        \multirow{3}{*}{Tiny-ImageNet}
         & EfficientNet-V2-S
         & 0.926 & 0.579 & 0.346 [0.342, 0.350] & 100.0 \\
         & ConvNeXt-V2 Tiny
         & 0.904 & 0.368 & 0.536 [0.534, 0.538] & 100.0 \\
         & ViT-S/16
         & 0.608 & 0.451 & 0.157 [0.153, 0.161] & 99.9 \\
        \bottomrule
    \end{tabular}%
    }
\end{table}

The generated update is therefore a function of the support set, and
the shuffling control shows that this dependence is what makes it
effective: the update generated for another task of the same dataset is
wrong for the current one. Different-task similarity is not zero
because all tasks of a setting adapt the same backbone to the same
image domain, so their updates share a component. This shared part is
largest on Tiny-ImageNet EfficientNet-V2-S (0.579), which is also the
setting where \TaskGenLoRA gains least over the frozen classifier
(+2.6~pp).

\FloatBarrier
}%

{\subsection{Text Support Controls: Dataset Prior vs.\ Task-Specific Adaptation}
\label{app:text_support_controls}}

To test whether the text gains come from the support set or from a
dataset-level prior, we rerun the generator on the same test tasks, query
questions and decoding with three changed conditions: the support set of
another task of the same dataset, the support set of a task of a different
dataset, and no support set (the null condition used for condition
dropout). We also fit one LoRA per dataset on 2,000 training examples
(500 steps, bank recipe) as a dataset-identity baseline. Each task has 6
candidates and the tables report the mean over candidates, so no selection
is involved (Tables~\ref{tab:app_text_controls_commonsense}
and~\ref{tab:app_text_controls_other}).

\begin{itemize}
\item \emph{The support set is needed.} Without it the generator
loses 7.2 points on the commonsense average and 41 on MATH. With a support
set from a different dataset it falls below the frozen model on the
commonsense average (51.18 vs.\ 54.87).
\item \emph{Part of the gain is a prior of the bank.} Without any
support set the generator is still above the frozen model on e-SNLI,
CommonGen and Gretel SQL.
\item \emph{The support set is used at the level of the dataset.} A
support set from another task of the same dataset gives the same result as
the task's own (64.16 vs.\ 64.19, 63.09 vs.\ 63.20, 60.26 vs.\ 60.76,
83.41 vs.\ 83.43). A text task is a random sample of one dataset, so two
tasks of a dataset pose the same problem. In vision, where each task is a
different class set, the same exchange removes the whole gain
(Appendix~\ref{app:support_dependence}).
\item \emph{One LoRA per dataset is on par on the training
datasets} (63.99 vs.\ 64.19 for \TaskGenLoRA on the commonsense average).
\TaskGenLoRA needs neither a dataset label nor training for a new dataset:
on the unseen datasets it stays above the frozen and the unconditional
model (Appendix~\ref{app:unseen_text_datasets}).
\end{itemize}

For text, the gain of \TaskGenLoRA is therefore adaptation to the
dataset as identified from the support set, not to an individual task
within a dataset. Frozen-model scores on MATH move by up to 1 pp between
decoding runs, so differences of that size on MATH should not be read.

\begin{table*}[t]
\centering
\caption{
Text support controls on the five commonsense datasets (50 tasks per
dataset; accuracy in \%, BLEU-4 for CommonGen; mean over 6 candidates).
}
\label{tab:app_text_controls_commonsense}

\small
\setlength{\tabcolsep}{4pt}
\renewcommand{\arraystretch}{1.15}

\begin{adjustbox}{max width=\textwidth}
\begin{tabular}{lcccccc}
\toprule
\textbf{Method} & \textbf{ART} & \textbf{PIQA} & \textbf{ECQA} & \textbf{e-SNLI} & \textbf{CommonGen} & \textbf{Average} \\
\midrule
Frozen model & 67.64 & 70.08 & 65.52 & 55.76 & 15.34 & 54.87 \\
\midrule
\TaskGenLoRA, unconditional & 65.07 & 69.56 & 64.57 & 67.63 & 18.35 & 57.04 \\
\TaskGenLoRA, support from a different dataset & 33.43 & 74.88 & 64.63 & 62.73 & 20.24 & 51.18 \\
\TaskGenLoRA, support from another task of the same dataset & 70.71 & 73.67 & 68.33 & 88.02 & 20.09 & 64.16 \\
\TaskGenLoRA, own support set & 70.70 & 73.72 & 68.38 & 88.08 & 20.06 & 64.19 \\
\midrule
Target LoRA (gradient fit on 100 task examples) & 68.74 & 72.36 & 66.72 & 85.08 & 23.91 & 63.36 \\
Support LoRA (gradient fit on the 10 support examples) & 62.58 & 68.44 & 59.68 & 75.26 & 22.73 & 57.74 \\
Dataset LoRA (one LoRA per dataset, 2,000 training examples) & 72.84 & 74.70 & 66.54 & 82.50 & 23.36 & 63.99 \\
\bottomrule
\end{tabular}
\end{adjustbox}
\end{table*}

\begin{table*}[t]
\centering
\caption{
Text support controls on other datasets (mean over candidates, \%). The
exchange with another task is not reported for OpenBookQA, SciQ and
HellaSwag.
}
\label{tab:app_text_controls_other}

\small
\setlength{\tabcolsep}{4pt}
\renewcommand{\arraystretch}{1.15}

\begin{adjustbox}{max width=\textwidth}
\begin{tabular}{lcccc}
\toprule
\textbf{Dataset} & \textbf{Frozen} & \textbf{Unconditional} & \makecell[c]{\textbf{Another task,}\\\textbf{same dataset}} & \makecell[c]{\textbf{Own}\\\textbf{support set}} \\
\midrule
MATH (50 tasks) & 61.88 & 21.90 & 63.09 & 63.20 \\
Gretel SQL (20 tasks) & 56.68 & 57.70 & 60.26 & 60.76 \\
ARC, not seen in training (100 tasks) & 82.44 & 81.34 & 83.41 & 83.43 \\
OpenBookQA, SciQ, HellaSwag, not seen in training (150 tasks) & 68.40 & 67.31 & -- & 69.65 \\
\bottomrule
\end{tabular}
\end{adjustbox}
\end{table*}

{\subsection{Generalization to Held-Out Classes}
\label{app:heldout_classes}}

The image tasks in the main experiments recombine classes that
appear in the adapter bank. To test transfer to classes outside the bank,
we use the Tiny-ImageNet seen-180 bank, in which no task contains any of
20 held-out classes. Every method is trained on this bank and scored on
the same episodes: 100 ten-way tasks drawn from the 20 held-out classes
and 100 ten-way tasks drawn from the 180 seen classes, using class
combinations that are absent from the bank.
Table~\ref{tab:app_heldout_classes} reports the results.

On the held-out classes no method improves over the frozen
classifier on any backbone. The losses are largest on ViT-S/16, where
\TaskGenLoRA loses 25.2 pp. On novel combinations of seen classes the
support-conditioned generators gain: \TaskGenLoRA by 2.9, 3.5 and 11.8 pp,
DnD by 2.3, 3.1 and 14.9 pp, and HyperTuning-style by 2.4, 3.2 and 5.4 pp
on EfficientNet-V2-S, ConvNeXt-V2 Tiny and ViT-S/16, and FLoWN-style on
two of the three backbones. p-diff and DeepWeightFlow, which do not read
the support set, and RPG do not gain. DnD is ahead of \TaskGenLoRA on
ViT-S/16 in both columns, so we do not claim that \TaskGenLoRA is the most
robust of these generators outside the bank's classes.

The limitation is therefore not specific to \TaskGenLoRA, and it is
structural for generated head LoRAs. The generator is conditioned on the
support features together with a learned embedding of each support
image's class, indexed by the dataset class, and it must emit a head
update that raises the rows of the classes present and suppresses the
rest. For the 20 excluded classes neither part is trained: their class
embeddings receive no gradient, and every adapter in the bank leaves their
head rows in the suppressed role. Our claims are therefore restricted to
tasks within the bank's class distribution. Transfer to unseen classes
is outside the scope of a generated head LoRA: it would require adapters
that act on the backbone's features rather than on fixed class rows.
Appendix~\ref{app:frozen_candidate} shows that this failure can be
detected from the support set alone, by adding the frozen classifier as a
candidate in support-based selection.

\begin{table*}[t]
\centering
\caption{
Held-out and seen classes on Tiny-ImageNet seen-180. All methods are
trained on the same bank and evaluated on 100 ten-way tasks from the 20
held-out classes and 100 from the 180 seen classes (class combinations
absent from the bank). Support-selected query accuracy in \% with
full-class scoring; the change against the frozen classifier in
percentage points is given in parentheses.
}
\label{tab:app_heldout_classes}

\small
\setlength{\tabcolsep}{3.2pt}
\renewcommand{\arraystretch}{1.15}

\begin{adjustbox}{max width=\textwidth}
\begin{tabular}{lcccccc}
\toprule
& \multicolumn{2}{c}{\textbf{EffNet-V2-S}} & \multicolumn{2}{c}{\textbf{ConvNeXt-V2-T}} & \multicolumn{2}{c}{\textbf{ViT-S/16}} \\
\cmidrule(lr){2-3} \cmidrule(lr){4-5} \cmidrule(lr){6-7}
\textbf{Method} & \textbf{Held-out} & \textbf{Seen} & \textbf{Held-out} & \textbf{Seen} & \textbf{Held-out} & \textbf{Seen} \\
\midrule
Frozen classifier & 75.82 & 79.69 & 76.84 & 81.95 & 77.69 & 79.71 \\
p-diff~\citep{wang2024neural} & 75.64 ($-$0.2) & 79.67 ($-$0.0) & 76.72 ($-$0.1) & 82.20 (+0.2) & 40.49 ($-$37.2) & 56.00 ($-$23.7) \\
RPG (LSTM)~\citep{wang2025rpg} & 28.85 ($-$47.0) & 36.37 ($-$43.3) & 76.77 ($-$0.1) & 82.09 (+0.1) & 50.37 ($-$27.3) & 58.93 ($-$20.8) \\
DeepWeightFlow~\citep{gupta2026deepweightflow} & 74.55 ($-$1.3) & 78.01 ($-$1.7) & 76.59 ($-$0.3) & 82.23 (+0.3) & 70.82 ($-$6.9) & 77.75 ($-$2.0) \\
DnD~\citep{liang2025dnd} & 75.67 ($-$0.2) & 82.00 (+2.3) & 76.61 ($-$0.2) & 85.00 (+3.1) & 71.47 ($-$6.2) & 94.62 (+14.9) \\
FLoWN-style~\citep{saragih2025flown} & 75.55 ($-$0.3) & 81.34 (+1.6) & 76.75 ($-$0.1) & 84.63 (+2.7) & 77.37 ($-$0.3) & 77.26 ($-$2.4) \\
HyperTuning-style~\citep{phang2023hypertuning} & 75.79 ($-$0.0) & 82.12 (+2.4) & 76.66 ($-$0.2) & 85.18 (+3.2) & 66.41 ($-$11.3) & 85.07 (+5.4) \\
\midrule
\TaskGenLoRA (ours) & 75.52 ($-$0.3) & 82.63 (+2.9) & 76.54 ($-$0.3) & 85.47 (+3.5) & 52.45 ($-$25.2) & 91.47 (+11.8) \\
\bottomrule
\end{tabular}
\end{adjustbox}
\end{table*}

{ \subsection{Generalization to Unseen Text Datasets}
\label{app:unseen_text_datasets}}

We evaluate the 14-dataset text generator, without any retraining,
on five multiple-choice datasets that are not among the 14:
ARC-Easy and ARC-Challenge~\citep{clark2018arc},
OpenBookQA~\citep{mihaylov2018openbookqa}, SciQ~\citep{welbl2017sciq} and
HellaSwag~\citep{zellers2019hellaswag}. We draw 50 tasks per dataset with
10 support and 100 separate query questions each, and generate 6 adapters
per task. Table~\ref{tab:app_unseen_text_datasets} reports the results.

\begin{itemize}
\item \TaskGenLoRA is above the frozen model on all five datasets, by
0.8 to 2.1 pp for the generated mean (paired difference +1.0 pp on the two
ARC datasets and +1.3 pp on the other three; 95\% bootstrap intervals 0.6
to 1.4 and 0.8 to 1.7).
\item The gain comes from the support set: without it the same
generator is below the frozen model on all five datasets, and
conditioning is worth 2.1 to 2.3 pp.
\item A LoRA fitted by gradient descent on the same 10 support
questions is below the frozen model on all five datasets and 3.1 to 5.5 pp
below \TaskGenLoRA's support-selected adapter (3.7 pp on average) for the
best of 10, 30 and 100 steps, which is the row shown. On the five commonsense datasets of the training pool the
same fit is above the frozen model (57.74 vs.\ 54.87 on average) but 6.5
points below \TaskGenLoRA's generated adapters (64.19).
\item A target LoRA fitted on 100 questions per task is within 0.5 pp
of \TaskGenLoRA on ARC and SciQ and above it on OpenBookQA (2.7 pp) and
HellaSwag (4.1 pp).
\end{itemize}

The gains are small, and all five datasets are multiple choice, like
part of the commonsense training data, so this tests unseen datasets and
not an unseen answer format. Support-based selection adds nothing over the
average candidate here.
Appendix~\ref{app:unseen_text_more} adds three held-out datasets in
math, Python and SQL, where transfer is not uniform.
Appendix~\ref{app:text_lodo} holds out one training dataset at a time and
retrains the generator on the remaining datasets.

\begin{table*}[t]
\centering
\caption{
Accuracy (\%) on five datasets not seen in generator training (50 tasks
per dataset, 6 generated adapters per task). The unconditional row removes
the support set. Best-of-6 uses query labels and is a diagnostic ceiling
only.
}
\label{tab:app_unseen_text_datasets}

\small
\setlength{\tabcolsep}{4pt}
\renewcommand{\arraystretch}{1.15}

\begin{adjustbox}{max width=\textwidth}
\begin{tabular}{lcccccc}
\toprule
\textbf{Method} & \textbf{ARC-Easy} & \textbf{ARC-Challenge} & \textbf{OpenBookQA} & \textbf{SciQ} & \textbf{HellaSwag} & \textbf{Average} \\
\midrule
Frozen Qwen3-1.7B & 88.78 & 76.10 & 67.12 & 88.28 & 49.80 & 74.02 \\
Support LoRA (gradient fit on the 10 support questions) & 86.72 & 73.96 & 62.34 & 86.06 & 48.36 & 71.49 \\
Target LoRA (gradient fit on 100 task questions) & 89.08 & 76.88 & 70.70 & 88.56 & 55.98 & 76.24 \\
\midrule
\TaskGenLoRA, unconditional, generated mean & 87.88 & 74.81 & 64.92 & 87.85 & 49.15 & 72.92 \\
\TaskGenLoRA, generated mean & 89.58 & 77.28 & 67.98 & 89.09 & 51.87 & 75.16 \\
\TaskGenLoRA, support-selected & 89.90 & 77.44 & 67.88 & 89.16 & 51.66 & 75.21 \\
\TaskGenLoRA, best-of-6 (diagnostic) & 90.74 & 79.12 & 69.74 & 90.20 & 54.58 & 76.88 \\
\bottomrule
\end{tabular}
\end{adjustbox}
\end{table*}

\subsection{Generator-Seed Variability}
\label{app:seed_variability}

The main results use one generator per dataset--backbone pair. To
measure the effect of the generator seed, we trained further generators on
the same 100K bank and evaluated them on the 100 official tasks and on 100
random tasks. The table below reports support-selected accuracy (\%) as
mean $\pm$ SD over three seeds. For EfficientNet-V2-S and ConvNeXt-V2 Tiny
these are three further generators; for ViT-S/16 they are the main-result
generator and two further seeds, the same runs as the 100K-bank row of
Table~\ref{tab:app_bank_size_control}. On the official tasks the generator
seed moves support-selected accuracy by at most 0.4 pp in five settings
(largest range: CIFAR-100 ConvNeXt-V2 Tiny, 0.39 pp) and by 1.3 pp on
Tiny-ImageNet ViT-S/16 (90.04, 89.12 and 88.73), where \TaskGenLoRA relies
most on selecting among diverse candidates. The 90.04 reported for this
setting in the main results is therefore one seed and lies 0.7 pp above the
three-seed mean. On the random tasks the seed moves accuracy by up to
0.9 pp. This is small relative to the bank-size effect in
Table~\ref{tab:target_bank_scaling} where that effect is large (+2.6 to
+8.4 pp from 10K to 100K adapters).

\begin{center}
\small
\renewcommand{\arraystretch}{1.15}
\begin{tabular}{llcc}
\toprule
\textbf{Dataset} & \textbf{Backbone} & \textbf{Official tasks} & \textbf{Random tasks} \\
\midrule
\multirow{3}{*}{CIFAR-100}
& EfficientNet-V2-S & $94.36 \pm 0.15$ & $94.53 \pm 0.05$ \\
& ConvNeXt-V2 Tiny  & $93.58 \pm 0.20$ & $93.59 \pm 0.40$ \\
& ViT-S/16          & $95.04 \pm 0.10$ & $95.13 \pm 0.03$ \\
\midrule
\multirow{3}{*}{Tiny-ImageNet}
& EfficientNet-V2-S & $82.16 \pm 0.05$ & $82.89 \pm 0.03$ \\
& ConvNeXt-V2 Tiny  & $85.11 \pm 0.05$ & $85.07 \pm 0.03$ \\
& ViT-S/16          & $89.30 \pm 0.67$ & $89.46 \pm 0.46$ \\
\bottomrule
\end{tabular}
\end{center}

\FloatBarrier

\section{Computational Cost of Adaptation}
\label{app:efficiency}

\TaskGenLoRA replaces deployment-time gradient-based adapter
fitting with support-conditioned generation and selection.
Tables~\ref{tab:app_efficiency}
and~\ref{tab:app_efficiency_text} distinguish per-task adaptation
costs from the shared offline costs of adapter-bank construction
and generator training. Generation uses 10 labeled support
examples, compared with the 100 examples used to fit each
target adapter. All generation configurations use \(N=16\)
candidates and 96 flow steps unless otherwise specified.
This was the default of the original experiments.
Section~\ref{app:latency_frontier} adds a matched-hardware comparison
at reduced sampling budgets, which changes the latency picture: with
one Euler step, \TaskGenLoRA is faster per task than a gradient fit on
the same support set, although it still uses more FLOPs.

To compare costs, we define the time and FLOP ratios as
\[
R_T=\frac{T_{\mathrm{fit}}}{T_{\mathrm{STAGE}}},
\qquad
R_F=\frac{F_{\mathrm{fit}}}{F_{\mathrm{STAGE}}},
\]
where \(T\) denotes adaptation time and \(F\) denotes FLOPs.
Values above one favor \TaskGenLoRA; values below one favor
gradient-based fitting. These ratios describe the reported
configurations rather than a universal advantage over PEFT.

At the original default sampling budget, generation has higher reported
time and FLOPs than target fitting. For images, fitting uses
cached features and is amortized over 512-task batches, whereas
generation is timed per task on unmatched hardware. The image
time ratios are therefore descriptive cost ratios rather than
controlled latency comparisons. For text, the costs below
account for 16 candidates in every domain; the Math and Python
generation totals are recalculated from the stated
per-candidate costs.
For text we additionally measured the costs
(Table~\ref{tab:app_efficiency_text_measured}); these measurements
supersede the extrapolated text entries of
Table~\ref{tab:app_efficiency_text}. At the original default of 96 Euler
steps, generating one adapter takes 2.64\,s in batches of eight (3.92\,s
one at a time), so 16 candidates take 42\,s, which is more than fitting one
target LoRA (5 to 22\,s) or a LoRA on the 10 support questions (0.63 to
5.32\,s for 10 to 100 steps). On math and Python, decoding the candidates
costs more than either. Full fine-tuning of all 1.72 billion parameters
costs 0.11 to 0.38\,s per step at batch size 8. This default is not needed.
On the commonsense datasets, a single adapter generated with one Euler step
and no selection is as accurate as one generated with 96 steps (64.83
against 64.19; Appendix~\ref{app:text_fewstep},
Table~\ref{tab:app_text_fewstep}) and takes 0.07\,s, against 0.63\,s for a
10-step fit on the same 10 support questions, which reaches 57.74 and is
the most accurate of the 10-, 30- and 100-step fits. At one step, text
generation is therefore faster and more accurate than the short gradient
fit on these datasets. Few-step sampling was not measured on math, SQL or
Python.

The strongest compute reduction comes from the image
sampling-step ablation. Reducing the number of flow steps
from 96 to four lowers flow-sampling FLOPs by
\(\mathbf{24\times}\), with at most a
\(\mathbf{0.44}\)-percentage-point decrease in support-selected
accuracy. This reduction applies to sampling computation,
rather than total adaptation latency, because conditioning
and candidate selection introduce additional costs.
Thus, \TaskGenLoRA supports a favorable quality--sampling-compute
trade-off while eliminating deployment-time gradient updates.
Offline bank construction and generator training remain
shared costs, and whole-dataset full-gradient training and
SFT are reported as separate references.

\begin{table}[!htbp]
\centering
\caption{
\textbf{Compute cost for image-classification adaptation.}
Per-task fitting and generation costs, shared offline training
costs, and the full-gradient classifier reference.
Generation uses \(N=16\) candidates and 96 flow steps.
\(R_T=T_{\mathrm{fit}}/T_{\mathrm{STAGE}}\) and
\(R_F=F_{\mathrm{fit}}/F_{\mathrm{STAGE}}\);
values above one favor STAGE.
}
\label{tab:app_efficiency}
\small
\setlength{\tabcolsep}{4pt}

\resizebox{\textwidth}{!}{%
\begin{tabular}{lrrrrrrrrr}
\toprule
&
\multicolumn{3}{c}{\textbf{Fitted LoRA}} &
\multicolumn{3}{c}{\textbf{STAGE}} &
\multicolumn{2}{c}{\textbf{Fit / STAGE}} &
\textbf{Full-grad.} \\
\cmidrule(lr){2-4}
\cmidrule(lr){5-7}
\cmidrule(lr){8-9}
\cmidrule(lr){10-10}

\textbf{Backbone} &
\makecell{\textbf{Fit}\\\textbf{s/task}} &
\makecell{\textbf{Fit}\\\textbf{GFLOPs/task}} &
\makecell{\textbf{Bank}\\\textbf{GPU-h}} &
\makecell{\textbf{Gen.}\\\textbf{s/task}} &
\makecell{\textbf{Gen.}\\\textbf{GFLOPs/task}} &
\makecell{\textbf{Generator}\\\textbf{GPU-h}} &
\makecell{\textbf{Time}\\\(R_T\)} &
\makecell{\textbf{FLOPs}\\\(R_F\)} &
\textbf{GPU-h} \\
\midrule

\multicolumn{10}{c}{\textbf{CIFAR-100}} \\
\midrule
EfficientNet-V2-S
& 0.0153 & 2.60 & 0.43
& 0.592 & 6,281 & 5.32
& 0.0258 & 0.000414 & 3.72 \\

ConvNeXt-V2 Tiny
& 0.0126 & 1.60 & 0.35
& 0.999 & 5,868 & 5.23
& 0.0126 & 0.000273 & 7.95 \\

ViT-S/16
& 0.0144 & 0.85 & 0.40
& 1.642 & 10,169 & 3.01
& 0.0088 & 0.000084 & 0.21 \\

\midrule
\multicolumn{10}{c}{\textbf{Tiny-ImageNet}} \\
\midrule
EfficientNet-V2-S
& 0.0145 & 3.98 & 0.40
& 0.597 & 6,362 & 5.45
& 0.0243 & 0.000626 & 5.00 \\

ConvNeXt-V2 Tiny
& 0.0172 & 2.47 & 0.48
& 1.021 & 5,949 & 5.15
& 0.0168 & 0.000415 & 7.61 \\

ViT-S/16
& 0.0156 & 1.33 & 0.43
& 0.980 & 5,639 & 2.74
& 0.0159 & 0.000236 & 1.53 \\

\bottomrule
\end{tabular}%
}

\vspace{3pt}
\begin{minipage}{\textwidth}
\footnotesize
Fitting uses cached backbone features and 512-task batches;
generation is timed per task. Timings were collected on
NVIDIA H200 and A100 80GB GPUs without matching hardware
between fitting and generation. Consequently, \(R_T\) does
not represent a controlled wall-clock speedup.
Bank construction and generator training are separate
offline costs; the full-gradient classifier is shared
across tasks. FLOPs are analytic operation counts.
\end{minipage}
\end{table}

\begin{table}[!htbp]
\centering
\caption{
\textbf{Compute cost for text-generation adaptation.}
Per-task fitting and generation costs across domains,
with \(N=16\) candidates and 96 flow steps throughout.
Time and FLOP ratios use the reported domain means.
Values above one favor STAGE.
Full-parameter SFT is a separate whole-dataset reference.
}
\label{tab:app_efficiency_text}
\small
\setlength{\tabcolsep}{4pt}

\resizebox{\textwidth}{!}{%
\begin{tabular}{lrrrrrrrrr}
\toprule
&
\multicolumn{3}{c}{\textbf{Fitted LoRA}} &
\multicolumn{3}{c}{\textbf{STAGE}} &
\multicolumn{2}{c}{\textbf{Fit / STAGE}} &
\textbf{Full SFT} \\
\cmidrule(lr){2-4}
\cmidrule(lr){5-7}
\cmidrule(lr){8-9}
\cmidrule(lr){10-10}

\textbf{Domain (\#datasets)} &
\makecell{\textbf{Fit}\\\textbf{s/task}} &
\makecell{\textbf{Fit}\\\textbf{GFLOPs/task}} &
\makecell{\textbf{Bank}\\\textbf{GPU-h}} &
\makecell{\textbf{Gen.}\\\textbf{s/task}} &
\makecell{\textbf{Gen.}\\\textbf{GFLOPs/task}} &
\makecell{\textbf{Generator}\\\textbf{GPU-h}} &
\makecell{\textbf{Time}\\\(R_T\)} &
\makecell{\textbf{FLOPs}\\\(R_F\)} &
\textbf{GPU-h} \\
\midrule

Commonsense (5)
& \(6.5\pm1.0\)
& \(450{,}000\pm70{,}000\)
& 90.5
& 62.4
& 2,400,000
& 27.3
& 0.104
& 0.188
& \(0.6\pm0.4\) \\

Math (3)
& \(10.6\pm0.8\)
& \(1{,}260{,}000\pm90{,}000\)
& 88.2
& \(62.4^\dagger\)
& \(2{,}400{,}000^\dagger\)
& 27.3
& \(0.170^\dagger\)
& \(0.525^\dagger\)
& \(1.1\pm1.5\) \\

SQL (3)
& \(6.3\pm1.8\)
& \(810{,}000\pm220{,}000\)
& 52.8
& 62.4
& 2,400,000
& 27.3
& 0.101
& 0.338
& \(0.9\pm0.5\) \\

Python (3)
& \(11.1\pm1.0\)
& \(1{,}530{,}000\pm220{,}000\)
& 92.1
& \(62.4^\dagger\)
& \(2{,}400{,}000^\dagger\)
& 27.3
& \(0.178^\dagger\)
& \(0.638^\dagger\)
& \(0.6\pm0.4\) \\

\bottomrule
\end{tabular}%
}

\vspace{3pt}
\begin{minipage}{\textwidth}
\footnotesize
\(\dagger\) Calculated totals for 16 candidates, using the
stated per-candidate costs of 3.9 seconds and 150,000 GFLOPs.
The time estimates assume linear scaling and are not
independent measurements of 16-candidate latency.
Reported timings use NVIDIA H100 NVL GPUs.
Fitting uses 100 examples per task; generation is conditioned
on 10 support examples. The 27.3 GPU-h generator-training
cost is shared across all domains and must not be summed
over rows. Bank GPU-h values retain the supplied accounting
for 10,000 adapters per dataset; they are not costs for a
1,000-adapter bank. Full SFT uses three epochs on each
dataset's training pool. FLOPs are analytic operation counts.
\end{minipage}
\end{table}

\begin{table}[htbp]
\centering
\caption{
\textbf{Measured text costs.} Wall-clock on one NVIDIA RTX PRO 6000
(Blackwell) GPU unless noted, with Qwen3-1.7B and rank-8 LoRAs. Generation
and support-fit times are per adapter, measured on 40 commonsense tasks. Target-LoRA times for GSM8K and
MATH are taken from the bank-construction logs (H200).
}
\label{tab:app_efficiency_text_measured}
\small
\setlength{\tabcolsep}{4pt}
\renewcommand{\arraystretch}{1.15}
\begin{adjustbox}{max width=\textwidth}
\begin{tabular}{ll}
\toprule
\textbf{Step} & \textbf{Measured cost} \\
\midrule
Generate one adapter, one at a time (1 / 2 / 4 / 8 / 16 / 96 Euler steps) & 0.07 / 0.10 / 0.18 / 0.34 / 0.67 / 3.92\,s \\
Generate one adapter, eight per batch (same steps) & 0.05 / 0.07 / 0.13 / 0.24 / 0.45 / 2.64\,s; 42\,s for 16 candidates at 96 steps \\
Decode one adapter on a task's 200 evaluation questions & 0.46\,s commonsense, 4.5\,s Python, 7.0\,s MetaMathQA, 14.7\,s MATH \\
Fit a LoRA on the 10 support questions, one at a time (10 / 30 / 100 steps) & 0.63 / 1.76 / 5.32\,s; commonsense accuracy 57.74 / 57.03 / 57.53 \\
Fit a LoRA on the 10 support questions, eight in parallel (10 / 30 / 100 steps) & 0.40 / 1.10 / 3.58\,s per LoRA \\
Fit one target LoRA on 100 questions (100 steps) & 4.9--5.1\,s multiple choice; 14.6\,s GSM8K, 21.8\,s MATH (H200, bank logs) \\
Full fine-tuning, one epoch over the dataset (GPU-hours) & 0.40 GSM8K, 0.87 MATH, 0.41 e-SNLI, 0.23 Gretel, 0.32 KodCode-Filter \\
Full fine-tuning, three epochs (recipe of Appendix~\ref{app:baselines}; GPU-hours) & 1.20 GSM8K, 2.61 MATH, 1.23 e-SNLI, 0.69 Gretel, 0.96 KodCode-Filter \\
\bottomrule
\end{tabular}
\end{adjustbox}
\end{table}

\begin{table}[!htbp]
\centering
\caption{
\textbf{Image sampling compute versus adaptation quality.}
All configurations generate 16 candidates per task.
FLOP reduction is relative to 96-step STAGE and counts
flow-sampling computation only.
Accuracy loss is measured in percentage points.
}
\label{tab:sampling_efficiency_summary}
\small
\setlength{\tabcolsep}{5pt}
\renewcommand{\arraystretch}{1.1}

\begin{tabular}{lcccc}
\toprule
\textbf{Method} &
\textbf{Steps} &
\makecell{\textbf{Relative}\\\textbf{sampling FLOPs}} &
\makecell{\textbf{FLOP}\\\textbf{reduction}} &
\makecell{\textbf{Maximum}\\\textbf{accuracy loss (pp)}} \\
\midrule
STAGE & 96 & \(1\) & \(1\times\) & \(0\) \\
STAGE & 4 & \(1/24\) & \(\mathbf{24\times}\) & \(\leq 0.44\) \\
STAGE & 1 & \(1/96\) & \(\mathbf{96\times}\) & \(\leq 1.57\) \\
\bottomrule
\end{tabular}
\end{table}

\FloatBarrier

{
\subsection{Matched-Hardware Accuracy--Latency Comparison}
\label{app:latency_frontier}

Table~\ref{tab:app_efficiency} prices the original default of \(N=16\)
candidates and \(L=96\) Euler steps, and times fitting and generation
on unmatched hardware. At that setting, \TaskGenLoRA is slower than
fitting a LoRA. This reflects the sampling budget rather than the
method. We therefore measure accuracy and per-task latency on all six
image settings, timing every method on the same NVIDIA H200 GPU with
cached backbone features. The gradient baseline is the Support LoRA of
Table~\ref{tab:image_main_results}, fitted by SGD on the same
one-image-per-class support set used by the generator, with learning
rate and number of steps tuned on validation tasks. Unlike the bank's
target LoRAs and the full-gradient references, which are trained on
more data than \TaskGenLoRA sees at deployment, it uses exactly the
support budget of \TaskGenLoRA.

Table~\ref{tab:app_latency_frontier} reports the results. One Euler
step is as accurate as 96 on five of the six settings (within 0.3~pp,
and higher on three). On the sixth, CIFAR-100 EfficientNet-V2-S, four
steps close the gap (94.09\% at 29.5~ms). With one step, generating 16
candidates and selecting by support loss takes 9--13~ms per task,
compared with 12--47~ms for Support LoRA and 553--983~ms for the
original default.
Figure~\ref{fig:app_latency_frontier} shows the full frontier over the
number of Euler steps.

\begin{table}[!htbp]
    \centering
    \caption{%
    \textbf{Accuracy and per-task latency on matched hardware.}
    Mean query accuracy (\%) on the 100 official tasks, with the median
    per-task latency in milliseconds in parentheses. All methods are
    timed on the same NVIDIA H200 GPU with cached backbone features.
    \(N\) is the number of candidates and \(L\) the number of Euler
    steps; generation latency includes support-based selection.
    Support LoRA is fitted by SGD on the same one-image-per-class support
    set used by the generator, with learning rate and steps tuned on
    validation tasks. Frozen is the frozen classifier without an adapter
(no adaptation cost). \(N=16\),
\(L=96\) is the configuration of the main results.}
    \label{tab:app_latency_frontier}
    \small
    \setlength{\tabcolsep}{10pt}
    \renewcommand{\arraystretch}{1.15}
    \resizebox{\textwidth}{!}{%
    \begin{tabular}{llrrrrr}
\toprule
& & & & \multicolumn{3}{c}{\textbf{\TaskGenLoRA}} \\
\cmidrule(lr){5-7}
\textbf{Dataset} & \textbf{Backbone} &
\textbf{Frozen} &
\makecell{\textbf{Support}\\\textbf{LoRA}} &
        \makecell{\(N=16\), \(L=96\)\\\textbf{(original default)}} &
        \(N=16\), \(L=1\) &
        \(N=1\), \(L=1\) \\
        \midrule
        \multirow{3}{*}{CIFAR-100}
         & EfficientNet-V2-S
         & 86.91 & 93.95 (47.0) & 94.28 (597.7) & 92.71 (10.8) & 92.15 (4.0) \\
         & ConvNeXt-V2 Tiny
         & 81.05 & 94.70 (12.2) & 93.43 (567.7) & 93.71 (9.4) & 93.06 (3.8) \\
         & ViT-S/16
         & 81.64 & 95.47 (47.0) & 95.08 (983.1) & 95.25 (12.8) & 94.65 (5.4) \\
        \midrule
        \multirow{3}{*}{Tiny-ImageNet}
         & EfficientNet-V2-S
         & 79.52 & 84.04 (46.1) & 82.21 (600.5) & 82.13 (11.1) & 82.09 (4.0) \\
         & ConvNeXt-V2 Tiny
         & 81.17 & 91.17 (12.3) & 85.15 (571.1) & 84.87 (10.0) & 84.81 (3.9) \\
         & ViT-S/16
         & 80.12 & 94.34 (46.9) & 90.04 (552.7) & 90.32 (8.6) & 86.45 (3.7) \\
        \bottomrule
    \end{tabular}%
    }
\end{table}

\begin{figure}[!htbp]
    \centering
    \includegraphics[width=0.8\textwidth]{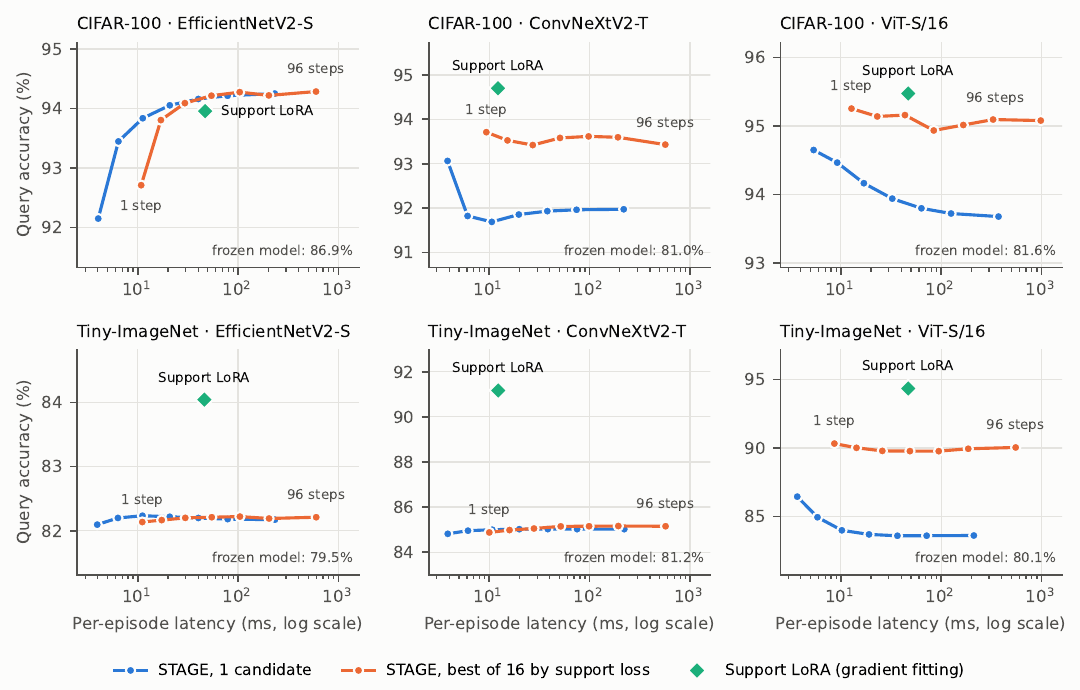}
    \caption{%
    \textbf{Accuracy--latency frontier on matched hardware.}
    Query accuracy versus per-task latency (ms, log scale) on the 100
    official tasks of each dataset--backbone pair. Each curve sweeps the
    number of Euler steps from 1 to 96 for \TaskGenLoRA with one
    candidate (blue) and with 16 candidates selected by support loss
    (orange); selection uses no query labels. The diamond is the Support
    LoRA of Table~\ref{tab:image_main_results}. The
    frozen-classifier accuracy is given in each panel. All methods are
    timed on the same NVIDIA H200 GPU with cached backbone features.}
    \label{fig:app_latency_frontier}
\end{figure}

\newpage
\paragraph{Scope of the efficiency claim.}
With \(N=16\) and \(L=1\), \TaskGenLoRA is 1.2--5.5\(\times\) faster per
task than the gradient fit. It is within 0.3~pp of Support LoRA on two
settings (CIFAR-100 EfficientNet-V2-S for \(L\geq 4\), and CIFAR-100
ViT-S/16 at \(L=1\)) and 1--6~pp less accurate on the other four. In
FLOPs, the generator remains more expensive than the classifier-head
LoRA fit even at \(L=1\), by roughly 15--130\(\times\), down from the
1{,}000--10{,}000\(\times\) implied by Table~\ref{tab:app_efficiency}.
The latency advantage arises because generation is a few large batched
matrix products, whereas the fit is a sequential loop of small steps.
The practical benefit of \TaskGenLoRA is therefore gradient-free,
fixed-cost adaptation with no per-task tuning and a set of candidates
to select from, not higher accuracy or lower total compute than SGD.

\FloatBarrier
}%

\section{Additional Similarity Diagnostics}
\label{app:similarity_details}

The main paper uses effective-update similarity to study task sensitivity and
the relationship between numerical target recovery and functional
performance. Raw LoRA factors are not compared because they are
non-identifiable.

For a generated effective update
\(\Delta W_{\mathrm{gen}}\) and the directly optimized target update
\(\Delta W_{\mathrm{target}}\), cosine similarity is
\begin{equation}
    \operatorname{Cos}
    =
    \frac{
        \left\langle
        \Delta W_{\mathrm{gen}},
        \Delta W_{\mathrm{target}}
        \right\rangle
    }{
        \left\|\Delta W_{\mathrm{gen}}\right\|_2
        \left\|\Delta W_{\mathrm{target}}\right\|_2
    },
    \label{eq:app_similarity_cos}
\end{equation}
and relative \(L_2\) error is
\begin{equation}
    \operatorname{RelL2}
    =
    \frac{
        \left\|
        \Delta W_{\mathrm{gen}}
        -
        \Delta W_{\mathrm{target}}
        \right\|_2
    }{
        \left\|\Delta W_{\mathrm{target}}\right\|_2
    }.
    \label{eq:app_similarity_rell2}
\end{equation}

\subsection{Extended Generated-Adapter Similarity Matrices}
\label{app:extended_similarity}

\begin{figure}[!htbp]
    \centering
    \includegraphics[width=\textwidth]{
        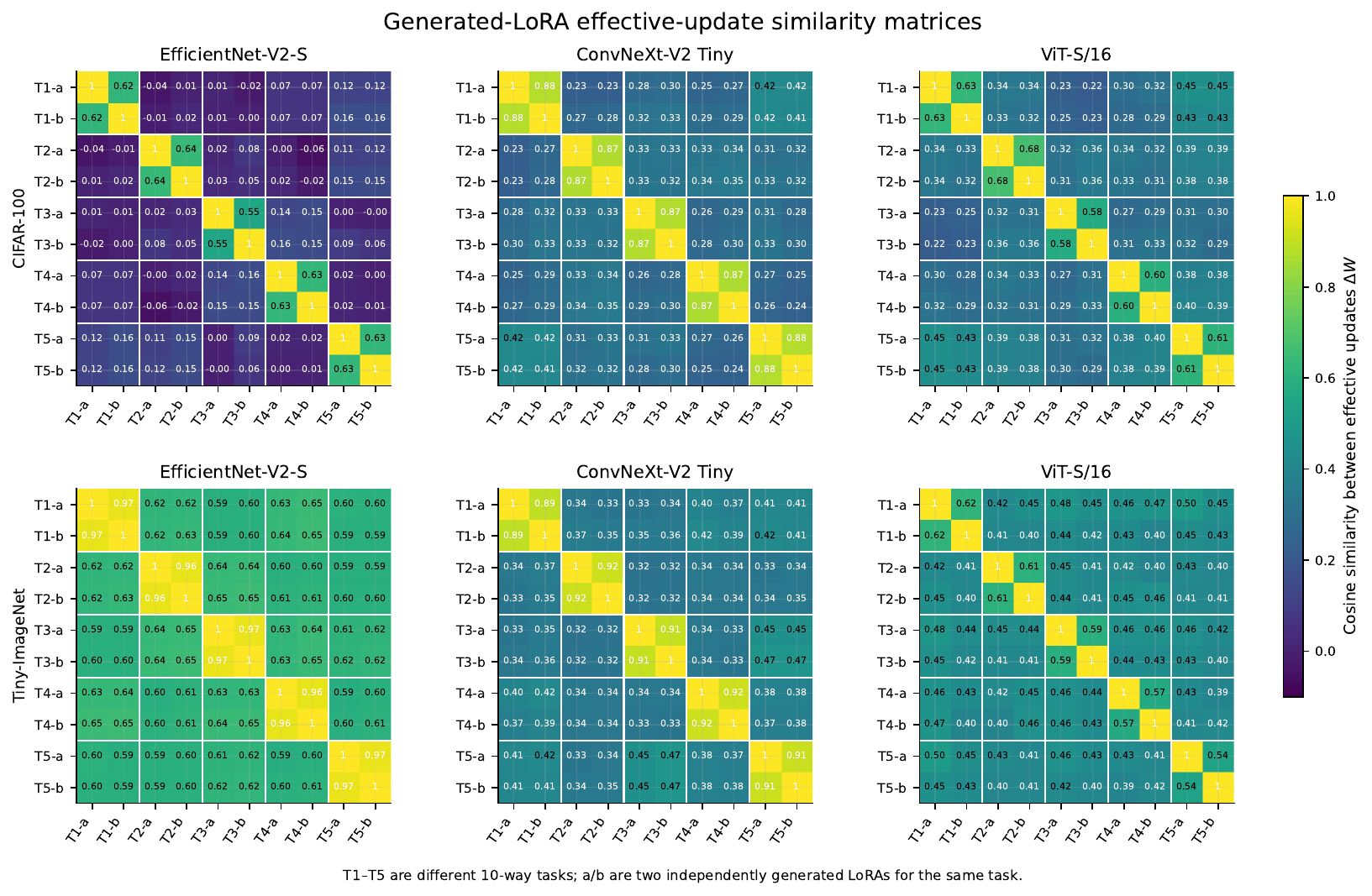
    }
    \caption{
    \textbf{Extended similarity analysis of generated image adapters.}
    Pairwise cosine similarity between effective LoRA updates
    $\Delta W=(\alpha/r)BA$ for five 10-way tasks (T1--T5),
    with two independently generated adapters (a, b) per task.
    Rows correspond to CIFAR-100 and Tiny-ImageNet; columns
    correspond to EfficientNet-V2-S, ConvNeXt-V2 Tiny, and ViT-S/16.
    Off-diagonal entries within each $2\times2$ diagonal block
    compare samples from the same task; entries outside these
    blocks compare different tasks.
    }
    \label{fig:app_image_similarity}
\end{figure}

\begin{figure}[!htbp]
    \centering
    \includegraphics[width=\textwidth]{
        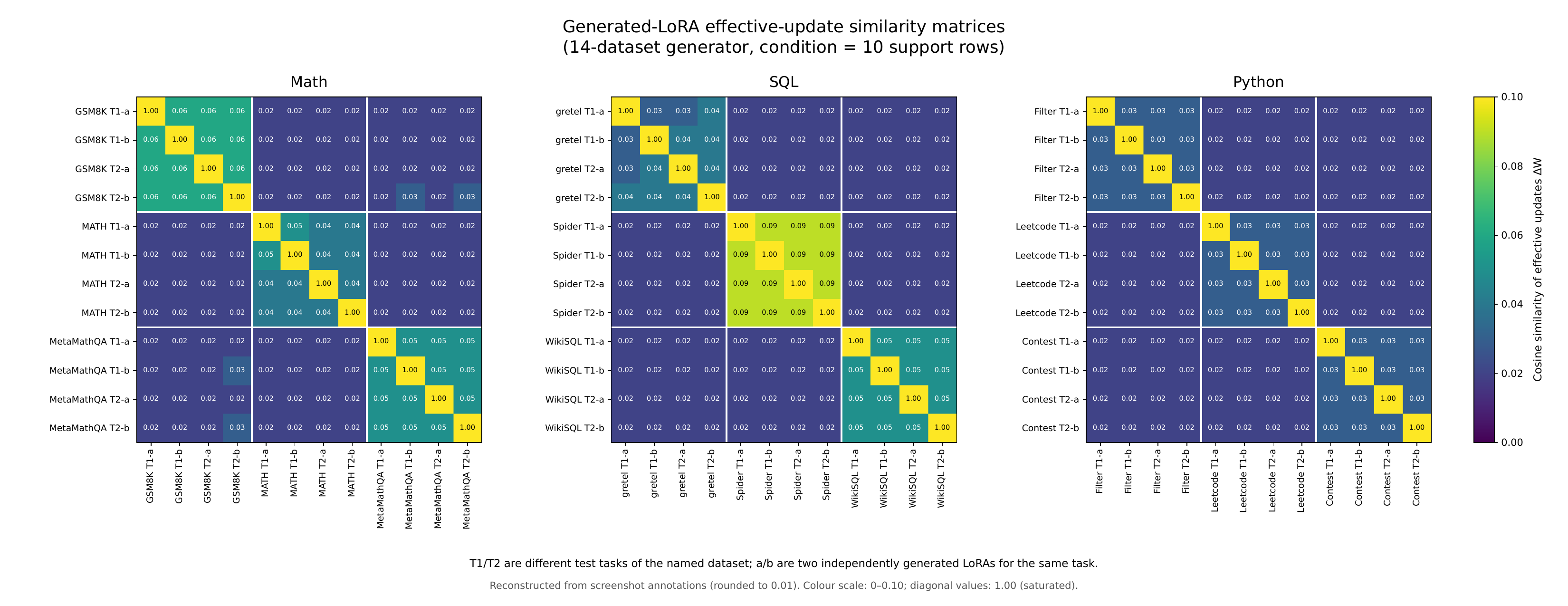
    }
    \caption{
    \textbf{Extended similarity analysis of generated text adapters.}
    Pairwise cosine similarity between effective LoRA updates
    across nine mathematics, SQL, and Python datasets.
    Each dataset contributes two test tasks (T1, T2), each
    conditioned on 10 support examples, with two independently
    generated adapters (a, b) per task.
    White boundaries separate datasets. Within each dataset
    block, entries compare both same-task and different-task
    samples. The color scale spans $0$--$0.1$ to reveal
    off-diagonal variation; diagonal self-similarities equal $1$.
    }
    \label{fig:app_text_similarity}
\end{figure}

Figures~\ref{fig:app_image_similarity}
and~\ref{fig:app_text_similarity} extend the generated-adapter
comparisons in the main paper. The image matrices show greater
similarity between independent samples from the same task than
between different tasks. The text matrices exhibit clearer
dataset-level structure, while differences between tasks within
the same dataset are less pronounced.

\FloatBarrier

\subsection{Five-Task Diagnostic}

The compact diagnostic uses five tasks and two independently generated LoRAs
per task. Same-task cosine averages the five within-task pairs, whereas
different-task cosine compares generated adapters conditioned on different
tasks.

\begin{table}[!htbp]
\centering
\caption{
Effective-update similarity in the five-task diagnostic. Higher cosine is
better, while lower relative \(L_2\) indicates closer agreement with the
directly optimized target.
}
\label{tab:app_lora_similarity_5task}

\small
\setlength{\tabcolsep}{5pt}
\renewcommand{\arraystretch}{1.13}

\begin{adjustbox}{max width=\textwidth}
\begin{tabular}{lcccc}
\toprule

\textbf{Dataset / Backbone} &
\makecell[c]{\textbf{Target}\\\textbf{cosine} \(\uparrow\)} &
\makecell[c]{\textbf{Relative}\\\(\mathbf{L_2}\) \(\downarrow\)} &
\makecell[c]{\textbf{Same-task}\\\textbf{cosine} \(\uparrow\)} &
\makecell[c]{\textbf{Different-task}\\\textbf{cosine}} \\
\midrule

CIFAR-100 / ViT-S/16
& 0.594 & 0.896 & 0.617 & 0.334 \\

CIFAR-100 / EfficientNet-V2-S
& 0.565 & 0.967 & 0.613 & 0.057 \\

CIFAR-100 / ConvNeXt-V2 Tiny
& 0.866 & 0.520 & 0.872 & 0.308 \\

\midrule

Tiny-ImageNet / ViT-S/16
& 0.585 & 0.904 & 0.585 & 0.433 \\

Tiny-ImageNet / EfficientNet-V2-S
& \cellcolor{hlight_values}\textbf{0.962}
& \cellcolor{hlight_values}\textbf{0.276}
& 0.965
& 0.615 \\

Tiny-ImageNet / ConvNeXt-V2 Tiny
& 0.897 & 0.459 & 0.908 & 0.367 \\

\bottomrule
\end{tabular}
\end{adjustbox}
\end{table}

Across all six model--dataset pairs, same-task cosine exceeds different-task
cosine. This supports the interpretation that independently generated
adapters respond to the conditioning task rather than collapsing to a single
task-independent update.

\subsection{Paired 100-Task Similarity--Accuracy Evaluation}
\label{tab:paired_100-Task_Similarity}

For every model and protocol, we evaluate 100 tasks with 16 independently
generated adapters per task. Each generated adapter is paired with the
directly optimized target for the same task and evaluated on the same query
examples, yielding
\[
    100\times16=1{,}600
\]
paired comparisons per model and protocol.

\begin{table}[!htbp]
\centering
\caption{
Paired generated-to-target evaluation over 100 tasks per setting. Each task
has 16 generated candidates, each compared with the LoRA fitted on the same
task (target cosine $\uparrow$, relative $L_2$ $\downarrow$), giving 1,600
generated-to-target comparisons per model and setting. Query performance is
the mean 10-way query accuracy (\%) over the 100 tasks. Mean gain is
Generated mean minus Frozen. Novel tasks use ten-class combinations absent
from the 100K target bank.
}
\label{tab:app_lora_similarity_100task}
\small
\setlength{\tabcolsep}{4pt}
\renewcommand{\arraystretch}{1.1}
\begin{adjustbox}{max width=\textwidth}
\begin{tabular}{lll rr rrrrrr}
\toprule
& & & \multicolumn{2}{c}{\textbf{LoRA similarity}} & \multicolumn{6}{c}{\textbf{Query performance}} \\
\cmidrule(lr){4-5} \cmidrule(lr){6-11}
\textbf{Dataset} & \textbf{Backbone} & \textbf{Evaluation} &
\makecell{\textbf{Target}\\\textbf{cosine} $\uparrow$} &
\makecell{\textbf{Relative}\\$L_2$ $\downarrow$} &
\textbf{Frozen} &
\makecell{\textbf{Generated}\\\textbf{mean}} &
\makecell{\textbf{Mean}\\\textbf{gain}} &
\makecell{\textbf{Support-}\\\textbf{selected}} &
\makecell{\textbf{Best}\\\textbf{of 16}} &
\makecell{\textbf{Direct}\\\textbf{target}} \\
\midrule
\multirow{6}{*}{CIFAR-100}
& \multirow{2}{*}{ViT-S/16}
  & Random & 0.577 & 0.910 & 82.01 & 94.16 & +12.15 & 95.40 & 96.94 & 96.81 \\
& & Novel  & 0.574 & 0.914 & 81.66 & 93.71 & +12.05 & 94.96 & 96.59 & 96.43 \\
\cmidrule(lr){2-11}
& \multirow{2}{*}{EfficientNet-V2-S}
  & Random & 0.498 & 1.004 & 88.14 & 94.66 & +6.52  & 94.86 & 96.02 & 95.85 \\
& & Novel  & 0.504 & 0.982 & 87.63 & 94.47 & +6.84  & 94.60 & 95.76 & 95.72 \\
\cmidrule(lr){2-11}
& \multirow{2}{*}{ConvNeXt-V2 Tiny}
  & Random & 0.851 & 0.548 & 82.35 & 92.41 & +10.06 & 94.30 & 96.16 & 96.13 \\
& & Novel  & 0.847 & 0.557 & 81.87 & 91.83 & +9.96  & 93.31 & 95.73 & 95.90 \\
\midrule
\multirow{6}{*}{Tiny-ImageNet}
& \multirow{2}{*}{ViT-S/16}
  & Random & 0.595 & 0.894 & 80.36 & 84.61 & +4.25  & 89.93 & 92.28 & 95.65 \\
& & Novel  & 0.599 & 0.887 & 80.69 & 84.91 & +4.22  & 90.37 & 92.36 & 95.78 \\
\cmidrule(lr){2-11}
& \multirow{2}{*}{EfficientNet-V2-S}
  & Random & 0.457 & 1.443 & 79.29 & 82.05 & +2.76  & 82.07 & 83.06 & 83.06 \\
& & Novel  & 0.450 & 1.465 & 79.50 & 82.45 & +2.95  & 82.49 & 83.43 & 83.08 \\
\cmidrule(lr){2-11}
& \multirow{2}{*}{ConvNeXt-V2 Tiny}
  & Random & 0.646 & 0.870 & 81.45 & 85.01 & +3.56  & 85.06 & 85.50 & 86.25 \\
& & Novel  & 0.646 & 0.870 & 81.70 & 85.28 & +3.58  & 85.42 & 85.83 & 86.45 \\
\bottomrule
\end{tabular}
\end{adjustbox}
\end{table}

The paired analysis shows that numerical target recovery and functional
recovery are related but are not equivalent. For example, CIFAR-100
ViT-S/16 achieves only moderate generated-to-target cosine similarity
(\(0.577\) for random tasks and \(0.574\) for novel tasks) while producing
the largest mean accuracy gains, \(12.15\) and \(12.05\) percentage points,
respectively. We therefore treat similarity to a particular supervised target
as a diagnostic rather than as the definition of successful adapter
generation.

\begin{table}[!htbp]
\centering
\caption{
Paired generated-to-target evaluation over 200 test tasks per dataset. Each task has $N$
generated candidates, each compared with the LoRA fitted on the same task (target cosine
$\uparrow$, relative $L_2$ $\downarrow$ in $\Delta W$ space). Query performance is the mean
over the 200 tasks' query rows (accuracy in \%; BLEU-4 for CommonGen; execution accuracy for
SQL; pass rate for Python). Mean gain is Generated mean minus Frozen.
All query-performance columns use the final decoding budgets and agree with the
main text-generation results. GSM8K and MATH targets are trained by RFT (Appendix~\ref{app:target_details}).
}
\label{tab:app_paired_generated_target}
\small
\setlength{\tabcolsep}{4pt}
\renewcommand{\arraystretch}{1.1}
\begin{adjustbox}{max width=\textwidth}
\begin{tabular}{llr rr rrrrrr}
\toprule
& & & \multicolumn{2}{c}{\textbf{LoRA similarity}} & \multicolumn{6}{c}{\textbf{Query performance}} \\
\cmidrule(lr){4-5} \cmidrule(lr){6-11}
\textbf{Domain} & \textbf{Dataset} & $N$ &
\makecell{\textbf{Target}\\\textbf{cosine} $\uparrow$} &
\makecell{\textbf{Relative}\\$L_2$ $\downarrow$} &
\textbf{Frozen} &
\makecell{\textbf{Generated}\\\textbf{mean}} &
\makecell{\textbf{Mean}\\\textbf{gain}} &
\makecell{\textbf{Support-}\\\textbf{selected}} &
\makecell{\textbf{Best}\\\textbf{of $N$}} &
\makecell{\textbf{Direct}\\\textbf{target}} \\
\midrule
\multirow{5}{*}{Commonsense}
& ART       & 16 & 0.052 & 1.486 & 68.71 & 71.48 & +2.77  & 71.61 & 74.17 & 69.27 \\
& PIQA      & 16 & 0.058 & 1.537 & 70.05 & 74.98 & +4.93  & 75.14 & 77.67 & 72.42 \\
& ECQA      & 16 & 0.016 & 1.593 & 65.82 & 68.59 & +2.77  & 68.67 & 71.35 & 65.55 \\
& e-SNLI    & 16 & 0.068 & 1.351 & 56.16 & 87.82 & +31.66 & 87.84 & 89.98 & 84.66 \\
& CommonGen & 16 & 0.032 & 1.353 & 15.23 & 22.96 & +7.73  & 23.91 & 26.09 & 30.85 \\
\midrule
\multirow{3}{*}{Math}
 & GSM8K      & 16 & 0.002 & 1.826 & 76.47 & 76.57 & +0.10 & 76.86 & 80.44 & 76.70 \\
 & MATH       & 16 & 0.003 & 1.772 & 62.17 & 65.15 & +2.98 & 65.61 & 68.99 & 65.81 \\
& MetaMathQA & 6 & 0.052 & 1.473 & 79.17 & 80.20 & +1.03    & 80.34 & 84.00 & 75.19 \\
\midrule
\multirow{3}{*}{SQL}
& gretel  & 16 & 0.041 & 1.516 & 54.10 & 58.70 & +4.60  & 59.02 & 62.49 & 55.33 \\
& Spider  & 16 & 0.082 & 1.503 & 38.73 & 46.16 & +7.43  & 46.84 & 52.01 & 44.61 \\
& WikiSQL & 16 & 0.065 & 1.575 & 53.25 & 74.91 & +21.66 & 75.16 & 77.82 & 72.85 \\
\midrule
\multirow{3}{*}{Python}
& KodCode-Filter   & 6 & 0.030 & 1.456 & 22.22 & 27.23 & +5.01  & 27.34 & 30.36 & 24.52 \\
& KodCode-Leetcode & 6 & 0.032 & 1.455 & 16.31 & 16.94 & +0.63  & 17.02 & 20.16 & 14.53 \\
& KodCode-Contest  & 6 & 0.033 & 1.485 & 25.50 & 38.83 & +13.33 & 38.96 & 42.03 & 34.37 \\
\bottomrule
\end{tabular}
\end{adjustbox}
\end{table}

\clearpage
{\section{Additional Controls}
\label{app:additional_controls}}

{\subsection{Few-Step Text Sampling}
\label{app:text_fewstep}}

The text results use 96 Euler steps. We rerun the 14-dataset generator
on the five commonsense datasets with 1, 2, 4, 8 and 16 Euler steps, on the
same 250 test tasks (50 per dataset), query questions and decoding as the
controls of Appendix~\ref{app:text_support_controls}, with 6 candidates per
task. Table~\ref{tab:app_text_fewstep} reports the mean over candidates,
which is the expected accuracy of a single adapter without selection, and
the support-selected accuracy. One Euler step is as accurate as 96 (64.83
against 64.19 for a single adapter, 64.86 against 64.35 with selection).
A LoRA fitted by gradient descent on the same 10 support questions reaches
57.74, 57.03 and 57.53 after 10, 30 and 100 steps. Times are per adapter,
one at a time, on the GPU of
Table~\ref{tab:app_efficiency_text_measured}.

\begin{table}[htbp]
\centering
\caption{
Few-step text sampling on the five commonsense datasets (250 tasks, 50 per
dataset; accuracy in \%, BLEU-4 for CommonGen; Macro is the average of the
five). \TaskGenLoRA cells give single adapter / support-selected over 6
candidates; the single-adapter value is the mean over candidates. Seconds
per adapter are measured on one NVIDIA RTX PRO 6000 (Blackwell) GPU, one
adapter at a time, on 40 commonsense tasks. The frozen row is from the
96-step run; across the few-step runs the frozen macro average is 54.78 to
54.97. Target LoRA and Dataset LoRA are the rows of
Table~\ref{tab:app_text_controls_commonsense} and were not timed under this
protocol: a refit with the target recipe takes 3.4\,s per LoRA with eight
trained together, and the Dataset LoRA takes 20.8\,s (500 steps on 2,000
examples, five trained together) and is fitted once per dataset.
}
\label{tab:app_text_fewstep}
\small
\setlength{\tabcolsep}{4pt}
\renewcommand{\arraystretch}{1.15}
\begin{adjustbox}{max width=\textwidth}
\begin{tabular}{lccccccc}
\toprule
\textbf{Method} & \textbf{ART} & \textbf{PIQA} & \textbf{ECQA} & \textbf{e-SNLI} & \textbf{CommonGen} & \textbf{Macro} & \textbf{Seconds per adapter} \\
\midrule
Frozen & 67.64 & 70.08 & 65.52 & 55.76 & 15.34 & 54.87 & -- \\
\midrule
\TaskGenLoRA, 1 Euler step & 71.08 / 71.20 & 73.88 / 73.84 & 67.83 / 67.86 & 88.15 / 88.06 & 23.20 / 23.35 & 64.83 / 64.86 & 0.07 \\
\TaskGenLoRA, 2 steps & 71.04 / 70.92 & 73.97 / 73.98 & 67.93 / 67.96 & 88.17 / 88.12 & 21.43 / 21.81 & 64.51 / 64.56 & 0.10 \\
\TaskGenLoRA, 4 steps & 70.88 / 70.70 & 73.88 / 73.86 & 68.12 / 68.22 & 87.99 / 87.92 & 20.74 / 20.93 & 64.32 / 64.33 & 0.18 \\
\TaskGenLoRA, 8 steps & 70.83 / 70.52 & 73.89 / 73.96 & 68.10 / 68.10 & 88.00 / 87.86 & 20.56 / 20.77 & 64.28 / 64.24 & 0.34 \\
\TaskGenLoRA, 16 steps & 70.78 / 70.50 & 73.98 / 73.80 & 68.18 / 68.20 & 87.98 / 88.00 & 20.35 / 20.98 & 64.25 / 64.30 & 0.67 \\
\TaskGenLoRA, 96 steps & 70.70 / 70.62 & 73.72 / 73.68 & 68.38 / 68.26 & 88.08 / 88.48 & 20.06 / 20.69 & 64.19 / 64.35 & 3.92 \\
\midrule
Support LoRA, 10 steps & 62.58 & 68.44 & 59.68 & 75.26 & 22.73 & 57.74 & 0.63 \\
Support LoRA, 30 steps & 63.46 & 68.36 & 60.94 & 75.10 & 17.29 & 57.03 & 1.76 \\
Support LoRA, 100 steps & 63.58 & 68.66 & 61.26 & 76.10 & 18.05 & 57.53 & 5.32 \\
Target LoRA (100 task questions) & 68.74 & 72.36 & 66.72 & 85.08 & 23.91 & 63.36 & -- \\
Dataset LoRA (2,000 training examples) & 72.84 & 74.70 & 66.54 & 82.50 & 23.36 & 63.99 & -- \\
\bottomrule
\end{tabular}
\end{adjustbox}
\end{table}

{\subsection{Further Held-Out Text Datasets}
\label{app:unseen_text_more}}

The held-out datasets of Appendix~\ref{app:unseen_text_datasets} are
all multiple choice. We add three held-out datasets in the other formats,
again without retraining: math word problems
(ASDiv~\citep{miao2020asdiv} and SVAMP~\citep{patel2021svamp}), Python
(MBPP~\citep{austin2021mbpp}) and SQL (BIRD~\citep{li2023bird}, scored by
execution accuracy on its SQLite databases
and restricted to the 44 databases of at most 27\,MB, 5{,}089 questions).
The protocol is that of Table~\ref{tab:app_unseen_text_datasets}: 50 tasks
per dataset (100 for math, over ASDiv and SVAMP), 10 support and 100 query
questions per task, and 6 generated adapters per task.
Table~\ref{tab:app_unseen_text_more} reports the results.

\TaskGenLoRA is above the LoRA fitted on the same 10 support questions
on all three datasets and at every number of fitting steps (88.00 against
60.10, 43.74 against 33.68 and 17.54 against 8.56 for the best fit), and
every fitted LoRA is below the frozen model. Against the frozen model,
transfer is not uniform: \TaskGenLoRA gains 3.8 points on MBPP, is unchanged
on math and loses 7.1 points on BIRD.

\begin{table}[htbp]
\centering
\caption{
Three further datasets not seen in generator training (accuracy in \%;
pass rate for MBPP; execution accuracy for BIRD). 50 tasks per dataset
(100 for math), 10 support and 100 query questions, 6 generated adapters
per task. Support LoRA is fitted by gradient descent on the 10 support
questions.
}
\label{tab:app_unseen_text_more}
\small
\setlength{\tabcolsep}{6pt}
\renewcommand{\arraystretch}{1.15}
\begin{adjustbox}{max width=\textwidth}
\begin{tabular}{lccc}
\toprule
\textbf{Method} & \textbf{Math (ASDiv + SVAMP)} & \textbf{Python (MBPP)} & \textbf{SQL (BIRD)} \\
\midrule
Frozen Qwen3-1.7B & 88.06 & 39.94 & 24.66 \\
\TaskGenLoRA, support-selected & 88.00 & 43.74 & 17.54 \\
Support LoRA, 10 steps & 60.10 & 33.68 & 7.76 \\
Support LoRA, 30 steps & 59.50 & 22.80 & 8.04 \\
Support LoRA, 100 steps & 59.76 & 22.92 & 8.56 \\
\bottomrule
\end{tabular}
\end{adjustbox}
\end{table}

{\subsection{Frozen Classifier as an Additional Candidate}
\label{app:frozen_candidate}}

Appendix~\ref{app:heldout_classes} shows that generated adapters can
fall below the frozen classifier on classes outside the bank. We test
whether support-based selection can detect this. For each task we compute
the support loss of the frozen classifier on the same support images and
add it as a 17th candidate; the candidate with the lowest support loss is
selected as before. This needs no training and no query labels.
Table~\ref{tab:app_frozen_candidate_seen180} reports the Tiny-ImageNet
seen-180 setting of Table~\ref{tab:app_heldout_classes}, and
Table~\ref{tab:app_frozen_candidate_official} the six main settings.

On the held-out classes the frozen candidate restores the accuracy of
the frozen classifier (ViT-S/16: 52.45 to 77.69) and is chosen in 99--100\%
of the ViT-S/16 and ConvNeXt-V2 Tiny tasks. It never exceeds the frozen
classifier there, so it is a safeguard and not transfer to new classes. On
seen classes and on the official tasks it costs at most 0.6~pp
(EfficientNet-V2-S on Tiny-ImageNet, where the gain of \TaskGenLoRA is
smallest and the selection is noisy) and changes nothing in the other
settings. The main results are reported without it.

\begin{table}[htbp]
\centering
\caption{
Frozen classifier as an additional candidate on the Tiny-ImageNet seen-180
bank (100 ten-way tasks each from the 20 held-out and the 180 seen classes;
support-selected accuracy in \%). Frozen chosen is the share of tasks in
which the frozen classifier has the lowest support loss.
}
\label{tab:app_frozen_candidate_seen180}
\small
\setlength{\tabcolsep}{6pt}
\renewcommand{\arraystretch}{1.15}
\begin{adjustbox}{max width=\textwidth}
\begin{tabular}{llcccc}
\toprule
\textbf{Backbone} & \textbf{Classes} & \textbf{Frozen} & \textbf{\TaskGenLoRA (16)} & \textbf{+ frozen candidate (17)} & \textbf{Frozen chosen} \\
\midrule
ViT-S/16 & held-out & 77.69 & 52.45 & 77.69 & 100\% \\
ViT-S/16 & seen & 79.71 & 91.47 & 91.47 & 0\% \\
ConvNeXt-V2 Tiny & held-out & 76.84 & 76.54 & 76.84 & 99\% \\
ConvNeXt-V2 Tiny & seen & 81.95 & 85.47 & 85.45 & 1\% \\
EfficientNet-V2-S & held-out & 75.82 & 75.52 & 75.72 & 60\% \\
EfficientNet-V2-S & seen & 79.69 & 82.63 & 82.08 & 24\% \\
\bottomrule
\end{tabular}
\end{adjustbox}
\end{table}

\begin{table}[htbp]
\centering
\caption{
Frozen classifier as an additional candidate on the six main settings
(support-selected accuracy in \%; official / random tasks).
}
\label{tab:app_frozen_candidate_official}
\small
\setlength{\tabcolsep}{6pt}
\renewcommand{\arraystretch}{1.15}
\begin{adjustbox}{max width=\textwidth}
\begin{tabular}{llcccc}
\toprule
\textbf{Dataset} & \textbf{Backbone} & \textbf{Frozen} & \textbf{\TaskGenLoRA (16)} & \textbf{+ frozen candidate (17)} & \textbf{Frozen chosen} \\
\midrule
\multirow{3}{*}{CIFAR-100}
& EfficientNet-V2-S & 86.91 / 87.61 & 94.28 / 94.54 & 94.28 / 94.54 & 0\% / 0\% \\
& ConvNeXt-V2 Tiny & 81.05 / 81.36 & 93.43 / 94.07 & 93.43 / 94.07 & 0\% / 0\% \\
& ViT-S/16 & 81.64 / 81.71 & 95.08 / 95.15 & 95.08 / 95.15 & 0\% / 0\% \\
\midrule
\multirow{3}{*}{Tiny-ImageNet}
& EfficientNet-V2-S & 79.52 / 79.29 & 82.21 / 82.86 & 81.58 / 82.86 & 28\% / 0\% \\
& ConvNeXt-V2 Tiny & 81.17 / 81.47 & 85.15 / 85.07 & 85.15 / 85.07 & 0\% / 0\% \\
& ViT-S/16 & 80.12 / 79.39 & 90.04 / 89.99 & 90.04 / 89.99 & 0\% / 0\% \\
\bottomrule
\end{tabular}
\end{adjustbox}
\end{table}

{\subsection{Leave-One-Dataset-Out Text Generalization}
\label{app:text_lodo}}

The held-out datasets of Appendices~\ref{app:unseen_text_datasets}
and~\ref{app:unseen_text_more} are evaluated with the 14-dataset generator.
As a stricter test, we hold out one of six training datasets at a time
(CommonGen, MATH, ART, e-SNLI, GSM8K and MetaMathQA). For each held-out
dataset, a generator is trained on the adapters of the other five datasets
(10K adapters each), so that it never sees a task from the held-out dataset,
and is evaluated on the 200 test tasks of that dataset with 10 support
examples and 16 generated adapters per task.
Table~\ref{tab:app_text_lodo} reports the results.

Averaged over the six datasets, the support-selected adapter is 5.0
points above the frozen model (64.67 against 59.65). The gain is
concentrated on e-SNLI (+20.9) and CommonGen (+8.2), where it closes 73\%
and 52\% of the gap to a target LoRA fitted on the held-out dataset. On the
other four datasets \TaskGenLoRA is within 0.7 points of the frozen model
(largest decrease 0.07 on ART).
Three observations explain the datasets on which support-selected
accuracy does not improve.
\begin{itemize}
\item \emph{Small headroom.} On ART, GSM8K and MetaMathQA, even a LoRA
fitted on 100 examples of the held-out task gains at most 0.6 points over
the frozen model (ART: 69.27 against 68.71), compared with 28.5 on e-SNLI
and 15.6 on CommonGen. A LoRA fitted on the task itself adds little on
these datasets, and on ART \TaskGenLoRA is 0.07 points below the frozen
model.
\item \emph{Dataset-specific adaptation.} On MATH a fitted LoRA gains
3.6 points. \TaskGenLoRA recovers this when MATH is in training (+3.4,
Table~\ref{tab:text_main_results}) but not when it is held out, which
suggests that the adaptation MATH needs is not provided by the other five
datasets.
\item \emph{Selection.} Support-based selection ranks the 16
candidates with 10 support examples, and it helps when the candidates
differ: on e-SNLI and CommonGen it adds 4.7 and 3.3 points over their
mean. On ART the candidates are close (mean 68.68, best-of-16 70.80), and
10 support examples cannot separate them.
\end{itemize}

\begin{table}[htbp]
\centering
\caption{
Leave-one-dataset-out evaluation of the text generator (accuracy in \%,
BLEU-4 for CommonGen; 200 test tasks per held-out dataset, 10 support
examples and 16 generated adapters per task). Each row uses a generator
trained on the other five datasets only. Best-of-16 uses query labels and
is a diagnostic. Target LoRA is fitted by gradient descent on the tasks of
the held-out dataset and is a reference.
}
\label{tab:app_text_lodo}
\small
\setlength{\tabcolsep}{6pt}
\renewcommand{\arraystretch}{1.15}
\begin{adjustbox}{max width=\textwidth}
\begin{tabular}{lccccc}
\toprule
\textbf{Held-out dataset} & \textbf{Frozen} & \textbf{Generated mean} & \textbf{Support-selected} & \textbf{Best-of-16} & \textbf{Target LoRA} \\
\midrule
CommonGen & 15.23 & 20.13 & 23.43 & 25.11 & 30.85 \\
MATH & 62.17 & 62.14 & 62.26 & 65.86 & 65.81 \\
ART & 68.71 & 68.68 & 68.64 & 70.80 & 69.27 \\
e-SNLI & 56.16 & 72.30 & 77.03 & 81.79 & 84.66 \\
GSM8K & 76.47 & 77.03 & 77.14 & 80.67 & 76.70 \\
MetaMathQA & 79.17 & 79.53 & 79.54 & 82.44 & 75.19 \\
\midrule
Average & 59.65 & 63.30 & 64.67 & 67.78 & 67.08 \\
\bottomrule
\end{tabular}
\end{adjustbox}
\end{table}

\end{document}

%% file: math_commands.tex
\usepackage{amsmath,amsfonts,bm}

\def\eqref#1{equation~\ref{#1}}
\def\1{\bm{1}}

\DeclareMathAlphabet{\mathsfit}{\encodingdefault}{\sfdefault}{m}{sl}
\SetMathAlphabet{\mathsfit}{bold}{\encodingdefault}{\sfdefault}{bx}{n}

%% file: iclr2027_conference.bib
@article{peebles2022learning,
  title   = {Learning to Learn with Generative Models of Neural Network Checkpoints},
  author  = {Peebles, William and Radosavovic, Ilija and Brooks, Tim and
             Efros, Alexei A. and Malik, Jitendra},
  journal = {arXiv preprint arXiv:2209.12892},
  year    = {2022}
}

@inproceedings{schurholt2022hyperrepresentations,
  title     = {Hyper-Representations as Generative Models:
               Sampling Unseen Neural Network Weights},
  author    = {Sch{\"u}rholt, Konstantin and Knyazev, Boris and
               Gir{\'o}-i-Nieto, Xavier and Borth, Damian},
  booktitle = {Advances in Neural Information Processing Systems},
  volume    = {35},
  pages     = {27906--27920},
  year      = {2022}
}

@article{wang2024neural,
  url = {https://arxiv.org/abs/2402.13144},
  title   = {Neural Network Diffusion},
  author  = {Wang, Kai and Tang, Dongwen and Zeng, Boya and Yin, Yida and
             Xu, Zhaopan and Zhou, Yukun and Zang, Zelin and Darrell, Trevor and
             Liu, Zhuang and You, Yang},
  journal = {arXiv preprint arXiv:2402.13144},
  year    = {2024}
}

@inproceedings{soro2025diffusion,
  title     = {Diffusion-Based Neural Network Weights Generation},
  author    = {Soro, Bedionita and Andreis, Bruno and Lee, Hayeon
               and Jeong, Wonyong and Chong, Song and Hutter, Frank
               and Hwang, Sung Ju},
  booktitle = {International Conference on Learning Representations},
  year      = {2025}
}

@inproceedings{wang2025rpg,
  url = {https://arxiv.org/abs/2501.11587},
  title     = {Scaling Up Parameter Generation:
               A Recurrent Diffusion Approach},
  author    = {Wang, Kai and Tang, Dongwen and Zhao, Wangbo
               and Sch{\"u}rholt, Konstantin and Wang, Zhangyang
               and You, Yang},
  booktitle = {Advances in Neural Information Processing Systems},
  volume    = {38},
  year      = {2025}
}

@inproceedings{gupta2026deepweightflow,
  url = {https://arxiv.org/abs/2601.05052},
  title     = {DeepWeightFlow: Re-Basined Flow Matching for
               Generating Neural Network Weights},
  author    = {Gupta, Saumya and Biggs, Scott and Laber, Moritz and
               Shafi, Zohair and Walters, Robin and Paul, Ayan},
  booktitle = {International Conference on Learning Representations (ICLR)},
  year      = {2026}
}

@inproceedings{hu2022lora,
  title     = {{LoRA}: Low-Rank Adaptation of Large Language Models},
  author    = {Hu, Edward J. and Shen, Yelong and Wallis, Phillip and
               Allen-Zhu, Zeyuan and Li, Yuanzhi and Wang, Shean and
               Wang, Lu and Chen, Weizhu},
  booktitle = {International Conference on Learning Representations (ICLR)},
  year      = {2022}
}

@article{jin2024conditional,
  title   = {Conditional {LoRA} Parameter Generation},
  author  = {Jin, Xiaolong and Wang, Kai and Tang, Dongwen and
             Zhao, Wangbo and Zhou, Yukun and Tang, Junshu and You, Yang},
  journal = {arXiv preprint arXiv:2408.01415},
  year    = {2024}
}

@article{wu2024difflora,
  title   = {{DiffLoRA}: Generating Personalized Low-Rank Adaptation
             Weights with Diffusion Models},
  author  = {Wu, Yujia and Shi, Yiming and Wei, Jiwei and
             Sun, Chengwei and Yang, Yang and Shen, Heng Tao},
  journal = {arXiv preprint arXiv:2408.06740},
  year    = {2024}
}

@inproceedings{shao2025icmlora,
  title     = {In-Context Meta {LoRA} Generation},
  author    = {Shao, Yihua and Yan, Minxi and Liu, Yang and Chen, Siyu
               and Chen, Wenjie and Long, Xinwei and Yan, Ziyang and Li, Lei
               and Zhang, Chenyu and Sebe, Nicu and Tang, Hao and Wang, Yan
               and Zhao, Hao and Wang, Mengzhu and Guo, Jingcai},
  booktitle = {Proceedings of the Thirty-Fourth International Joint
               Conference on Artificial Intelligence},
  pages     = {6138--6146},
  doi       = {10.24963/ijcai.2025/683},
  year      = {2025}
}

@article{liang2025dnd,
  url = {https://arxiv.org/abs/2506.16406},
  title   = {Drag-and-Drop {LLMs}: Zero-Shot Prompt-to-Weights},
  author  = {Liang, Zhiyuan and Tang, Dongwen and Zhou, Yuhao and
             Zhao, Xuanlei and Shi, Mingjia and Zhao, Wangbo and
             Li, Zekai and Wang, Peihao and Sch{\"u}rholt, Konstantin and
             Borth, Damian and Bronstein, Michael M. and You, Yang and
             Wang, Zhangyang and Wang, Kai},
  journal = {arXiv preprint arXiv:2506.16406},
  year    = {2025}
}

@inproceedings{huang2026loragen,
  url = {https://iclr.cc/virtual/2026/poster/10007535},
  title     = {{LoRAGen}: Structure-Aware Weight Space Learning
               for {LoRA} Generation},
  author    = {Huang, Hao and Ding, Jingtao and Liao, Mengqi
               and Wang, Xin and Ban, Jinyang and Yuan, Yuan
               and Wan, Huaiyu and Li, Yong},
  booktitle = {International Conference on Learning Representations},
  year      = {2026}
}

@article{zeng2025memorization,
  url = {https://arxiv.org/abs/2506.07998},
  title   = {Generative Modeling of Weights:
             Generalization or Memorization?},
  author  = {Zeng, Boya and Yin, Yida and Xu, Zhiqiu and Liu, Zhuang},
  journal = {arXiv preprint arXiv:2506.07998},
  year    = {2025}
}

@inproceedings{ainsworth2023git,
  title     = {Git Re-Basin: Merging Models Modulo Permutation Symmetries},
  author    = {Ainsworth, Samuel K. and Hayase, Jonathan
               and Srinivasa, Siddhartha S.},
  booktitle = {International Conference on Learning Representations},
  year      = {2023}
}

@inproceedings{lipman2023flow,
  title     = {Flow Matching for Generative Modeling},
  author    = {Lipman, Yaron and Chen, Ricky T. Q.
               and Ben-Hamu, Heli and Nickel, Maximilian and Le, Matt},
  booktitle = {International Conference on Learning Representations},
  year      = {2023}
}

@inproceedings{liu2023flowstraight,
  title     = {Flow Straight and Fast:
               Learning to Generate and Transfer Data with Rectified Flow},
  author    = {Liu, Xingchao and Gong, Chengyue and Liu, Qiang},
  booktitle = {International Conference on Learning Representations},
  year      = {2023}
}

@techreport{krizhevsky2009learning,
  title       = {Learning Multiple Layers of Features from Tiny Images},
  author      = {Krizhevsky, Alex},
  institution = {University of Toronto},
  year        = {2009}
}

@misc{le2015tinyimagenet,
  title        = {Tiny ImageNet Visual Recognition Challenge},
  author       = {Le, Ya and Yang, Xuan},
  year         = {2015},
  howpublished = {CS231N Course Project, Stanford University}
}

@inproceedings{dosovitskiy2021image,
  title     = {An Image is Worth 16x16 Words:
               Transformers for Image Recognition at Scale},
  author    = {Dosovitskiy, Alexey and Beyer, Lucas and Kolesnikov, Alexander
               and Weissenborn, Dirk and Zhai, Xiaohua and Unterthiner, Thomas
               and Dehghani, Mostafa and Minderer, Matthias and Heigold, Georg
               and Gelly, Sylvain and Uszkoreit, Jakob and Houlsby, Neil},
  booktitle = {International Conference on Learning Representations},
  year      = {2021}
}

@inproceedings{tan2021efficientnetv2,
  title     = {{EfficientNetV2}: Smaller Models and Faster Training},
  author    = {Tan, Mingxing and Le, Quoc V.},
  booktitle = {Proceedings of the 38th International Conference on
               Machine Learning},
  series    = {Proceedings of Machine Learning Research},
  volume    = {139},
  pages     = {10096--10106},
  publisher = {PMLR},
  year      = {2021}
}

@inproceedings{woo2023convnextv2,
  title     = {{ConvNeXt V2}: Co-designing and Scaling ConvNets
               with Masked Autoencoders},
  author    = {Woo, Sanghyun and Debnath, Shoubhik and Hu, Ronghang
               and Chen, Xinlei and Liu, Zhuang and Kweon, In So
               and Xie, Saining},
  booktitle = {Proceedings of the IEEE/CVF Conference on
               Computer Vision and Pattern Recognition},
  pages     = {16133--16142},
  year      = {2023}
}

@article{han2026weightsurvey,
  title   = {A Survey of Weight Space Learning:
             Understanding, Representation, and Generation},
  author  = {Han, Xiaolong and Wang, Zehong and Zhao, Bo and
             Zhang, Binchi and Li, Jundong and Borth, Damian and
             Yu, Rose and Maron, Haggai and Ye, Yanfang and
             Yin, Lu and Neri, Ferrante},
  journal = {arXiv preprint arXiv:2603.10090},
  year    = {2026}
}

@inproceedings{saragih2025flown,
  url = {https://arxiv.org/abs/2503.19371},
  title     = {Flow to Learn: Flow Matching on Neural Network Parameters},
  author    = {Saragih, Daniel and Cao, Deyu and Balaji, Tejas
               and Santhosh, Ashwin},
  booktitle = {ICLR Workshop on Neural Network Weights as a New Data Modality},
  year      = {2025}
}

@inproceedings{shahroz2025oral,
  title     = {{ORAL}: Prompting Your Large-Scale {LoRA}s
               via Conditional Recurrent Diffusion},
  author    = {Shahroz, Rana and Tang, Dongwen and Li, Pingzhi and
               Wang, Kai and Chen, Tianlong},
  booktitle = {Findings of the Association for Computational
               Linguistics: EMNLP 2025},
  pages     = {1357--1370},
  publisher = {Association for Computational Linguistics},
  doi       = {10.18653/v1/2025.findings-emnlp.71},
  year      = {2025}
}

@inproceedings{perez2018film,
  title     = {FiLM: Visual Reasoning with a General Conditioning Layer},
  author    = {Perez, Ethan and Strub, Florian and de Vries, Harm and Dumoulin, Vincent and Courville, Aaron C.},
  booktitle = {Proceedings of the AAAI Conference on Artificial Intelligence},
  volume    = {32},
  number    = {1},
  year      = {2018},
  pages     = {3942--3951},
  doi       = {10.1609/aaai.v32i1.11671}
}

@inproceedings{peebles2023scalable,
  title     = {Scalable Diffusion Models with Transformers},
  author    = {Peebles, William and Xie, Saining},
  booktitle = {Proceedings of the IEEE/CVF International Conference on Computer Vision},
  year      = {2023},
  pages     = {4195--4205},
  doi       = {10.1109/ICCV51070.2023.00387}
}

@inproceedings{art,
title={Abductive Commonsense Reasoning},
author={Chandra Bhagavatula and Ronan Le Bras and Chaitanya Malaviya and Keisuke Sakaguchi and Ari Holtzman and Hannah Rashkin and Doug Downey and Wen-tau Yih and Yejin Choi},
booktitle={International Conference on Learning Representations},
year={2020},
url={https://openreview.net/forum?id=Byg1v1HKDB}
}

@inproceedings{piqa,
  title={Piqa: Reasoning about physical commonsense in natural language},
  author={Bisk, Yonatan and Zellers, Rowan and Gao, Jianfeng and Choi, Yejin and others},
  booktitle={Proceedings of the AAAI conference on artificial intelligence},
  volume={34},
  number={05},
  pages={7432--7439},
  year={2020}
}

@inproceedings{ecqa,
    title = "{E}xplanations for {C}ommonsense{QA}: {N}ew {D}ataset and {M}odels",
    author = "Aggarwal, Shourya  and
      Mandowara, Divyanshu  and
      Agrawal, Vishwajeet  and
      Khandelwal, Dinesh  and
      Singla, Parag  and
      Garg, Dinesh",
    editor = "Zong, Chengqing  and
      Xia, Fei  and
      Li, Wenjie  and
      Navigli, Roberto",
    booktitle = "Proceedings of the 59th Annual Meeting of the Association for Computational Linguistics and the 11th International Joint Conference on Natural Language Processing (Volume 1: Long Papers)",
    month = aug,
    year = "2021",
    address = "Online",
    publisher = "Association for Computational Linguistics",
    url = "https://aclanthology.org/2021.acl-long.238/",
    doi = "10.18653/v1/2021.acl-long.238",
    pages = "3050--3065"
}

@inproceedings{commongen,
  title={CommonGen: A constrained text generation challenge for generative commonsense reasoning},
  author={Lin, Bill Yuchen and Zhou, Wangchunshu and Shen, Ming and Zhou, Pei and Bhagavatula, Chandra and Choi, Yejin and Ren, Xiang},
  booktitle={Findings of the Association for Computational Linguistics: EMNLP 2020},
  pages={1823--1840},
  year={2020}
}

@article{cobbe2021training,
  title   = {Training Verifiers to Solve Math Word Problems},
  author  = {Cobbe, Karl and Kosaraju, Vineet and Bavarian, Mohammad and
             Chen, Mark and Jun, Heewoo and Kaiser, Lukasz and
             Plappert, Matthias and Tworek, Jerry and Hilton, Jacob and
             Nakano, Reiichiro and Hesse, Christopher and Schulman, John},
  journal = {arXiv preprint arXiv:2110.14168},
  year    = {2021}
}

@article{zhong2017seq2sql,
  title   = {{Seq2SQL}: Generating Structured Queries from Natural Language
             Using Reinforcement Learning},
  author  = {Zhong, Victor and Xiong, Caiming and Socher, Richard},
  journal = {arXiv preprint arXiv:1709.00103},
  year    = {2017}
}

@inproceedings{schurholt2024sane,
  title = {Towards Scalable and Versatile Weight Space Learning},
  author = {Sch{\"u}rholt, Konstantin and Mahoney, Michael W.
            and Borth, Damian},
  booktitle = {Proceedings of the 41st International Conference
               on Machine Learning},
  series = {Proceedings of Machine Learning Research},
  volume = {235},
  pages = {43947--43966},
  publisher = {PMLR},
  year = {2024},
  url = {https://proceedings.mlr.press/v235/schurholt24a.html}
}

@inproceedings{erkoc2023hyperdiffusion,
  title = {{HyperDiffusion}: Generating Implicit Neural Fields
           with Weight-Space Diffusion},
  author = {Erko{\c{c}}, Ziya and Ma, Fangchang and Shan, Qi
            and Nie{\ss}ner, Matthias and Dai, Angela},
  booktitle = {Proceedings of the IEEE/CVF International Conference
               on Computer Vision},
  pages = {14300--14310},
  year = {2023},
  url = {https://openaccess.thecvf.com/content/ICCV2023/html/Erkoc_HyperDiffusion_Generating_Implicit_Neural_Fields_with_Weight-Space_Diffusion_ICCV_2023_paper.html}
}

@misc{ha2016hypernetworks,
  title = {{HyperNetworks}},
  author = {Ha, David and Dai, Andrew and Le, Quoc V.},
  year = {2016},
  eprint = {1609.09106},
  archivePrefix = {arXiv},
  primaryClass = {cs.LG},
  url = {https://arxiv.org/abs/1609.09106}
}

@inproceedings{gidaris2018dynamic,
  title = {Dynamic Few-Shot Visual Learning Without Forgetting},
  author = {Gidaris, Spyros and Komodakis, Nikos},
  booktitle = {Proceedings of the IEEE Conference on Computer
               Vision and Pattern Recognition},
  pages = {4367--4375},
  year = {2018},
  url = {https://openaccess.thecvf.com/content_cvpr_2018/html/Gidaris_Dynamic_Few-Shot_Visual_CVPR_2018_paper.html}
}

@inproceedings{requeima2019cnaps,
  title = {Fast and Flexible Multi-Task Classification using
           Conditional Neural Adaptive Processes},
  author = {Requeima, James and Gordon, Jonathan and Bronskill, John
            and Nowozin, Sebastian and Turner, Richard E.},
  booktitle = {Advances in Neural Information Processing Systems},
  volume = {32},
  year = {2019},
  url = {https://proceedings.neurips.cc/paper/2019/hash/1138d90ef0a0848a542e57d1595f58ea-Abstract.html}
}

@inproceedings{zhmoginov2022hypertransformer,
  title = {{HyperTransformer}: Model Generation for Supervised
           and Semi-Supervised Few-Shot Learning},
  author = {Zhmoginov, Andrey and Sandler, Mark
            and Vladymyrov, Maksym},
  booktitle = {Proceedings of the 39th International Conference
               on Machine Learning},
  series = {Proceedings of Machine Learning Research},
  volume = {162},
  pages = {27075--27098},
  publisher = {PMLR},
  year = {2022},
  url = {https://proceedings.mlr.press/v162/zhmoginov22a.html}
}

@inproceedings{zhang2024metadiff,
  title = {{MetaDiff}: Meta-Learning with Conditional Diffusion
           for Few-Shot Learning},
  author = {Zhang, Baoquan and Luo, Chuyao and Yu, Demin
            and Li, Xutao and Lin, Huiwei and Ye, Yunming
            and Zhang, Bowen},
  booktitle = {Proceedings of the AAAI Conference on
               Artificial Intelligence},
  volume = {38},
  number = {15},
  pages = {16687--16695},
  year = {2024},
  doi = {10.1609/aaai.v38i15.29608},
  url = {https://ojs.aaai.org/index.php/AAAI/article/view/29608}
}

@inproceedings{mahabadi2021hyperformer,
  title = {Parameter-efficient Multi-task Fine-tuning for
           Transformers via Shared Hypernetworks},
  author = {Karimi Mahabadi, Rabeeh and Ruder, Sebastian
            and Dehghani, Mostafa and Henderson, James},
  booktitle = {Proceedings of the 59th Annual Meeting of the
               Association for Computational Linguistics and
               the 11th International Joint Conference on
               Natural Language Processing
               (Volume 1: Long Papers)},
  pages = {565--576},
  publisher = {Association for Computational Linguistics},
  year = {2021},
  doi = {10.18653/v1/2021.acl-long.47},
  url = {https://aclanthology.org/2021.acl-long.47/}
}

@inproceedings{phang2023hypertuning,
  title = {{HyperTuning}: Toward Adapting Large Language Models
           without Back-propagation},
  author = {Phang, Jason and Mao, Yi and He, Pengcheng
            and Chen, Weizhu},
  booktitle = {Proceedings of the 40th International Conference
               on Machine Learning},
  series = {Proceedings of Machine Learning Research},
  volume = {202},
  pages = {27854--27875},
  publisher = {PMLR},
  year = {2023},
  url = {https://proceedings.mlr.press/v202/phang23a.html}
}

@inproceedings{ivison2023hint,
  title = {{HINT}: Hypernetwork Instruction Tuning for Efficient
           Zero- and Few-Shot Generalisation},
  author = {Ivison, Hamish and Bhagia, Akshita and Wang, Yizhong
            and Hajishirzi, Hannaneh and Peters, Matthew},
  booktitle = {Proceedings of the 61st Annual Meeting of the
               Association for Computational Linguistics
               (Volume 1: Long Papers)},
  pages = {11272--11288},
  publisher = {Association for Computational Linguistics},
  year = {2023},
  doi = {10.18653/v1/2023.acl-long.631},
  url = {https://aclanthology.org/2023.acl-long.631/}
}

@inproceedings{lv2024hyperlora,
  title = {{HyperLoRA}: Efficient Cross-task Generalization
           via Constrained Low-Rank Adapters Generation},
  author = {Lv, Chuancheng and Li, Lei and Zhang, Shitou
            and Chen, Gang and Qi, Fanchao and Zhang, Ningyu
            and Zheng, Hai-Tao},
  booktitle = {Findings of the Association for Computational
               Linguistics: EMNLP 2024},
  pages = {16376--16393},
  publisher = {Association for Computational Linguistics},
  year = {2024},
  doi = {10.18653/v1/2024.findings-emnlp.956},
  url = {https://aclanthology.org/2024.findings-emnlp.956/}
}

@inproceedings{charakorn2025texttolora,
  title = {{Text-to-LoRA}: Instant Transformer Adaption},
  author = {Charakorn, Rujikorn and Cetin, Edoardo and Tang, Yujin
            and Lange, Robert Tjarko},
  booktitle = {Proceedings of the 42nd International Conference
               on Machine Learning},
  series = {Proceedings of Machine Learning Research},
  volume = {267},
  pages = {7485--7514},
  publisher = {PMLR},
  year = {2025},
  url = {https://proceedings.mlr.press/v267/charakorn25a.html}
}

@inproceedings{xiao2025loragen,
  title = {{LoRA-Gen}: Specializing Large Language Model
           via Online {LoRA} Generation},
  author = {Xiao, Yicheng and Song, Lin and Yang, Rui
            and Cheng, Cheng and Ge, Yixiao and Li, Xiu
            and Shan, Ying},
  booktitle = {Proceedings of the 42nd International Conference
               on Machine Learning},
  series = {Proceedings of Machine Learning Research},
  volume = {267},
  pages = {68459--68471},
  publisher = {PMLR},
  year = {2025},
  url = {https://proceedings.mlr.press/v267/xiao25e.html}
}

@inproceedings{chen2025generativeadapter,
  title = {Generative Adapter: Contextualizing Language Models
           in Parameters with a Single Forward Pass},
  author = {Chen, Tong and Fang, Hao and Xia, Patrick
            and Liu, Xiaodong and Van Durme, Ben
            and Zettlemoyer, Luke and Gao, Jianfeng
            and Cheng, Hao},
  booktitle = {International Conference on Learning Representations},
  year = {2025},
  url = {https://proceedings.iclr.cc/paper_files/paper/2025/hash/447708674d7f30492ca5338b36b07d0c-Abstract-Conference.html}
}

@misc{liu2026shine,
  title = {{SHINE}: A Scalable In-Context Hypernetwork for
           Mapping Context to {LoRA} in a Single Pass},
  author = {Liu, Yewei and Wang, Xiyuan and Mao, Yansheng
            and Gelbery, Yoav and Maron, Haggai and Zhang, Muhan},
  year = {2026},
  eprint = {2602.06358},
  archivePrefix = {arXiv},
  primaryClass = {cs.CL},
  url = {https://arxiv.org/abs/2602.06358}
}

@misc{charakorn2026doctolora,
  title = {{Doc-to-LoRA}: Learning to Instantly Internalize Contexts},
  author = {Charakorn, Rujikorn and Cetin, Edoardo
            and Uesaka, Shinnosuke and Lange, Robert Tjarko},
  year = {2026},
  eprint = {2602.15902},
  archivePrefix = {arXiv},
  primaryClass = {cs.CL},
  url = {https://arxiv.org/abs/2602.15902}
}

@inproceedings{ruiz2024hyperdreambooth,
  title = {{HyperDreamBooth}: {HyperNetworks} for Fast
           Personalization of Text-to-Image Models},
  author = {Ruiz, Nataniel and Li, Yuanzhen and Jampani, Varun
            and Wei, Wei and Hou, Tingbo and Pritch, Yael
            and Wadhwa, Neal and Rubinstein, Michael
            and Aberman, Kfir},
  booktitle = {Proceedings of the IEEE/CVF Conference on
               Computer Vision and Pattern Recognition},
  pages = {6527--6536},
  year = {2024},
  url = {https://openaccess.thecvf.com/content/CVPR2024/html/Ruiz_HyperDreamBooth_HyperNetworks_for_Fast_Personalization_of_Text-to-Image_Models_CVPR_2024_paper.html}
}

@inproceedings{li2025hyperlora,
  title = {{HyperLoRA}: Parameter-Efficient Adaptive Generation
           for Portrait Synthesis},
  author = {Li, Mengtian and Chen, Jinshu and Feng, Wanquan
            and Li, Bingchuan and Dai, Fei and Zhao, Songtao
            and He, Qian},
  booktitle = {Proceedings of the IEEE/CVF Conference on
               Computer Vision and Pattern Recognition},
  pages = {13114--13123},
  year = {2025},
  url = {https://openaccess.thecvf.com/content/CVPR2025/html/Li_HyperLoRA_Parameter-Efficient_Adaptive_Generation_for_Portrait_Synthesis_CVPR_2025_paper.html}
}

@inproceedings{zhou2023permutation,
  title = {Permutation Equivariant Neural Functionals},
  author = {Zhou, Allan and Yang, Kaien and Burns, Kaylee
            and Cardace, Adriano and Jiang, Yiding
            and Sokota, Samuel and Kolter, J. Zico
            and Finn, Chelsea},
  booktitle = {Advances in Neural Information Processing Systems},
  volume = {36},
  year = {2023},
  url = {https://arxiv.org/abs/2302.14040}
}

@misc{putterman2024learningonloras,
  title = {Learning on {LoRAs}: {GL}-Equivariant Processing of
           Low-Rank Weight Spaces for Large Finetuned Models},
  author = {Putterman, Theo and Lim, Derek and Gelberg, Yoav
            and Jegelka, Stefanie and Maron, Haggai},
  year = {2024},
  eprint = {2410.04207},
  archivePrefix = {arXiv},
  primaryClass = {cs.LG},
  url = {https://arxiv.org/abs/2410.04207}
}

@inproceedings{camburu2018esnli,
  title = {{e-SNLI}: Natural Language Inference with Natural Language Explanations},
  author = {Camburu, Oana-Maria and Rockt{\"a}schel, Tim
            and Lukasiewicz, Thomas and Blunsom, Phil},
  booktitle = {Advances in Neural Information Processing Systems},
  volume = {31},
  year = {2018},
  url = {https://proceedings.neurips.cc/paper/2018/hash/4c7a167bb329bd92580a99ce422d6fa6-Abstract.html}
}

@inproceedings{papineni-etal-2002-bleu,
    title = "{B}leu: a Method for Automatic Evaluation of Machine Translation",
    author = "Papineni, Kishore  and
      Roukos, Salim  and
      Ward, Todd  and
      Zhu, Wei-Jing",
    editor = "Isabelle, Pierre  and
      Charniak, Eugene  and
      Lin, Dekang",
    booktitle = "Proceedings of the 40th Annual Meeting of the Association for Computational Linguistics",
    month = jul,
    year = "2002",
    address = "Philadelphia, Pennsylvania, USA",
    publisher = "Association for Computational Linguistics",
    url = "https://aclanthology.org/P02-1040/",
    doi = "10.3115/1073083.1073135",
    pages = "311--318"
}

@article{hendrycks2021math,
  title   = {Measuring Mathematical Problem Solving With the {MATH} Dataset},
  author  = {Hendrycks, Dan and Burns, Collin and Kadavath, Saurav and
             Arora, Akul and Basart, Steven and Tang, Eric and
             Song, Dawn and Steinhardt, Jacob},
  journal = {arXiv preprint arXiv:2103.03874},
  year    = {2021},
  url     = {https://arxiv.org/abs/2103.03874}
}

@inproceedings{yu2024metamath,
  title     = {{MetaMath}: Bootstrap Your Own Mathematical Questions for Large Language Models},
  author    = {Yu, Longhui and Jiang, Weisen and Shi, Han and
               Yu, Jincheng and Liu, Zhengying and Zhang, Yu and
               Kwok, James T. and Li, Zhenguo and Weller, Adrian and
               Liu, Weiyang},
  booktitle = {The Twelfth International Conference on Learning Representations},
  year      = {2024},
  url       = {https://openreview.net/forum?id=N8N0hgNDRt}
}

@inproceedings{xu2025kodcode,
  title     = {{KodCode}: A Diverse, Challenging, and Verifiable Synthetic Dataset for Coding},
  author    = {Xu, Zhangchen and Liu, Yang and Yin, Yueqin and
               Zhou, Mingyuan and Poovendran, Radha},
  booktitle = {Findings of the Association for Computational Linguistics: ACL 2025},
  pages     = {6980--7008},
  year      = {2025},
  publisher = {Association for Computational Linguistics},
  doi       = {10.18653/v1/2025.findings-acl.365},
  url       = {https://aclanthology.org/2025.findings-acl.365/}
}

@inproceedings{lin2020commongen,
  title     = {{CommonGen}: A Constrained Text Generation Challenge for Generative Commonsense Reasoning},
  author    = {Lin, Bill Yuchen and Zhou, Wangchunshu and Shen, Ming and
               Zhou, Pei and Bhagavatula, Chandra and Choi, Yejin and
               Ren, Xiang},
  booktitle = {Findings of the Association for Computational Linguistics: EMNLP 2020},
  pages     = {1823--1840},
  year      = {2020},
  publisher = {Association for Computational Linguistics},
  doi       = {10.18653/v1/2020.findings-emnlp.165},
  url       = {https://aclanthology.org/2020.findings-emnlp.165/}
}

@article{yang2025qwen3,
  title   = {{Qwen3} Technical Report},
  author  = {Yang, An and Li, Anfeng and Yang, Baosong and
             Zhang, Beichen and Hui, Binyuan and Zheng, Bo and
             Yu, Bowen and others},
  journal = {arXiv preprint arXiv:2505.09388},
  year    = {2025},
  doi     = {10.48550/arXiv.2505.09388},
  url     = {https://arxiv.org/abs/2505.09388}
}

@article{yuan2023scaling,
  url = {https://arxiv.org/abs/2308.01825},
  title   = {Scaling Relationship on Learning Mathematical Reasoning with Large Language Models},
  author  = {Yuan, Zheng and Yuan, Hongyi and Li, Chengpeng and Dong, Guanting and Lu, Keming and Tan, Chuanqi and Zhou, Chang and Zhou, Jingren},
  journal = {arXiv preprint arXiv:2308.01825},
  year    = {2023}
}

@article{clark2018arc,
  title   = {Think you have Solved Question Answering? Try {ARC}, the {AI2} Reasoning Challenge},
  author  = {Clark, Peter and Cowhey, Isaac and Etzioni, Oren and Khot, Tushar and Sabharwal, Ashish and Schoenick, Carissa and Tafjord, Oyvind},
  journal = {arXiv preprint arXiv:1803.05457},
  year    = {2018}
}

@inproceedings{mihaylov2018openbookqa,
  title     = {Can a Suit of Armor Conduct Electricity? A New Dataset for Open Book Question Answering},
  author    = {Mihaylov, Todor and Clark, Peter and Khot, Tushar and Sabharwal, Ashish},
  booktitle = {Proceedings of the 2018 Conference on Empirical Methods in Natural Language Processing},
  year      = {2018}
}

@inproceedings{welbl2017sciq,
  title     = {Crowdsourcing Multiple Choice Science Questions},
  author    = {Welbl, Johannes and Liu, Nelson F. and Gardner, Matt},
  booktitle = {Proceedings of the 3rd Workshop on Noisy User-generated Text},
  year      = {2017}
}

@inproceedings{zellers2019hellaswag,
  title     = {{HellaSwag}: Can a Machine Really Finish Your Sentence?},
  author    = {Zellers, Rowan and Holtzman, Ari and Bisk, Yonatan and Farhadi, Ali and Choi, Yejin},
  booktitle = {Proceedings of the 57th Annual Meeting of the Association for Computational Linguistics},
  year      = {2019}
}

@inproceedings{miao2020asdiv,
  title     = {A Diverse Corpus for Evaluating and Developing {E}nglish Math Word Problem Solvers},
  author    = {Miao, Shen-Yun and Liang, Chao-Chun and Su, Keh-Yih},
  booktitle = {Proceedings of the 58th Annual Meeting of the Association for Computational Linguistics},
  year      = {2020}
}

@inproceedings{patel2021svamp,
  title     = {Are {NLP} Models Really Able to Solve Simple Math Word Problems?},
  author    = {Patel, Arkil and Bhattamishra, Satwik and Goyal, Navin},
  booktitle = {Proceedings of the 2021 Conference of the North American Chapter of the Association for Computational Linguistics: Human Language Technologies},
  year      = {2021}
}

@article{austin2021mbpp,
  title   = {Program Synthesis with Large Language Models},
  author  = {Austin, Jacob and Odena, Augustus and Nye, Maxwell and Bosma, Maarten and Michalewski, Henryk and Dohan, David and Jiang, Ellen and Cai, Carrie and Terry, Michael and Le, Quoc and Sutton, Charles},
  journal = {arXiv preprint arXiv:2108.07732},
  year    = {2021}
}

@inproceedings{li2023bird,
  title     = {Can {LLM} Already Serve as a Database Interface? {A} {BIg} Bench for Large-Scale Database Grounded Text-to-{SQL}s},
  author    = {Li, Jinyang and Hui, Binyuan and Qu, Ge and Yang, Jiaxi and Li, Binhua and Li, Bowen and Wang, Bailin and Qin, Bowen and Geng, Ruiying and Huo, Nan and others},
  booktitle = {Advances in Neural Information Processing Systems},
  year      = {2023}
}
